\documentclass{article} 
\usepackage{iclr2027_conference,times}

\usepackage{amsmath,amsfonts,bm}

\usepackage{graphicx}
\usepackage{capt-of}
\usepackage{booktabs}
\usepackage{multirow}
\usepackage[table]{xcolor}
\usepackage{wrapfig}
\usepackage{needspace}
\usepackage{hyperref}
\hypersetup{
  hidelinks,
  pdftitle={Blind at Gigapixel Scale: Visual Information Utilization in MLLMs for Whole-Slide Images},
  pdfauthor={Zongyi Chen, Linke Jiang, Rui Chen, Liansheng Wang}
}
\usepackage{url}
\usepackage{bbm}
\usepackage{tabularx}
\usepackage{float}
\usepackage[ruled,vlined]{algorithm2e}

\SetKwInput{KwIn}{Input}
\SetKwInput{KwOut}{Output}
\DontPrintSemicolon

\definecolor{seabornblue}{RGB}{31, 119, 180}
\usepackage{tikz}
\usepackage[framemethod=TikZ]{mdframed}
\title{Blind at Gigapixel Scale: Visual Information Utilization in MLLMs for Whole-Slide Images}

\author{%
  \parbox[t]{\dimexpr\textwidth-2\tabcolsep\relax}{%
    \centering\normalfont
    \textbf{Zongyi Chen}$^{1}$\thanks{These authors contributed equally.}\qquad
    \textbf{Linke Jiang}$^{2}$\footnotemark[1]\qquad
    \textbf{Rui Chen}$^{3}$\qquad
    \textbf{Liansheng Wang}$^{1,4,5}$\thanks{Corresponding author.}\\[3pt]
    $^{1}$National Institute for Data Science in Health and Medicine, Xiamen University, Xiamen, China\\
    $^{2}$College for Excellent Engineers, Xiamen University, Xiamen, China\\
    $^{3}$Renji Hospital, Shanghai Jiao Tong University School of Medicine, Shanghai, China\\
    $^{4}$Department of Computer Science, School of Informatics, Xiamen University, Xiamen, China\\
    $^{5}$Chongqing Jinfeng Laboratory, Chongqing, China%
  }%
}

\iclrfinalcopy

\begin{document}

\maketitle
\vspace{-8pt} 
\fancyhead{} 

\begin{abstract}
Pathology multimodal large language models (PMLLMs) have attracted increasing attention for their ability to process whole-slide images (WSIs) and support tasks such as diagnosis assistance, question answering, and report generation. Despite strong performance on existing benchmarks, whether these models effectively utilize slide-specific visual evidence remains unclear. Unlike normal images, WSIs require highly compressed visual representations due to their gigapixel scale, raising questions about whether diagnostically relevant information can be accessed and incorporated into model decisions. We systematically analyze visual evidence utilization in PMLLMs by examining their inputs, representations, and predictions. We evaluate representative models across different input paradigms under controlled visual interventions and introduce VAPath, a WSI--QA--ROI benchmark with pathologist-annotated visual anchors for assessing whether model-derived visual signals align with pathology-relevant regions. Our analysis reveals a gap between visual information availability and decision-level utilization: visual interventions often have limited effects on model predictions, while an independent pathology retrieval procedure identifies stronger ROI-associated patterns in WSI patch features than model-derived signals. We further show that multimodal instruction tuning can improve answer fitting without increasing the measured marginal contribution of WSI visual information under our evaluation protocol. These findings demonstrate that benchmark accuracy alone provides an incomplete measure of WSI understanding and motivate evaluations that directly characterize how visual evidence contributes to PMLLM decisions.

\end{abstract}

\section{Introduction}
\label{sec:intro}
Generalist multimodal large models (MLLMs) have demonstrated strong capabilities across a broad range of vision-language tasks, including visual question answering and image understanding. \citep{openai2023gpt4,qwen3}. These advances have motivated the adaptation of MLLMs to the medical domain, where recent studies have developed pathology MLLMs (PMLLMs) for whole-slide image (WSI) understanding. By integrating visual representations with medical knowledge, PMLLMs have achieved impressive performance across various pathology benchmarks for diagnosis assistance, question answering, and report generation \citep{lu2024pathchat,sun2024pathasst,chen2025slidechat,liang2025wsillava,huang2026histoselect}, with performance approaching expert-level results on some pathology benchmarks. However, despite their strong benchmark performance, how PMLLMs acquire and utilize WSI visual information remains insufficiently understood.

Unlike natural images, WSIs are gigapixel-scale images containing extremely long visual sequences, complex spatial structures, and sparse diagnostic patterns distributed across localized regions \citep{chen2022hipt,lu2021clam,shao2021transmil}. To enable WSI understanding under the computational constraints of MLLMs, existing PMLLMs typically introduce a pathology-specific visual encoding stage, where pathology foundation models transform numerous patch-level regions into compact visual representations before integrating them with an LLM \citep{lu2024conch,chen2024uni,vorontsov2024virchow,xu2024gigapath}. Consequently, each visual representation typically corresponds to a larger tissue region and contains highly compressed morphological information compared with the fine-grained visual tokens commonly used in general-purpose MLLMs. These representations are then aligned with pathology knowledge and task-specific responses through multimodal instruction tuning, allowing the LLM to generate predictions conditioned on compressed pathology visual representations. This paradigm raises two fundamental questions: 

\textbf{\emph{What pathology-relevant information can be identified from WSI features, and to what extent do evaluated PMLLMs rely on slide-specific visual inputs for decision making?}}

To investigate the visual evidence utilization capability of PMLLMs, we perform a systematic analysis through four fundamental questions:

\textbf{Q1: }\emph{Do PMLLMs genuinely rely on WSI visual evidence for pathology reasoning?}---counterfactual visual interventions quantify whether removing or replacing WSI evidence changes model decisions and performance (\S\ref{sec:q1});

\textbf{Q2: }\emph{How does visual evidence utilization vary across PMLLMs?}---a cross-model analysis disentangles visual sensitivity from evidence utilization across different input paradigms (\S\ref{sec:q2});

\textbf{Q3: }\emph{How is visual information utilized in PMLLM decisions?}---attention, causal intervention, and retrieval analyses compare model-derived signals with independent pathologist annotations (\S\ref{sec:q4});

\textbf{Q4: }\emph{What limits the effective utilization of visual evidence in PMLLMs?}---controlled analyses examine how answer fitting relates to the measured contribution of visual inputs to final predictions (\S\ref{sec:q5}).

To answer these questions, we establish a systematic analysis framework for analyzing visual information utilization in pathology MLLMs. We curate 3,605 WSI-based question answering samples from diverse data sources and construct VAPath, a WSI--QA--ROI benchmark with pathologist-annotated visual anchors that enable evaluation of whether model-derived visual signals align with ROI. We further evaluate several representative PMLLMs spanning WSI-input and general-image-input paradigms through controlled visual interventions, cross-model behavioral analysis, spatial evidence auditing, and representation-to-decision analysis. Together, these evaluations provide a comprehensive characterization of how visual information is represented, utilized, and transformed throughout the WSI-to-LLM pipeline.

Our analysis reveals a progressive decoupling between visual information and model decisions in current PMLLM pipelines. Although current PMLLMs can achieve strong benchmark performance, visual information is not necessarily required, selected, or sufficiently weighted during decision making. We identify three critical gaps: correctness does not imply visual reliance, visual sensitivity does not imply effective utilization, and visual representation does not imply decision influence. Further analysis shows that multimodal instruction tuning can improve answer fitting without increasing the marginal contribution of slide-specific visual information.

These findings indicate that evaluating pathology MLLMs requires moving beyond result and towards directly characterizing how visual information contributes to model decisions. By identifying where visual information can be retrieved but insufficiently translated into decisions, our analysis provides insights for developing pathology MLLMs with stronger connections between WSI representations and decision making.

\section{Related work}
\label{sec:related}

\textbf{Pathology MLLMs.} Recent pathology MLLMs extend vision--language modeling to gigapixel whole-slide images (WSIs). Representative approaches, including PathChat~\citep{lu2024pathchat}, PathAsst~\citep{sun2024pathasst}, SlideChat~\citep{chen2025slidechat}, WSI-LLaVA~\citep{liang2025wsillava}, HistoSelect~\citep{huang2026histoselect}, and Patho-R1~\citep{zhang2026pathor1}, explore different strategies for integrating pathology visual representations with large language models. However, despite their promising performance, it remains unclear whether these models can reliably utilize slide-specific visual evidence.

\textbf{WSI-Level Pathology Benchmarks.} Recent benchmarks have enabled systematic evaluation of pathology MLLMs on whole-slide understanding. WSI-VQA~\citep{chen2024wsivqa}, SlideBench~\citep{chen2025slidechat}, and WSI-Bench~\citep{liang2025wsillava} introduce large-scale WSI question answering and report-generation tasks. These benchmarks' primary metrics measure final answers or generated reports rather than the necessity, localization, or causal contribution of slide-specific evidence. High benchmark performance does not necessarily indicate that models solve questions through the provided WSI.

\textbf{Visual Evidence Reliance and Grounding Failures.} Recent studies in multimodal learning have revealed that strong visual-language performance may not always reflect genuine visual understanding\citep{goyal2017vqa,agrawal2018dont,cadene2019rubi,dancette2021beyond,rahmanzadehgervi2024blind,tong2024eyes}. MIRAGE~\citep{asadi2026mirage}, \citep{liu2026medicalgrounding}, and \citep{zhang2026seepathology} document image neglect or weak grounding in conventional image-input settings. We examine native gigapixel WSI pipelines, asking whether localized diagnostic evidence remains accessible and informs decisions after patch selection, aggregation, and projection. A more detailed discussion of related work is provided in Appendix~\ref{app:prior-work-distinction}.

\section{Experimental Setup}
\label{sec:setup}

We establish a systematic evaluation framework to investigate how visual information is utilized in pathology MLLMs. We summarize the shared experimental settings below and describe the specific protocols in the corresponding sections.

\textbf{Models.} We evaluate seven representative models spanning two input paradigms. \textbf{WSI-input pathology MLLMs} directly process WSI-derived patch representations, including SlideChat~\citep{chen2025slidechat}, WSI-LLaVA~\citep{liang2025wsillava}, and HistoSelect~\citep{huang2026histoselect}. \textbf{General-image-input MLLMs} process slide thumbnails or selected regions as conventional images, including the pathology-tuned Patho-R1~\citep{zhang2026pathor1}, the general-purpose Intern-VL3.5~\citep{internvl35} and Qwen3-VL~\citep{qwen3}, and the medically tuned MedGemma-1.5~\citep{medgemma}. Additional implementation details are provided in Appendix~\ref{app:baseline-details}.

\textbf{WSI QA Benchmarks} We evaluate on four widely used WSI question-answering datasets. SlideBench~\citep{chen2025slidechat} provide slide-level VQA over the TCGA and BCNB cohorts, respectively. WSI-Bench~\citep{liang2025wsillava} contains both closed-set multiple-choice questions and open-ended reporting tasks, while WSI-VQA~\citep{chen2024wsivqa} provides generative WSI-level VQA with a multiple-choice subset. 

\textbf{VAPath: Visual Anchor Pathology Benchmark} To enable direct analysis of visual evidence utilization in PMLLMs, we construct \textbf{VAPath}, a WSI--QA--ROI benchmark containing 3,605 samples with 19,956 explicit visual anchors. VAPath integrates four public pathology sources, BCNB~\citep{xu2021predicting}, BRACS~\citep{shamsian2023bracs}, CAMELYON+~\citep{ling2025comprehensive}, and TCGA~\citep{tomczak2015tcga}, together with a private soft-tissue sarcoma cohort, SARC, covering 3,556 unique whole-slide images from 2,940 patients. Because these datasets differ substantially in label systems, annotation formats, and task definitions, we develop a unified processing pipeline to harmonize diagnostic labels and convert heterogeneous spatial annotations into a consistent ROI representation. The pipeline further consolidates fragmented regions, filters annotations with insufficient or excessively broad tissue coverage, and manually reviews candidate samples under the supervision of pathology experts to remove ambiguous or unreliable visual anchors. For each curated WSI--ROI pair, we construct morphology-oriented questions based only on visually observable histopathological patterns, ensuring that answering the question requires reference to the annotated pathology regions rather than non-visual clinical information. The resulting WSI--QA--ROI triplets provide independent visual anchors for quantitatively comparing model attention, causal influence, and retrieval signals with pathology-relevant regions. Details of VAPath construction are provided in Appendix~\ref{app:vapath}.

\section{Do MLLMs genuinely rely on WSI visual evidence for pathology reasoning?}

\label{sec:q1}

We first examine when the visual input is altered while keeping the question unchanged, do predictions and accuracy change accordingly? Specifically, we perform counterfactual evaluation under three visual intervention conditions. \textbf{Text-only} removes visual inputs and tests whether models can answer from language information alone. \textbf{Blank} preserves the visual pathway while removing pathology content by replacing WSI features with blank-image features for WSI-input models or a blank image for general-image-input models. \textbf{Replaced} substitutes the original slide with a real WSI from another patient, preserving a valid pathology input while removing slide-specific correspondence. Then we quantify each intervention using two paired metrics.

The \emph{Counterfactual Accuracy Retention} (CAR) is defined as

\begin{equation}
\mathrm{CAR}(c)=\frac{\mathrm{Acc}(c)}{\mathrm{Acc}(\mathrm{Full})}\times 100\%,
\end{equation}

where values close to $100\%$ indicate limited performance gain from visual information. We also measure the \emph{Answer Consistency under Input Replacement} (ACIR):

\begin{equation}
\mathrm{ACIR}(c)=\frac{1}{N}\sum_i
\mathbb{1}\!\left[\hat{y}_i(\mathrm{Full})=\hat{y}_i(c)\right],
\end{equation}

which captures whether individual predictions remain unchanged after intervention. CAR and ACIR capture complementary aspects of visual reliance: CAR measures whether visual perturbations affect final performance, whereas ACIR measures whether they alter model decisions.
\begin{figure}[t]
\begin{center}
\centerline{\includegraphics[width=\linewidth]{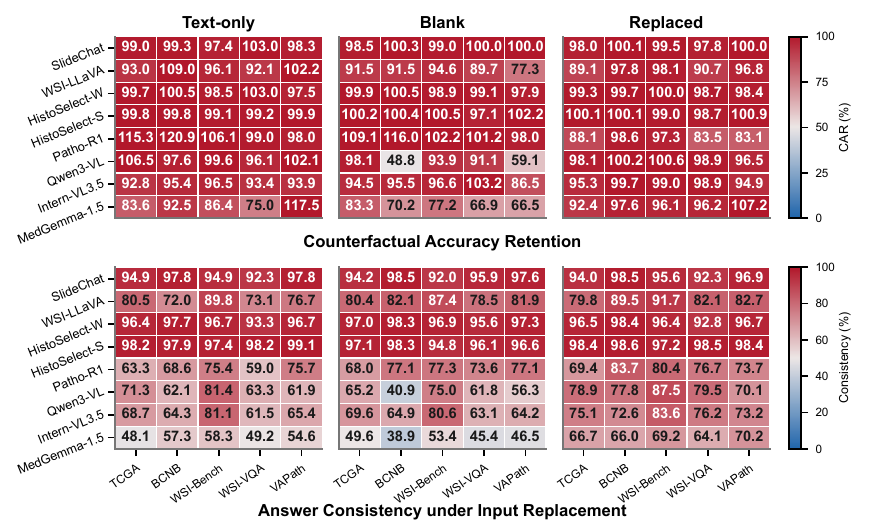}}
\caption{\textbf{Counterfactual evaluation across MLLMs and datasets.}
Top: Counterfactual Accuracy Retention (CAR); bottom: answer consistency after visual interventions.}
\label{fig:q1_grid}
\end{center}
\vskip -0.2in
\end{figure}
  
Figure~\ref{fig:q1_grid} summarizes the counterfactual results. The CAR results show that visual interventions often have limited effects on benchmark accuracy, although their effects vary across model--dataset pairs. Under the \textbf{Replaced} condition, CAR ranges from $83.1\%$ to $107.2\%$, with an average of $97.1\%$. The \textbf{Blank} condition shows a similarly heterogeneous pattern: several configurations remain close to their full-input performance, whereas others show larger gains or drops after pathology content is removed. Even under \textbf{Text-only}, where all visual information is removed, accuracy matches or exceeds the full-input setting in $27.5\%$ of model--dataset pairs.

However, ACIR reveals behaviors that are not reflected by accuracy alone: some interventions alter predictions despite negligible accuracy changes. These results show that visual sensitivity and effective utilization of slide-specific evidence are not equivalent. Models may change their decisions after visual perturbations without consistently benefiting from the corresponding pathology evidence. See Appendix~\ref{app:q1-full} for complete results with 95\% confidence intervals and a robustness check that repeats the answer-consistency analysis on samples correctly answered under the Full condition.

\begin{mdframed}[
    middlelinecolor =   black,
    middlelinewidth =   0.5pt,
    backgroundcolor =   seabornblue!10,
    roundcorner     =   4pt,
  ]
  \textbf{Takeaway~1:} \space
  Benchmark performance is an insufficient measure of visual information utilization. Counterfactual evaluation reveals a gap between correct answering and reliance on the presented WSI: models may maintain predictions after visual information removal, or change predictions after visual perturbations without corresponding accuracy improvements.
\end{mdframed}

\section{How does visual evidence utilization vary across MLLMs?}
\label{sec:q2}

\begin{figure}[t]
\begin{center}
\centerline{\includegraphics[width=\linewidth]{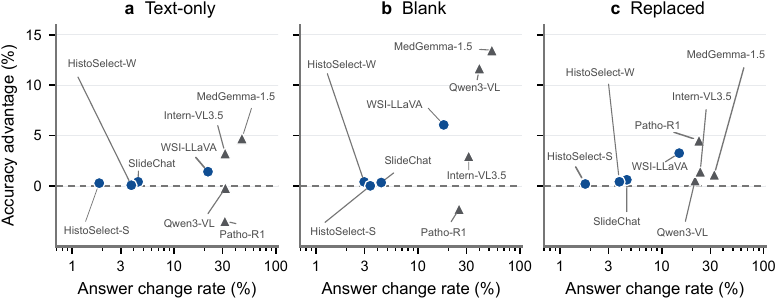}}
\caption{\textbf{Visual evidence utilization profiles across MLLMs.}
Each point represents one model configuration with averages over the five accuracy-bearing datasets. \textbf{(a)} Text-only, \textbf{(b)} Blank, and \textbf{(c)} Replaced conditions. The $x$-axis shows the answer-change rate, and the $y$-axis shows the accuracy advantage of the original visual input over the corresponding counterfactual condition. The dashed line indicates zero accuracy advantage.}
\label{fig:q2_scatter}
\end{center}
\vskip -0.2in
\end{figure}

We further characterize the behavioral patterns of different MLLMs across input paradigms. Based on the counterfactual evaluation, we analyze visual evidence utilization using two complementary measures: prediction sensitivity to visual intervention and the accuracy advantage of retaining the original visual input. For each condition family $c\in\{\text{Text-only},\text{Blank},\text{Replaced}\}$, we compute the mean answer-change rate $1-\mathrm{ACIR}_m(c)$ and the corresponding accuracy advantage across the five accuracy-bearing datasets (Figure~\ref{fig:q2_scatter}).

Figure~\ref{fig:q2_scatter} reveals diverse visual response patterns. WSI-input models such as SlideChat and HistoSelect show consistently low sensitivity to visual intervention, with answer-change rates of only $1.8$--$4.5\%$ and accuracy advantages of $0.02$--$0.62$ percentage points, indicating that their predictions remain largely invariant to slide changes. WSI-LLaVA exhibits higher sensitivity, but the additional prediction changes do not consistently translate into larger accuracy gains. 

General-image-input models are generally more responsive to visual changes, with answer-change rates of $21.2$--$53.2\%$ across the three intervention conditions and $21.2$--$32.8\%$ under the slide-specific \textbf{Replaced} condition. However, this sensitivity does not consistently correspond to stronger reliance on the queried slide evidence. In particular, Qwen3-VL, InternVL3.5, and MedGemma-1.5 show substantially larger accuracy advantages under \textbf{Blank} ($11.7$, $3.0$, and $13.5$ percentage points, respectively) than under \textbf{Replaced} ($0.6$, $1.4$, and $1.1$ percentage points). This indicates that their visual reliance is driven more by the presence of visual inputs than by slide-specific pathology evidence.

\begin{mdframed}[
    middlelinecolor =   black,
    middlelinewidth =   0.5pt,
    backgroundcolor =   seabornblue!10,
    roundcorner     =   4pt,
  ]
  \textbf{Takeaway~2:} \space
Visual responsiveness is not equivalent to visual evidence utilization. Effective use of WSI evidence requires both sensitivity to visual changes and consistent performance gains from the corresponding visual information, which are not simultaneously observed across current MLLMs.
\end{mdframed}

\section{How is visual information utilized in PMLLM decisions?}

\label{sec:q4}

The previous sections measure how predictions respond to slide-level visual interventions but do not establish which regions contribute to those responses. We therefore investigate their alignment with pathologist-identified regions using VAPath, where each WSI--question pair is associated with independent pathologist-annotated ROIs. We analyze three complementary signals: visual attention, causal influence, and information retrieval from visual representations.

To compare heterogeneous spatial signals under a unified criterion, we use Average Precision (AP) to measure whether high-scoring visual units are preferentially located within pathologist-annotated ROIs. Since the three signals have different score distributions and cases may contain different ROI proportions, we further normalize AP by its expected value under random allocation:

\begin{equation}
\mathrm{AP}_{\mathrm{norm}}
=
\frac{\mathrm{AP}(\mathbf{s},\mathbf{m})-\mathrm{AP}_{\mathrm{random}}}
{1-\mathrm{AP}_{\mathrm{random}}},
\end{equation}

where $\mathbf{s}$ denotes spatial scores, $\mathbf{m}$ denotes the binary ROI mask, and $\mathrm{AP}_{\mathrm{random}}$ denotes the expected AP under random allocation. $\mathrm{AP}_{\mathrm{norm}}=0$ indicates no improvement over random allocation, while $\mathrm{AP}_{\mathrm{norm}}=1$ indicates that all high-scoring units are concentrated within ROIs.

\begin{wrapfigure}[15]{r}{0.33\columnwidth}
  \vspace{-7pt}
  \centering
  \includegraphics[width=\linewidth]{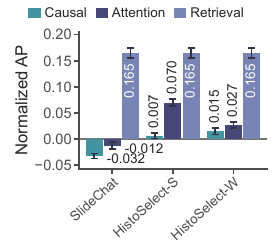}
  \vspace{-16pt}
  \caption{\textbf{ROI alignment measured by normalized AP.} Error bars: 95\% CIs.}
  \label{fig:q4_roi}
  \vspace{-4pt}
\end{wrapfigure}

\begin{figure}[b]
  \centering
  \includegraphics[width=0.49\linewidth]{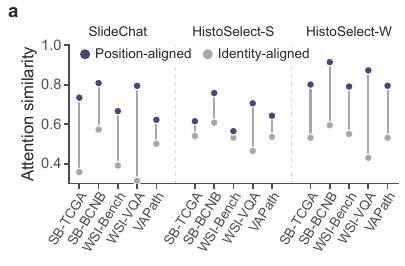}\hfill
  \includegraphics[width=0.49\linewidth]{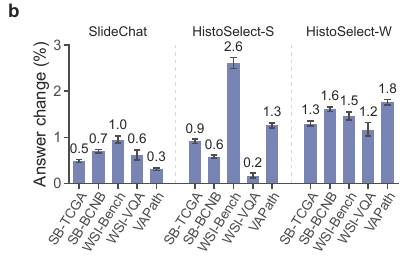}
  \vspace{-4pt}
  \caption{\textbf{Spatial controls.} \textbf{(a)} Attention similarity after patch-order shuffle. \textbf{(b)} Answer change after spatial interventions; error bars indicate 95\% confidence intervals.}
  \label{fig:q4_spatial}
\end{figure}
\textbf{Attention is weakly associated with pathologist-identified regions.} We first examine whether attention highlights pathology-relevant regions. Attention from language tokens to visual tokens is aggregated and mapped back to WSI coordinates (see Appendix~\ref{app:attention}). Figure~\ref{fig:q4_roi} shows that attention-based signals achieve limited ROI localization performance across models. To distinguish slide-content sensitivity from structural effects, we perform a patch-order shuffle control and compare whether attention patterns are represented by token positions or by tissue identities (see Appendix~\ref{app:attention}). Figure~\ref{fig:q4_spatial}(a) shows that position-based similarity is consistently higher than identity-based similarity after shuffling, indicating that attention patterns are more strongly associated with token positions than with the underlying tissue regions.

\textbf{Causal visual influence is weak and poorly localized.} Attention characterizes how visual information is internally allocated. We further perform controlled spatial interventions on visual representations to quantify whether individual regions causally affect model predictions. Specifically, we divide each WSI into cells and replace the corresponding patch features with blank features(see Appendix~\ref{app:causal-pseudocode}). For each intervention, we measure the change in the model's answer margin:

\begin{equation}
\Delta_k
=
M(q,I)-M(q,I^{G_k\leftarrow\mathrm{blank}}),
\end{equation}

where $M(q,I)=z_{y^*}(q,I)-\log\sum_{y\neq y^*}\exp(z_y(q,I))$ denotes the margin of the correct answer over competing candidates, $I$ is the original visual input, $I^{G_k\leftarrow\mathrm{blank}}$ denotes the input after replacing cell $G_k$ with blank features, and $z_y(q,I)$ denotes the logit of candidate answer $y$. We use $|\Delta_k|$ to quantify the magnitude of each region's influence on the prediction.

Figure~\ref{fig:q4_roi} shows that causal influence achieves limited ROI localization performance, with normalized AP values close to the random baseline. Moreover, spatial interventions produce negligible changes in the prediction margin (mean $\Delta_k=0.0014\pm0.0972$ and mean \begingroup $|\Delta_k|=0.0534\pm 0.0813$\endgroup ) and rarely change the final prediction (Figure~\ref{fig:q4_spatial}(b)), indicating that individual regions exert limited influence on model decisions. These findings show that visual influence is limited in both localization and strength: high-influence regions are not preferentially concentrated within pathologist-annotated ROIs and rarely become sufficient to alter final predictions.

\textbf{Visual information is identifiable but weakly reflected in decisions.}
\begingroup Weak attention localization and limited causal influence raise the question of whether pathology-relevant visual evidence is missing from the representation or is simply not effectively used by the model. We therefore evaluate an independent pathology retrieval model using only the correct-answer description. Retrieval shows stronger alignment with pathologist-annotated ROIs than the evaluated attention and causal signals (Figure~\ref{fig:q4_roi}). It also outperforms retrieval based on scores averaged across all or incorrect answer options, supporting answer-specific spatial localization (Appendix~\ref{app:external-retrieval}). Further analysis within the PMLLM shows that diagnostic visual information remains recoverable from its representations but is not reliably translated into native diagnostic decisions (Appendix~\ref{app:readability-decisions}).
\endgroup 

Additional experimental results and qualitative visualization analyses are provided in Appendix~\ref{app:spatial-qualitative}.

\begin{mdframed}[
    middlelinecolor =   black,
    middlelinewidth =   0.5pt,
    backgroundcolor =   seabornblue!10,
    roundcorner     =   4pt,
  ]
  \textbf{Takeaway~3:} Visual accessibility and decision-level utilization are not equivalent: task-relevant visual patterns can be identified from upstream WSI patch features, while evaluated PMLLM-derived signals show limited localization and influence.\end{mdframed}

\section{What limits the effective utilization of visual evidence in PMLLMs?}
\label{sec:q5}

The previous sections show limited measured effects of visual interventions on predictions in several evaluated settings. In this section, we further investigate the extent to which visual information can influence model predictions and analyze why models fail to effectively incorporate visual cues into final decisions.

\subsection{Controlled slide pairing reveals weak visual reliance}
\label{sec:why3}

\begin{wrapfigure}[18]{r}{0.49\columnwidth}
  \vspace{-6pt}
  \centering
  \includegraphics[width=\linewidth]{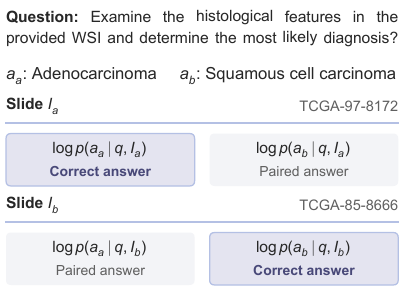}
  \vspace{-8pt}
  \caption{\textbf{Slide-swap evaluation protocol.} Paired slides share the same question and option set but correspond to different correct answers.}
  \label{fig:slide_swap_design}
\end{wrapfigure}

Previous analyses show that visual interventions often have limited effects on model predictions. However, they do not directly assess whether models utilize slide-specific visual   information. Pathology QA provides a natural setting for a stricter evaluation because many tasks follow standardized diagnostic guidelines, use template-based formulations, and share a fixed answer space across patients, while the correct answer depends on the corresponding slide. This structure enables us to isolate the influence of slide-specific information on model decisions under otherwise identical task conditions.

Specifically, we construct patient-disjoint slide pairs in which the same question and candidate answer set are paired with two different slides that require different answers based on their slide-specific pathology findings (Figure~\ref{fig:slide_swap_design}). Let $I_a$ and $I_b$ denote a slide pair, and $a_a$ and $a_b$ denote their corresponding correct answers. Details are provided in Appendix~\ref{app:paired-eval}. We define the paired visual preference score as

\begin{equation}
G_{\mathrm{pair}}
=
\frac{1}{2}
\left[
\log p(a_a|q,I_a)-\log p(a_b|q,I_a)
+
\log p(a_b|q,I_b)-\log p(a_a|q,I_b)
\right].
\end{equation}

A positive $G_{\mathrm{pair}}$ indicates that changing the slide identity shifts the relative answer preference toward the corresponding answer of the matched slide, suggesting that the model incorporates slide-specific information when making predictions.

\begin{figure}[t]
  \centering
  \includegraphics[width=\textwidth]{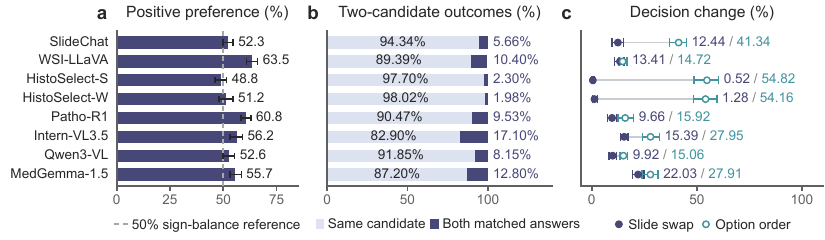}
  \vspace{-3pt}
  \caption{\textbf{Visual influence is inconsistent and rarely decisive across models.}
  \textbf{(a)} Fraction of slide pairs with positive paired visual preference ($G_{\mathrm{pair}}>0$).
  \textbf{(b)} Two-candidate outcomes conditional on $G_{\mathrm{pair}}>0$, distinct from full-option accuracy (Ties $0.21\%$ for WSI-LLaVA).
  \textbf{(c)} Prediction change rate after slide swapping and option-order reversal.}
  \label{fig:why_gamma}
  \vspace{-4pt}
\end{figure}

Figure~\ref{fig:why_gamma}(a) shows that slide-specific visual preference remains limited overall, although the frequency of positive preference shifts varies across the eight model configurations. Across these configurations, source-equal positive-preference rates range from $48.8\%$ to $63.5\%$. The $50\%$ reference corresponds to a directionally balanced outcome, where positive and negative paired preferences are equally likely after slide--answer correspondence is randomized. SlideChat, HistoSelect, and Qwen3-VL remain close to this reference ($48.8$--$52.6\%$). Intern-VL3.5, MedGemma-1.5, Patho-R1, and WSI-LLaVA show higher rates ($55.7$--$63.5\%$). Thus, even the configurations with more frequent positive shifts leave a substantial fraction of pairs without a preference shift toward the matched diagnosis.

Figure~\ref{fig:why_gamma}(b) directly examines whether positive paired preference yields the correct slide-specific ranking across the eight model configurations. Among pairs with $G_{\mathrm{pair}}>0$, $82.90$--$98.02\%$ still prefer the same candidate when restricted to the two matched answers. Only $1.98$--$17.10\%$ favor the respective matched answer on both slides. Thus, positive paired preference usually does not make both slides favor their respective diagnoses even in this restricted comparison.

Figure~\ref{fig:why_gamma}(c) further examines whether these slide-specific preference shifts propagate to final predictions. Across all eight configurations, slide swapping changes the selected answer in only $0.52$--$22.03\%$ of all matched pairs on average. We further use option-order reversal as a non-visual control to distinguish visual insensitivity from general prediction stability. Its change rate exceeds that of slide swapping in every configuration, ranging from $14.72\%$ to $54.82\%$. The contrast is most pronounced for SlideChat and HistoSelect, and also appears in all four image-input models. WSI-LLaVA shows comparable sensitivity to the two perturbations ($14.72\%$ versus $13.41\%$). Overall, these comparisons indicate that limited responsiveness to slide identity is not simply a consequence of general prediction stability. Together, these results indicate that even when slide-specific information affects likelihood-level preferences, such influence rarely propagates to final decisions.

\begin{mdframed}[
    middlelinecolor =   black,
    middlelinewidth =   0.5pt,
    backgroundcolor =   seabornblue!10,
    roundcorner     =   4pt,
  ]
  \textbf{Takeaway~4:} \space
Matched slide-pair controls provide an evaluation of slide-specific visual reliance, revealing a gap between likelihood-level visual influence and decision changes: slide-specific information may affect model preferences, but rarely determines the final prediction.
\end{mdframed}

\Needspace{0.40\textheight}
\subsection{Weak visual necessity during training.}
\label{sec:why1}

\begin{wrapfigure}[13]{r}{0.34\columnwidth}
  
  \vspace{-6pt}
  \centering
  \includegraphics[width=\linewidth]{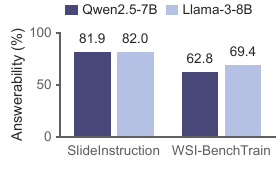}
  \vspace{-14pt}
  \caption{\textbf{Text-only answerability.} Training-sample accuracy of two backbone LLMs.}
  \label{fig:why_shortcut}
\end{wrapfigure}

\textbf{Training data contain textual cues that may provide alternative prediction paths.} 
The limited influence of slide-specific information on final decisions motivates further analysis of whether current training settings encourage sufficient reliance on visual inputs. One possible explanation is that training samples may contain textual cues that provide alternative signals for answer prediction. To examine this possibility, we evaluate the training data used by SlideChat and WSI-LLaVA with two text-only LLMs that serve as language backbones in representative PMLLMs, Qwen2.5-7B-Instruct \citep{yang2024qwen25} and Meta-Llama-3-8B-Instruct \citep{grattafiori2024llama3}, without providing any visual input. Figure~\ref{fig:why_shortcut} shows that a substantial fraction of questions in both training corpora can be answered from text alone, with the effect consistently stronger in SlideChat. This observation is consistent with the possibility that textual shortcuts exist in the training data: when textual cues provide strong predictive signals, optimization may not necessarily encourage stronger dependence on slide-specific visual evidence \citep{cadene2019rubi,dancette2021beyond}. Appendix~\ref{app:training-details} provides the full evaluation setup, implementation details, and scoring protocol.

\textbf{Training improves answer fitting without strengthening visual dependence.}
We next investigate whether multimodal instruction tuning increases the contribution of WSI information to model predictions. Specifically, we perform controlled before-and-after training analyses across three WSI-input PMLLM architectures using two widely used pathology instruction datasets: SlideInstruction~\citep{chen2025slidechat} and WSI-BenchTrain~\citep{liang2025wsillava}. We evaluate each model on its training data and pooled test data from \S\ref{sec:q1}, excluding samples from patients seen during training. We quantify the marginal contribution of visual inputs using answer-token-averaged NLL:

\begingroup 
\begin{equation}
G_{\mathrm{vis},i}
=\frac{1}{T_i}\left[
\log p(y_i^*\mid q_i,I_i)-\log p(y_i^*\mid q_i)
\right]
=\mathrm{NLL}_{\mathrm{w/o},i}-\mathrm{NLL}_{\mathrm{w/},i}.
\end{equation}
\endgroup 

Here, $T_i$ is the number of tokens in the correct answer $y_i^*$, and we report the averages of these per-sample quantities.

\begin{wrapfigure}[13]{r}{0.49\columnwidth}
  \vspace{-6pt}
  \centering
  \includegraphics[width=\linewidth]{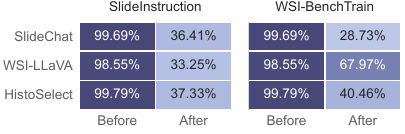}
  \vspace{-7pt}
\caption{\textbf{Positive visual gain before and after instruction tuning.} Each panel shows the percentage of test samples with $G_{\mathrm{vis}}>0$ for the instruction-tuning dataset, averaged over three runs for each model.}
  \label{fig:positive_visual_gain}
\end{wrapfigure}

A larger $G_{\mathrm{vis}}$ indicates that visual inputs provide greater improvement in predicting the correct answer, whereas negative values indicate a lower likelihood of the correct answer when visual inputs are provided.

\begingroup 
As shown in Table~\ref{tab:why_nll}, instruction tuning substantially improves answer fitting across all three WSI-input PMLLM architectures and both instruction-tuning datasets. Training NLL decreases markedly in both image-conditioned and text-only settings. However, on the test split, NLL reductions are consistently larger without visual inputs than with them across all evaluated configurations. This suggests that improved answer fitting is not primarily associated with an increased visual contribution. Correspondingly, test-set $G_{\mathrm{vis}}$ decreases in every architecture--dataset combination and becomes negative in most settings.

Figure~\ref{fig:positive_visual_gain} further shows that the proportion of test samples with positive visual gain decreases in every architecture--dataset combination. The fraction of samples with $G_{\mathrm{vis}}>0$ falls from $98.55$--$99.79\%$ before training to $28.73$--$67.97\%$ afterward, indicating that positive visual contribution becomes less prevalent at the sample level. Together, these results indicate that instruction tuning improves answer fitting without increasing the marginal contribution of visual inputs on the test split across the evaluated architectures and datasets.

\endgroup 

\begin{table*}[t]
  \centering
  \caption{\textbf{Correct-answer NLL, visual gain, and training improvement before and after instruction tuning across three models.}
  Result with standard deviations use mean$_{\mathrm{SD}}$ notation. Training improvement denotes $\mathrm{NLL}_{\mathrm{Before}}-\mathrm{NLL}_{\mathrm{After}}$. SFT data denotes the instruction-tuning dataset; Eval. set identifies the evaluation subset (Train/Test).}
  \label{tab:why_nll}
  \begingroup
\arrayrulecolor{black}
\setlength{\arrayrulewidth}{0.3pt}
\fontsize{7}{9.5}\selectfont
\setlength{\tabcolsep}{1.2pt}
\renewcommand{\arraystretch}{1.10}
\begin{tabular*}{\linewidth}{@{\extracolsep{\fill}}lllcc|cc|cc|cr@{}}
\toprule
 & & & \multicolumn{2}{c|}{Before Training} & \multicolumn{2}{c|}{After Training} & \multicolumn{2}{c|}{$G_{\mathrm{vis}}$} & \multicolumn{2}{c}{Training improvement} \\
\cmidrule(lr){4-5}\cmidrule(lr){6-7}\cmidrule(lr){8-9}\cmidrule(l){10-11}
Model & SFT data & Eval. set & w/o WSI & w/ WSI & w/o WSI & w/ WSI & Before & After & w/o WSI & w/ WSI \\
\midrule
\multirow[c]{4}{*}[-1pt]{\textbf{SlideChat}} & \multirow[c]{2}{*}{\textbf{SlideInstruction}} & Train & 4.873 & 4.596 & \mbox{0.249\kern0.12em\raisebox{-0.45ex}{\fontsize{5}{6}\selectfont 0.028}} & \mbox{0.248\kern0.12em\raisebox{-0.45ex}{\fontsize{5}{6}\selectfont 0.033}} & $+0.277$ & \mbox{$+0.001$\kern0.12em\raisebox{-0.45ex}{\fontsize{5}{6}\selectfont 0.029}} & \mbox{$4.624$\kern0.12em\raisebox{-0.45ex}{\fontsize{5}{6}\selectfont 0.028}} & \mbox{$4.348$\kern0.12em\raisebox{-0.45ex}{\fontsize{5}{6}\selectfont 0.033}} \\
 &  & Test & 8.874 & 4.801 & \mbox{4.469\kern0.12em\raisebox{-0.45ex}{\fontsize{5}{6}\selectfont 0.042}} & \mbox{4.532\kern0.12em\raisebox{-0.45ex}{\fontsize{5}{6}\selectfont 0.052}} & $+4.074$ & \mbox{$-0.062$\kern0.12em\raisebox{-0.45ex}{\fontsize{5}{6}\selectfont 0.087}} & \mbox{$4.405$\kern0.12em\raisebox{-0.45ex}{\fontsize{5}{6}\selectfont 0.042}} & \mbox{$0.269$\kern0.12em\raisebox{-0.45ex}{\fontsize{5}{6}\selectfont 0.052}} \\
\addlinespace[2pt]
 & \multirow[c]{2}{*}{\textbf{WSI-BenchTrain}} & Train & 5.968 & 5.997 & \mbox{0.822\kern0.12em\raisebox{-0.45ex}{\fontsize{5}{6}\selectfont 0.008}} & \mbox{0.785\kern0.12em\raisebox{-0.45ex}{\fontsize{5}{6}\selectfont 0.004}} & $-0.029$ & \mbox{$+0.037$\kern0.12em\raisebox{-0.45ex}{\fontsize{5}{6}\selectfont 0.010}} & \mbox{$5.146$\kern0.12em\raisebox{-0.45ex}{\fontsize{5}{6}\selectfont 0.008}} & \mbox{$5.212$\kern0.12em\raisebox{-0.45ex}{\fontsize{5}{6}\selectfont 0.004}} \\
 &  & Test & 8.874 & 4.801 & \mbox{4.695\kern0.12em\raisebox{-0.45ex}{\fontsize{5}{6}\selectfont 0.544}} & \mbox{4.937\kern0.12em\raisebox{-0.45ex}{\fontsize{5}{6}\selectfont 0.387}} & $+4.074$ & \mbox{$-0.242$\kern0.12em\raisebox{-0.45ex}{\fontsize{5}{6}\selectfont 0.456}} & \mbox{$4.179$\kern0.12em\raisebox{-0.45ex}{\fontsize{5}{6}\selectfont 0.544}} & \mbox{$-0.137$\kern0.12em\raisebox{-0.45ex}{\fontsize{5}{6}\selectfont 0.387}} \\
\midrule
\multirow[c]{4}{*}[-1pt]{\textbf{WSI-LLaVA}} & \multirow[c]{2}{*}{\textbf{SlideInstruction}} & Train & 2.325 & 1.799 & \mbox{0.505\kern0.12em\raisebox{-0.45ex}{\fontsize{5}{6}\selectfont 0.018}} & \mbox{0.451\kern0.12em\raisebox{-0.45ex}{\fontsize{5}{6}\selectfont 0.002}} & $+0.526$ & \mbox{$+0.055$\kern0.12em\raisebox{-0.45ex}{\fontsize{5}{6}\selectfont 0.017}} & \mbox{$1.819$\kern0.12em\raisebox{-0.45ex}{\fontsize{5}{6}\selectfont 0.018}} & \mbox{$1.348$\kern0.12em\raisebox{-0.45ex}{\fontsize{5}{6}\selectfont 0.002}} \\
 &  & Test & 4.399 & 3.273 & \mbox{2.897\kern0.12em\raisebox{-0.45ex}{\fontsize{5}{6}\selectfont 0.090}} & \mbox{2.976\kern0.12em\raisebox{-0.45ex}{\fontsize{5}{6}\selectfont 0.090}} & $+1.127$ & \mbox{$-0.079$\kern0.12em\raisebox{-0.45ex}{\fontsize{5}{6}\selectfont 0.097}} & \mbox{$1.502$\kern0.12em\raisebox{-0.45ex}{\fontsize{5}{6}\selectfont 0.090}} & \mbox{$0.297$\kern0.12em\raisebox{-0.45ex}{\fontsize{5}{6}\selectfont 0.090}} \\
\addlinespace[2pt]
 & \multirow[c]{2}{*}{\textbf{WSI-BenchTrain}} & Train & 3.563 & 3.068 & \mbox{0.724\kern0.12em\raisebox{-0.45ex}{\fontsize{5}{6}\selectfont 0.002}} & \mbox{0.688\kern0.12em\raisebox{-0.45ex}{\fontsize{5}{6}\selectfont 0.006}} & $+0.495$ & \mbox{$+0.037$\kern0.12em\raisebox{-0.45ex}{\fontsize{5}{6}\selectfont 0.005}} & \mbox{$2.839$\kern0.12em\raisebox{-0.45ex}{\fontsize{5}{6}\selectfont 0.002}} & \mbox{$2.381$\kern0.12em\raisebox{-0.45ex}{\fontsize{5}{6}\selectfont 0.006}} \\
 &  & Test & 4.399 & 3.273 & \mbox{3.140\kern0.12em\raisebox{-0.45ex}{\fontsize{5}{6}\selectfont 0.198}} & \mbox{3.029\kern0.12em\raisebox{-0.45ex}{\fontsize{5}{6}\selectfont 0.268}} & $+1.127$ & \mbox{$+0.111$\kern0.12em\raisebox{-0.45ex}{\fontsize{5}{6}\selectfont 0.082}} & \mbox{$1.260$\kern0.12em\raisebox{-0.45ex}{\fontsize{5}{6}\selectfont 0.198}} & \mbox{$0.244$\kern0.12em\raisebox{-0.45ex}{\fontsize{5}{6}\selectfont 0.268}} \\
\midrule
\multirow[c]{4}{*}[-1pt]{\textbf{HistoSelect}} & \multirow[c]{2}{*}{\textbf{SlideInstruction}} & Train & 4.899 & 4.739 & \mbox{0.243\kern0.12em\raisebox{-0.45ex}{\fontsize{5}{6}\selectfont 0.002}} & \mbox{0.234\kern0.12em\raisebox{-0.45ex}{\fontsize{5}{6}\selectfont 0.004}} & $+0.160$ & \mbox{$+0.009$\kern0.12em\raisebox{-0.45ex}{\fontsize{5}{6}\selectfont 0.003}} & \mbox{$4.657$\kern0.12em\raisebox{-0.45ex}{\fontsize{5}{6}\selectfont 0.002}} & \mbox{$4.505$\kern0.12em\raisebox{-0.45ex}{\fontsize{5}{6}\selectfont 0.004}} \\
 &  & Test & 8.865 & 4.734 & \mbox{4.058\kern0.12em\raisebox{-0.45ex}{\fontsize{5}{6}\selectfont 0.129}} & \mbox{4.134\kern0.12em\raisebox{-0.45ex}{\fontsize{5}{6}\selectfont 0.110}} & $+4.132$ & \mbox{$-0.077$\kern0.12em\raisebox{-0.45ex}{\fontsize{5}{6}\selectfont 0.078}} & \mbox{$4.808$\kern0.12em\raisebox{-0.45ex}{\fontsize{5}{6}\selectfont 0.129}} & \mbox{$0.600$\kern0.12em\raisebox{-0.45ex}{\fontsize{5}{6}\selectfont 0.110}} \\
\addlinespace[2pt]
 & \multirow[c]{2}{*}{\textbf{WSI-BenchTrain}} & Train & 5.969 & 6.058 & \mbox{0.858\kern0.12em\raisebox{-0.45ex}{\fontsize{5}{6}\selectfont 0.008}} & \mbox{0.844\kern0.12em\raisebox{-0.45ex}{\fontsize{5}{6}\selectfont 0.007}} & $-0.089$ & \mbox{$+0.014$\kern0.12em\raisebox{-0.45ex}{\fontsize{5}{6}\selectfont 0.002}} & \mbox{$5.111$\kern0.12em\raisebox{-0.45ex}{\fontsize{5}{6}\selectfont 0.008}} & \mbox{$5.213$\kern0.12em\raisebox{-0.45ex}{\fontsize{5}{6}\selectfont 0.007}} \\
 &  & Test & 8.865 & 4.734 & \mbox{4.583\kern0.12em\raisebox{-0.45ex}{\fontsize{5}{6}\selectfont 0.283}} & \mbox{4.674\kern0.12em\raisebox{-0.45ex}{\fontsize{5}{6}\selectfont 0.310}} & $+4.132$ & \mbox{$-0.091$\kern0.12em\raisebox{-0.45ex}{\fontsize{5}{6}\selectfont 0.101}} & \mbox{$4.283$\kern0.12em\raisebox{-0.45ex}{\fontsize{5}{6}\selectfont 0.283}} & \mbox{$0.060$\kern0.12em\raisebox{-0.45ex}{\fontsize{5}{6}\selectfont 0.310}} \\
\bottomrule
\end{tabular*}
\endgroup{}
\end{table*}

\begin{mdframed}[
    middlelinecolor =   black,
    middlelinewidth =   0.5pt,
    backgroundcolor =   seabornblue!10,
    roundcorner     =   4pt,
  ]
  \textbf{Takeaway~5:} \space
  Multimodal instruction tuning improves answer fitting but does not necessarily strengthen visual dependence: when the optimization objective can be improved without increasing the contribution of visual inputs, better prediction performance does not imply stronger reliance on WSI information.
 \end{mdframed}

 \Needspace{0.25\textheight}
 \section{Conclusion}
 \label{sec:conclusion}
 
 In this work, we systematically investigate visual information utilization in pathology multimodal large models under evaluated WSI question-answering settings. Through controlled interventions, spatial auditing, and training analysis, we reveal a gap between available visual information and decision-level utilization: although current PMLLMs achieve strong benchmark performance, visual interventions often have limited effects on predictions, and independently recoverable visual semantics are not consistently reflected in model decisions. We further show that multimodal instruction tuning improves answer fitting without increasing the measured marginal contribution of WSI visual information, highlighting that benchmark accuracy alone does not fully characterize WSI understanding and motivating future evaluation and training strategies that better connect visual representations, pathology evidence, and decision making.

\subsubsection*{Acknowledgments}
This work was supported by the National Natural Science Foundation of China (\mbox{Grant No.~62371409}), National High Level Hospital Clinical Research Funding (\mbox{2025-PUMCH-D-002} and \mbox{BJ-2025-138}), and Jinfeng Lab (JFLKYXM202503AZ-301).

\bibliography{references}

@article{ling2025comprehensive,
  title={Comprehensive benchmark dataset for pathological lymph node metastasis in breast cancer sections},
  author={Ling, Xitong and Lei, Yuanyuan and Li, Jiawen and Cheng, Junru and Huang, Wenting and Guan, Tian and Guan, Jian and He, Yonghong},
  journal={Scientific Data},
  volume={12},
  number={1},
  pages={1381},
  year={2025},
  publisher={Nature Publishing Group UK, London}
}

@article{xu2021predicting,
title={Predicting Axillary Lymph Node Metastasis in Early Breast Cancer Using Deep Learning on Primary Tumor Biopsy Slides},
author={Xu, Feng and Zhu, Chuang and Tang, Wenqi and Wang, Ying and Zhang, Yu and Li, Jie and Jiang, Hongchuan and Shi, Zhongyue and Liu, Jun and Jin, Mulan},
journal={Frontiers in Oncology},
pages={4133},
year={2021},
publisher={Frontiers}
}

@inproceedings{chen2025slidechat,
  title={Slidechat: A large vision-language assistant for whole-slide pathology image understanding},
  author={Chen, Ying and Wang, Guoan and Ji, Yuanfeng and Li, Yanjun and Ye, Jin and Li, Tianbin and Hu, Ming and Yu, Rongshan and Qiao, Yu and He, Junjun},
  booktitle={2025 IEEE/CVF Conference on Computer Vision and Pattern Recognition (CVPR)},
  pages={5134--5143},
  year={2025},
  organization={IEEE}
}

@article{lu2024pathchat,
  title={A multimodal generative AI copilot for human pathology},
  author={Lu, Ming Y and Chen, Bowen and Williamson, Drew FK and Chen, Richard J and Zhao, Melissa and Chow, Aaron K and Ikemura, Kenji and Kim, Ahrong and Pouli, Dimitra and Patel, Ankush and others},
  journal={Nature},
  volume={634},
  number={8033},
  pages={466--473},
  year={2024},
  publisher={Nature Publishing Group UK London}
}

@inproceedings{sun2024pathasst,
  title={Pathasst: A generative foundation ai assistant towards artificial general intelligence of pathology},
  author={Sun, Yuxuan and Zhu, Chenglu and Zheng, Sunyi and Zhang, Kai and Sun, Lin and Shui, Zhongyi and Zhang, Yunlong and Li, Honglin and Yang, Lin},
  booktitle={Proceedings of the AAAI Conference on Artificial Intelligence},
  volume={38},
  number={5},
  pages={5034--5042},
  year={2024}
}

@article{openai2023gpt4,
  title={Gpt-4 technical report},
  author={Achiam, Josh and Adler, Steven and Agarwal, Sandhini and Ahmad, Lama and Akkaya, Ilge and Aleman, Florencia Leoni and Almeida, Diogo and Altenschmidt, Janko and Altman, Sam and Anadkat, Shyamal and others},
  journal={arXiv preprint arXiv:2303.08774},
  year={2023}
}

@article{yang2024qwen25,
 title={Qwen2.5 Technical Report}, 
      author={{Qwen} and An Yang and Baosong Yang and Beichen Zhang and Binyuan Hui and Bo Zheng and Bowen Yu and Chengyuan Li and Dayiheng Liu and Fei Huang and Haoran Wei and Huan Lin and Jian Yang and Jianhong Tu and Jianwei Zhang and Jianxin Yang and Jiaxi Yang and Jingren Zhou and Junyang Lin and Kai Dang and Keming Lu and Keqin Bao and Kexin Yang and Le Yu and Mei Li and Mingfeng Xue and Pei Zhang and Qin Zhu and Rui Men and Runji Lin and Tianhao Li and Tianyi Tang and Tingyu Xia and Xingzhang Ren and Xuancheng Ren and Yang Fan and Yang Su and Yichang Zhang and Yu Wan and Yuqiong Liu and Zeyu Cui and Zhenru Zhang and Zihan Qiu},
      year={2025},
      eprint={2412.15115},
      archivePrefix={arXiv},
      primaryClass={cs.CL},
      url={https://arxiv.org/abs/2412.15115}, 
}

@article{grattafiori2024llama3,
  title={The llama 3 herd of models},
  author={Grattafiori, Aaron and Dubey, Abhimanyu and Jauhri, Abhinav and Pandey, Abhinav and Kadian, Abhishek and Al-Dahle, Ahmad and Letman, Aiesha and Mathur, Akhil and Schelten, Alan and Vaughan, Alex and others},
  journal={arXiv preprint arXiv:2407.21783},
  year={2024}
}

@article{lu2024conch,
  title={A visual-language foundation model for computational pathology},
  author={Lu, Ming Y and Chen, Bowen and Williamson, Drew FK and Chen, Richard J and Liang, Ivy and Ding, Tong and Jaume, Guillaume and Odintsov, Igor and Le, Long Phi and Gerber, Georg and others},
  journal={Nature medicine},
  volume={30},
  number={3},
  pages={863--874},
  year={2024},
  publisher={Nature Publishing Group US New York}
}

@article{chen2024uni,
  title={Towards a general-purpose foundation model for computational pathology},
  author={Chen, Richard J and Ding, Tong and Lu, Ming Y and Williamson, Drew FK and Jaume, Guillaume and Song, Andrew H and Chen, Bowen and Zhang, Andrew and Shao, Daniel and Shaban, Muhammad and others},
  journal={Nature medicine},
  volume={30},
  number={3},
  pages={850--862},
  year={2024},
  publisher={Nature Publishing Group US New York}
}

@article{vorontsov2024virchow,
  title={A foundation model for clinical-grade computational pathology and rare cancers detection},
  author={Vorontsov, Eugene and Bozkurt, Alican and Casson, Adam and Shaikovski, George and Zelechowski, Michal and Severson, Kristen and Zimmermann, Eric and Hall, James and Tenenholtz, Neil and Fusi, Nicolo and others},
  journal={Nature medicine},
  volume={30},
  number={10},
  pages={2924--2935},
  year={2024},
  publisher={Nature Publishing Group US New York}
}

@article{xu2024gigapath,
  title={A whole-slide foundation model for digital pathology from real-world data},
  author={Xu, Hanwen and Usuyama, Naoto and Bagga, Jaspreet and Zhang, Sheng and Rao, Rajesh and Naumann, Tristan and Wong, Cliff and Gero, Zelalem and Gonz{\'a}lez, Javier and Gu, Yu and others},
  journal={Nature},
  volume={630},
  number={8015},
  pages={181--188},
  year={2024},
  publisher={Nature Publishing Group UK London}
}

@inproceedings{chen2022hipt,
  title={Scaling vision transformers to gigapixel images via hierarchical self-supervised learning},
  author={Chen, Richard J and Chen, Chengkuan and Li, Yicong and Chen, Tiffany Y and Trister, Andrew D and Krishnan, Rahul G and Mahmood, Faisal},
  booktitle={2022 IEEE/CVF conference on computer vision and pattern recognition (CVPR)},
  pages={16123--16134},
  year={2022},
  organization={IEEE}
}

@article{lu2021clam,
  title={Data-efficient and weakly supervised computational pathology on whole-slide images},
  author={Lu, Ming Y and Williamson, Drew FK and Chen, Tiffany Y and Chen, Richard J and Barbieri, Matteo and Mahmood, Faisal},
  journal={Nature biomedical engineering},
  volume={5},
  number={6},
  pages={555--570},
  year={2021},
  publisher={Nature Publishing Group UK London}
}

@article{shao2021transmil,
  title={Transmil: Transformer based correlated multiple instance learning for whole slide image classification},
  author={Shao, Zhuchen and Bian, Hao and Chen, Yang and Wang, Yifeng and Zhang, Jian and Ji, Xiangyang and others},
  journal={Advances in neural information processing systems},
  volume={34},
  pages={2136--2147},
  year={2021}
}

@article{tomczak2015tcga,
  title={The Cancer Genome Atlas ({TCGA}): An immeasurable source of knowledge},
  author={Tomczak, K and Czerwi{\'n}ska, P and Wiznerowicz, M},
  journal={Contemporary Oncology},
  volume={19},
  number={1A},
  pages={A68--A77},
  year={2015},
  doi={10.5114/wo.2014.47136}
}

@article{shamsian2023bracs,
  title={Bracs: A dataset for breast carcinoma subtyping in h\&e histology images},
  author={Brancati, Nadia and Anniciello, Anna Maria and Pati, Pushpak and Riccio, Daniel and Scognamiglio, Giosu{\`e} and Jaume, Guillaume and De Pietro, Giuseppe and Di Bonito, Maurizio and Foncubierta, Antonio and Botti, Gerardo and others},
  journal={Database},
  volume={2022},
  pages={baac093},
  year={2022},
  publisher={Oxford University Press UK}
}

@inproceedings{rahmanzadehgervi2024blind,
  title={Vision language models are blind},
  author={Rahmanzadehgervi, Pooyan and Bolton, Logan and Taesiri, Mohammad Reza and Nguyen, Anh Totti},
  booktitle={Asian Conference on Computer Vision},
  pages={293--309},
  year={2024},
  organization={Springer}
}

@inproceedings{tong2024eyes,
  title={Eyes wide shut? exploring the visual shortcomings of multimodal llms},
  author={Tong, Shengbang and Liu, Zhuang and Zhai, Yuexiang and Ma, Yi and LeCun, Yann and Xie, Saining},
  booktitle={2024 IEEE/CVF Conference on Computer Vision and Pattern Recognition (CVPR)},
  pages={9568--9578},
  year={2024},
  organization={IEEE}
}

@inproceedings{goyal2017vqa,
  title={Making the v in vqa matter: Elevating the role of image understanding in visual question answering},
  author={Goyal, Yash and Khot, Tejas and Summers-Stay, Douglas and Batra, Dhruv and Parikh, Devi},
  booktitle={Proceedings of the IEEE conference on computer vision and pattern recognition},
  pages={6904--6913},
  year={2017}
}

@article{cadene2019rubi,
  title={Rubi: Reducing unimodal biases for visual question answering},
  author={Cadene, Remi and Dancette, Corentin and Hedi, Ben-younes and Cord, Matthieu and Parikh, Devi},
  journal={Advances in neural information processing systems},
  volume={32},
  year={2019}
}

@inproceedings{dancette2021beyond,
  title={Beyond question-based biases: Assessing multimodal shortcut learning in visual question answering},
  author={Dancette, Corentin and Cadene, Remi and Teney, Damien and Cord, Matthieu},
  booktitle={2021 IEEE/CVF International Conference on Computer Vision (ICCV)},
  pages={1554--1563},
  year={2021},
  organization={IEEE}
}

@inproceedings{agrawal2018dont,
  title={Don't just assume; look and answer: Overcoming priors for visual question answering},
  author={Agrawal, Aishwarya and Batra, Dhruv and Parikh, Devi and Kembhavi, Aniruddha},
  booktitle={2018 IEEE/CVF Conference on Computer Vision and Pattern Recognition},
  pages={4971--4980},
  year={2018},
  organization={IEEE}
}

@inproceedings{zhang2026pathor1,
  title={Patho-r1: A multimodal reinforcement learning-based pathology expert reasoner},
  author={Zhang, Wenchuan and Zhang, Penghao and Guo, Jingru and Cheng, Tao and Chen, Jie and Zhang, Shuwan and Zhang, Zhang and Yi, Yuhao and Bu, Hong},
  booktitle={Proceedings of the AAAI Conference on Artificial Intelligence},
  volume={40},
  number={33},
  pages={28418--28426},
  year={2026}
}

@article{internvl35,
  title={Internvl3. 5: Advancing open-source multimodal models in versatility, reasoning, and efficiency},
  author={Wang, Weiyun and Gao, Zhangwei and Gu, Lixin and Pu, Hengjun and Cui, Long and Wei, Xingguang and Liu, Zhaoyang and Jing, Linglin and Ye, Shenglong and Shao, Jie and others},
  journal={arXiv preprint arXiv:2508.18265},
  year={2025}
}

@article{qwen3,
  title={Qwen3-vl technical report},
  author={Bai, Shuai and Cai, Yuxuan and Chen, Ruizhe and Chen, Keqin and Chen, Xionghui and Cheng, Zesen and Deng, Lianghao and Ding, Wei and Gao, Chang and Ge, Chunjiang and others},
  journal={arXiv preprint arXiv:2511.21631},
  year={2025}
}

@article{medgemma,
  title={Medgemma 1.5 technical report},
  author={Sellergren, Andrew and Gao, Chufan and Mahvar, Fereshteh and Kohlberger, Timo and Jamil, Fayaz and Traverse, Madeleine and Tono, Alberto and Sadjad, Bashir and Yang, Lin and Lau, Charles and others},
  journal={arXiv preprint arXiv:2604.05081},
  year={2026}
}

@article{asadi2026mirage,
  title={Mirage: The illusion of visual understanding},
  author={Asadi, Mohammad and O'Sullivan, Jack W and Cao, Fang and Nedaee, Tahoura and Rajabalifardi, Kamyar and Li, Fei-Fei and Adeli, Ehsan and Ashley, Euan},
  journal={arXiv preprint arXiv:2603.21687},
  year={2026}
}

@inproceedings{liu2026medicalgrounding,
  title={How do medical mllms fail? a study on visual grounding in medical images},
  author={Liu, Guimeng and Yu, Tianze and Ebrahimkhani, Somayeh and Lin, Shawn and Ng, Kok Pin and Cheung, Man},
  booktitle={International Conference on Learning Representations},
  volume={2026},
  pages={95215--95268},
  year={2026}
}

@article{zhang2026seepathology,
  title={Do Pathology Vision-Language Models Truly See Pathology?},
  author={Zhang, Chengyang and Zhang, Wenchuan and Li, Bo and Liu, Xinyu and Yang, Jiaming and Li, Mengran and Deng, Chenxun and Chen, Jie and Zhang, Yang and Ju, Wei and others},
  journal={arXiv preprint arXiv:2607.21065},
  year={2026}
}

@inproceedings{liang2025wsillava,
  title={Wsi-llava: A multimodal large language model for whole slide image},
  author={Liang, Yuci and Lyu, Xinheng and Chen, Wenting and Ding, Meidan and Zhang, Jipeng and He, Xiangjian and Wu, Song and Xing, Xiaohan and Yang, Sen and Wang, Xiyue and others},
  booktitle={2025 IEEE/CVF International Conference on Computer Vision (ICCV)},
  pages={22718--22727},
  year={2025},
  organization={IEEE}
}

@article{huang2026histoselect,
  title={Act Like a Pathologist: Tissue-Aware Whole Slide Image Reasoning},
  author={Huang, Wentao and Lyu, Weimin and Lou, Peiliang and Hu, Qingqiao and Hu, Xiaoling and Abousamra, Shahira and Han, Wenchao and Guo, Ruifeng and Zhou, Jiawei and Chen, Chao and others},
  journal={arXiv preprint arXiv:2603.00667},
  year={2026}
}

@inproceedings{chen2024wsivqa,
  title={Wsi-vqa: Interpreting whole slide images by generative visual question answering},
  author={Chen, Pingyi and Zhu, Chenglu and Zheng, Sunyi and Li, Honglin and Yang, Lin},
  booktitle={European Conference on Computer Vision},
  pages={401--417},
  year={2024},
  organization={Springer}
}

@inproceedings{gurnee2024space,
  title={Language Models Represent Space and Time},
  author={Gurnee, Wes and Tegmark, Max},
  booktitle={International Conference on Learning Representations},
  year={2024},
  url={https://openreview.net/forum?id=jE8xbmvFin}
}

@article{wiher2022decoding,
  title={On Decoding Strategies for Neural Text Generators},
  author={Wiher, Gian and Meister, Clara and Cotterell, Ryan},
  journal={Transactions of the Association for Computational Linguistics},
  volume={10},
  pages={997--1012},
  year={2022},
  doi={10.1162/tacl_a_00502},
  url={https://aclanthology.org/2022.tacl-1.58/}
}

@inproceedings{brown2020fewshot,
  title={Language Models are Few-Shot Learners},
  author={Brown, Tom and Mann, Benjamin and Ryder, Nick and Subbiah, Melanie and Kaplan, Jared D and Dhariwal, Prafulla and Neelakantan, Arvind and Shyam, Pranav and Sastry, Girish and Askell, Amanda and others},
  booktitle={Advances in Neural Information Processing Systems},
  volume={33},
  year={2020},
  url={https://proceedings.neurips.cc/paper_files/paper/2020/hash/1457c0d6bfcb4967418bfb8ac142f64a-Abstract.html}
}
\bibliographystyle{iclr2027_conference}
\clearpage
\appendix

\raggedbottom
\makeatletter
\setlength{\@fptop}{0pt}
\setlength{\@fpsep}{10pt}
\setlength{\@fpbot}{0pt}
\setlength{\@dblfptop}{0pt}
\setlength{\@dblfpsep}{10pt}
\setlength{\@dblfpbot}{0pt}
\makeatother

\section{Discussion of Related Work}
\label{app:prior-work-distinction}

\begin{table}[H]
  \centering
  \caption{\textbf{Comparison of visual-evidence evaluation in related work.} Paired decisions refer to tests of both images with different correct answers.}
  \label{tab:related-work-comparison}
  \begingroup
\arrayrulecolor{black}
\fontsize{8.5}{10.3}\selectfont
\setlength{\tabcolsep}{2pt}
\renewcommand{\arraystretch}{1.08}
\begin{tabularx}{\linewidth}{@{}
  >{\hsize=1.34\hsize\raggedright\arraybackslash}X
  >{\hsize=0.78\hsize\raggedright\arraybackslash}X
  >{\hsize=0.99\hsize\raggedright\arraybackslash}X
  >{\hsize=0.94\hsize\raggedright\arraybackslash}X
  >{\hsize=1.10\hsize\raggedright\arraybackslash}X
  >{\hsize=0.95\hsize\raggedright\arraybackslash}X
  >{\hsize=0.90\hsize\raggedright\arraybackslash}X@{}}
\toprule
\textbf{Study} & \textbf{Input setting} & \textbf{Model coverage} & \textbf{Region benchmark} & \textbf{Evidence analyses} & \textbf{Paired decisions} & \textbf{Training analysis} \\
\midrule
\citep{rahmanzadehgervi2024blind}
& Synthetic images
& General-purpose image-input MLLMs
& ---
& Perception; geometric controls
& ---
& Circle-task fine-tuning \\
\addlinespace[4pt]
MMVP\citep{tong2024eyes}
& Natural images
& Image-input MLLMs; CLIP/DINO encoders
& ---
& CLIP--DINO representations; failure patterns
& CLIP-blind pairs; both-answer correctness
& MoF training and fine-tuning \\
\addlinespace[4pt]
MIRAGE \citep{asadi2026mirage}
& General and medical images/videos
& General image/video MLLMs
& ---
& Image removal; mirage/guessing controls
& ---
& Text-only fine-tuning \\
\addlinespace[4pt]
VGMED \citep{liu2026medicalgrounding}
& Medical images
& General and medical MLLMs
& VGMED: medical bounding boxes
& Attention alignment; attention knockout
& ---
& Encoder-retraining control \\
\addlinespace[4pt]
PathBind\citep{zhang2026seepathology}
& Pathology images
& General and domain-tuned MLLMs
& PathBind: entity-level regions
& Image dependence; attention grounding
& Unpaired image replacement
& General vs.\ pathology checkpoints \\
\midrule
\textbf{Ours}
& \textbf{Native gigapixel WSIs}
& \textbf{WSI-input PMLLMs; image-input references}
& \textbf{VAPath}: 3,605 QA; 19,956 visual anchors
& Interventions; attention; causal influence; retrieval; stage-wise probes
& Fixed questions and options; different diagnoses
& Controlled before/after SFT; three models, two corpora \\
\bottomrule
\end{tabularx}
\endgroup{}
\end{table}

\begingroup 
Our work combines a WSI--QA--ROI benchmark with multi-method analysis of native gigapixel WSI pipelines (Table~\ref{tab:related-work-comparison}). Beyond identifying questions that require visual evidence, we examine whether pathology-relevant information can be localized, recovered from model representations, and reflected in diagnostic decisions. Matched slide pairs hold questions and options fixed while changing the correct diagnosis, directly testing slide-specific visual reliance. Controlled instruction tuning further examines how answer fitting relates to visual contribution.
\endgroup 

\section{Experimental Setup}
\label{app:implementation}

\subsection{Baseline implementations, checkpoints, and inputs}
\label{app:baseline-details}

We evaluate each model using its official implementation whenever available. Table~\ref{tab:baseline-implementation} lists the official repositories and released checkpoints used for evaluation. We abbreviate the HistoSelect-SlideChat and HistoSelect-WSI-LLaVA checkpoints as HistoSelect-S and HistoSelect-W, respectively.

\paragraph{Visual inputs.}
SlideChat and both HistoSelect configurations use CONCH patch features extracted from $224\times224$ tissue patches at $20\times$ magnification. SlideChat processes these features through its slide encoder and projector, whereas HistoSelect-SlideChat and HistoSelect-WSI-LLaVA use HistoSelect's selection module. WSI-LLaVA uses aggregated Gigapath slide representations passed through its projector. Patho-R1, InternVL3.5, Qwen3-VL, and MedGemma-1.5 use thumbnails of the entire WSI. Patho-R1, Qwen3-VL, and MedGemma-1.5 process these thumbnails with their checkpoints' official image processors; InternVL3.5 uses its official dynamic-tiling pipeline. For models using patch features, we preserve the released slide-token order and modify only the content-bearing patch features under counterfactual interventions. Features are cached before intervention so that the slide aggregator, projection module, and language model are re-evaluated under each condition. For conventional image-input MLLMs, we retain the model-specific image processor and replace only the raster image input.
\begin{table*}[ht]
  \centering
  \scriptsize
  \setlength{\tabcolsep}{3pt}

  \caption{\textbf{Official repositories, checkpoints, and parameter counts of evaluated models.}}

  \label{tab:baseline-implementation}

  \begingroup
\hypersetup{hidelinks}
\urlstyle{same}
\fontsize{8}{10}\selectfont
\setlength{\tabcolsep}{4pt}
\renewcommand{\arraystretch}{1.12}
\begin{tabular*}{\textwidth}{@{\extracolsep{\fill}}lcll@{}}
\toprule
\textbf{Model} & \textbf{Parameters} & \textbf{Official repository} & \textbf{Official checkpoint} \\
\midrule
\textbf{SlideChat} & 7B
& \mbox{\href{https://github.com/uni-medical/SlideChat}{uni-medical/SlideChat}}
& \mbox{\href{https://huggingface.co/General-Medical-AI/SlideChat_Weight/blob/main/stage2_pth/mp_rank_00_model_states.pt}{General-Medical-AI/SlideChat Weight}} \\
\addlinespace[6pt]
\textbf{WSI-LLaVA} & 7B
& \mbox{\href{https://github.com/XinhengLyu/WSI-LLaVA}{XinhengLyu/WSI-LLaVA}}
& \mbox{\href{https://huggingface.co/Lucas-yuc/wsi-llava-v1.5-7b-e1}{\nolinkurl{Lucas-yuc/wsi-llava-v1.5-7b-e1}}} \\
\addlinespace[6pt]
\textbf{HistoSelect-SlideChat} & 7B
& \mbox{\href{https://github.com/winston52/HistoSelect}{winston52/HistoSelect}}
& \mbox{\href{https://drive.google.com/drive/folders/1x9Pyh--tb7vowRRPh6N6sUQRQruleTx9?usp=sharing}{\nolinkurl{histoselect_slidechat.pth}}} \\
\addlinespace[6pt]
\textbf{HistoSelect-WSI-LLaVA} & 7B
& \mbox{\href{https://github.com/winston52/HistoSelect}{winston52/HistoSelect}}
& \mbox{\href{https://drive.google.com/drive/folders/1x9Pyh--tb7vowRRPh6N6sUQRQruleTx9?usp=sharing}{\nolinkurl{histoselect_wsi-llava.pth}}} \\
\midrule
\textbf{Patho-R1} & 7B
& \mbox{\href{https://github.com/Wenchuan-Zhang/Patho-R1}{Wenchuan-Zhang/Patho-R1}}
& \mbox{\href{https://huggingface.co/WenchuanZhang/Patho-R1-7B}{WenchuanZhang/Patho-R1-7B}} \\
\addlinespace[6pt]
\textbf{InternVL3.5} & 8B
& \mbox{\href{https://github.com/OpenGVLab/InternVL}{OpenGVLab/InternVL}}
& \mbox{\href{https://huggingface.co/OpenGVLab/InternVL3_5-8B}{\nolinkurl{OpenGVLab/InternVL3_5-8B}}} \\
\addlinespace[6pt]
\textbf{Qwen3-VL} & 8B
& \mbox{\href{https://github.com/QwenLM/Qwen3-VL}{QwenLM/Qwen3-VL}}
& \mbox{\href{https://huggingface.co/Qwen/Qwen3-VL-8B-Instruct}{Qwen/Qwen3-VL-8B-Instruct}} \\
\addlinespace[6pt]
\textbf{MedGemma-1.5} & 4B
& \mbox{\href{https://github.com/Google-Health/medgemma}{Google-Health/medgemma}}
& \mbox{\href{https://huggingface.co/google/medgemma-1.5-4b-it}{google/medgemma-1.5-4b-it}} \\
\bottomrule
\end{tabular*}
\endgroup{}

\end{table*}

\paragraph{Checkpoint loading and decoding.}
All checkpoints are evaluated in inference mode using the official released tokenizers and processors. We use deterministic decoding with temperature $0$ for answer generation and compute candidate likelihoods or answer margins under teacher forcing when required. Across Full, Blank, and Replaced conditions, we keep the prompt format, candidate order, maximum generation length, and image-token budget identical. The Text-only condition removes visual inputs and therefore does not use an image-token budget. For slide replacement experiments, donor slides are sampled from the same evaluation source with disjoint patient identities and processed using the same preprocessing pipeline as the original slides.

\subsection{Scope of evaluated models}

\label{app:model-scope}

Our evaluation focuses on pathology multimodal large language models (PMLLMs) that directly process whole-slide images or WSI-derived visual representations for question answering. We distinguish these models from conventional image-input pathology MLLMs, which operate on cropped or rasterized images rather than native WSI inputs. The latter models are included only as reference baselines to characterize the difference between WSI-oriented and image-input multimodal systems.

For WSI-based models, we evaluate each model according to its available implementation and representation design. SlideChat is used as the primary baseline for spatial and causal analyses because it is a representative open-source WSI PMLLM with publicly available training data and inference pipeline. HistoSelect is further included for comparison because it adopts the same publicly available instruction-tuning data, enabling a controlled analysis of model behavior under related training conditions. 

Not all WSI PMLLMs support spatial intervention analysis. In particular, WSI-LLaVA uses precomputed Gigapath slide representations in its released inference pipeline. These slide-level representations aggregate patch information before model input and do not preserve the original patch-level spatial correspondence required for controlled region-level intervention. Therefore, WSI-LLaVA is evaluated in prediction-based analyses but is not included in spatial causal intervention experiments.

For conventional pathology foundation model pipelines and MIL-based methods, we do not include them as primary PMLLM comparisons. MIL approaches generally provide slide-level prediction through learned aggregation rather than generating answers conditioned on open-ended visual question prompts, and therefore cannot be directly evaluated under the same MCQ-based VQA framework.

\subsection{Treatment of existing WSI benchmarks}

\label{app:benchmark-processing}

Existing WSI benchmarks differ in answer formats, slide identifiers, and task formulations. We convert each sample into a unified tuple $(I,q,\mathcal{A},y^*,g)$, where $I$ denotes the slide, $q$ the question, $\mathcal{A}$ the ordered semantic answer set, $y^*$ the correct semantic label, and $g$ the patient identifier. Answer strings are normalized by lower-casing, whitespace normalization, option-marker removal, and dataset-specific alias mapping. These transformations are used only for output evaluation and do not introduce additional clinical information into the model input. 
\subsection{VAPath construction}
\label{app:vapath}

\paragraph{Dataset composition.}

VAPath is a curated whole-slide image question-answering benchmark with explicit visual anchors. The dataset contains 3,605 WSI--QA--ROI samples from 3,556 unique WSIs and 2,940 case entities. It covers five sources: BCNB, BRACS, CAMELYON+, TCGA, and SARC, with TCGA comprising breast, kidney, and lung cancer cohorts. Table~\ref{tab:vapath-stats} summarizes the source-level composition, ROI annotation releases, and histological tasks.

\begin{table}[ht]
  \centering
  \caption{\textbf{VAPath sources, ROI annotation releases, histological tasks, and dataset composition.}}
  \label{tab:vapath-stats}
  \begingroup
\hypersetup{hidelinks}
\fontsize{8}{10}\selectfont
\setlength{\tabcolsep}{2pt}
\renewcommand{\arraystretch}{1.12}
\begin{tabularx}{\linewidth}{@{}>{\raggedright\arraybackslash}p{0.13\linewidth}>{\raggedright\arraybackslash}p{0.26\linewidth}>{\raggedright\arraybackslash}X c r r r r@{}}
\toprule
VAPath source & ROI source / release & Histological task & \#Class & Samples & WSIs & Patients & ROIs \\
\midrule
BCNB & Tumor-region annotations in the \href{https://bupt-ai-cz.github.io/BCNB/}{original BCNB release} & Breast tumor type & 3 & 974 & 974 & 974 & 8,640 \\
\addlinespace[4pt]
BRACS & Lesion-region annotations in the \href{https://www.bracs.icar.cnr.it/download/}{original BRACS release} & Breast lesion classification & 3; 7 & 132 & 83 & 56 & 2,278 \\
\addlinespace[4pt]
CAMELYON+ & Pixel-level annotations in \href{https://doi.org/10.57760/sciencedb.16442}{CAMELYON+} & Lymph-node metastasis classification & 4 & 459 & 459 & 283 & 5,160 \\
\addlinespace[4pt]
TCGA & \href{https://zenodo.org/records/5320076}{Manual annotations in TCGA} & Breast cancer subtype; renal cell carcinoma subtype; lung cancer subtype & 2 & 1,301 & 1,301 & 1,229 & 2,308 \\
\addlinespace[4pt]
SARC & Private cohort & Sarcoma subtype & 5 & 739 & 739 & 398 & 1,570 \\
\midrule
Total & --- & --- & --- & 3,605 & 3,556 & 2,940 & 19,956 \\
\bottomrule
\end{tabularx}
\endgroup{}
\end{table}

\begin{figure*}[t]
  \centering
  \includegraphics[width=0.95\textwidth]{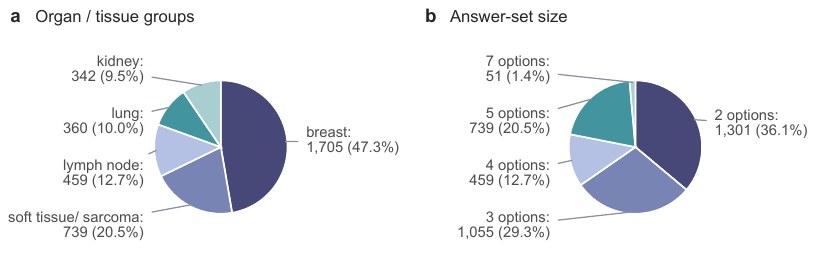}
  \caption{\textbf{VAPath composition by organ group and answer-set size.} (a) Organ/tissue-group composition. (b) Number of answer options per sample. Direct labels report the sample count and percentage of the 3,605-sample release; labels for small wedges use guide lines.}
  \label{fig:vapath-composition}
\end{figure*}

\paragraph{Annotation representation and harmonization.}

VAPath consolidates heterogeneous spatial annotations from multiple pathology sources into a unified polygon-based representation. For the public sources BCNB, BRACS, CAMELYON+, and TCGA, we retain ROI annotations from the original dataset releases or separately published annotation resources, as linked in Table~\ref{tab:vapath-stats}. These annotations were generated under source-specific annotation protocols with documented human supervision and quality-control procedures, providing a reliable and traceable foundation for benchmark construction.

For the private SARC cohort, ROI annotations were newly generated through a blinded pathology annotation process. Regions were independently annotated by attending pathologists and subsequently reviewed by a senior pathologist with more than 10 years of diagnostic experience to ensure annotation consistency and clinical relevance.

To enable unified spatial analysis, all retained ROI contours are converted into normalized coordinates relative to the original WSI dimensions and stored using a consistent polygon representation across sources. After harmonization and quality filtering, VAPath contains 19,956 polygon contours, which serve as explicit visual anchors for ROI-based evaluation.

\paragraph{Question construction and quality control.}

VAPath questions are constructed from visually observable morphological patterns and do not use pathology reports, demographics, treatment history, or other non-visual metadata. We design 12 question templates covering major diagnostic tasks, including tumor subtyping, lesion classification, metastasis assessment, and cancer subtype identification (Table~\ref{tab:vapath-question-templates}). Each question is paired with a fixed semantic option set, and the correct answer is determined by the corresponding slide-level annotation.

After automated preprocessing, candidate samples undergo quality control to ensure reliable visual evidence and task consistency. All candidate samples are independently reviewed by two pathologists, with disagreements resolved through consensus discussion with a senior consultant pathologist. The quality-control process removes samples with incompatible labels or spatial annotations, including BRACS samples whose filtered regions do not match the target classification space, CAMELYON+ contours corresponding to normal or exclusion regions, and non-diagnostic marker annotations in TCGA. Spatial annotations are further validated by removing invalid polygons and clipping partially out-of-bound contours to WSI boundaries. Samples with ambiguous diagnosis, insufficient visual support, duplicate content, or potential non-visual shortcuts are excluded.

For the final dataset, answer options and labels are normalized to lowercase semantic strings. Within identical option sets, option orders are deterministically shuffled with fixed seed to balance answer positions while preserving the original task definition. The final 3,605 WSI--QA--ROI samples pass the quality-control procedure and are used for evaluation.

\begin{figure*}[t]
  \centering
  \begin{minipage}[t]{0.318\textwidth}\vspace{0pt}
    \includegraphics[width=\linewidth]{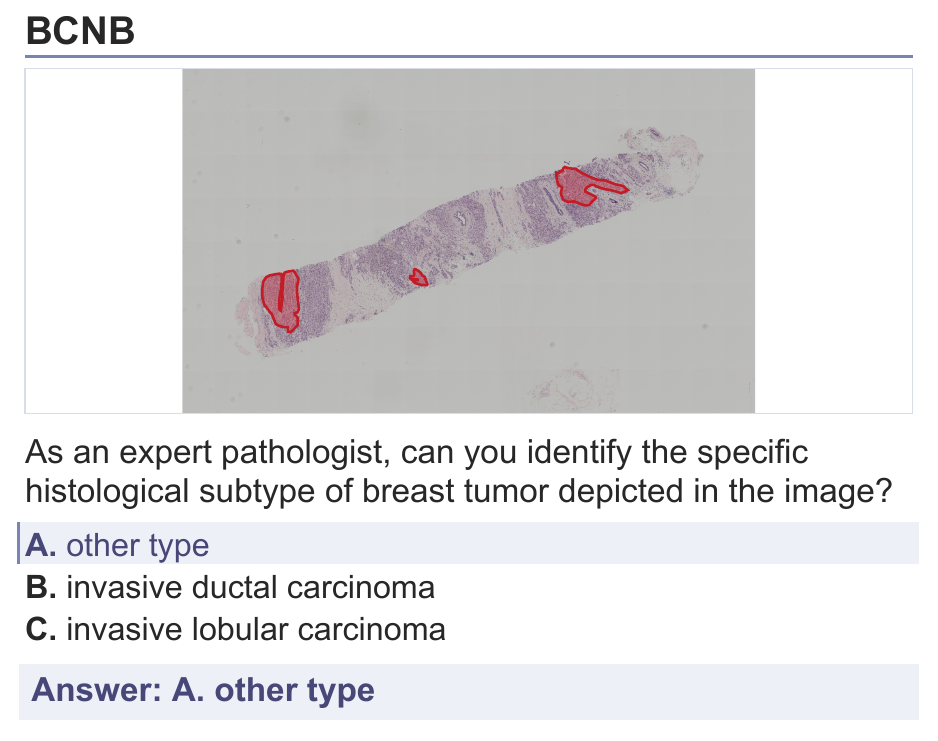}
  \end{minipage}\hfill
  \begin{minipage}[t]{0.318\textwidth}\vspace{0pt}
    \includegraphics[width=\linewidth]{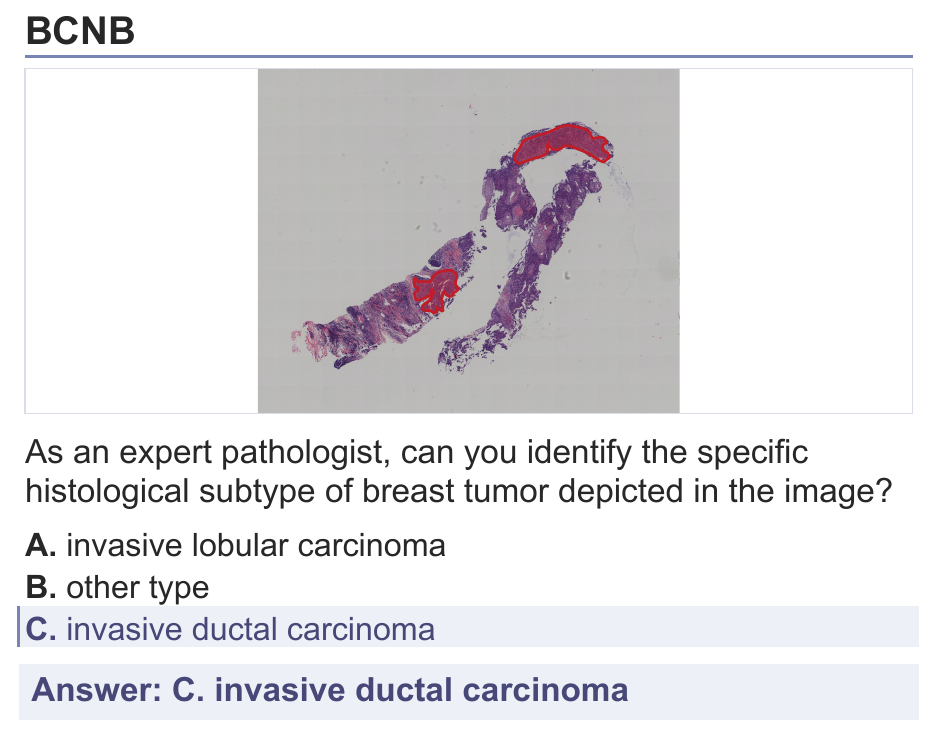}
  \end{minipage}\hfill
  \begin{minipage}[t]{0.318\textwidth}\vspace{0pt}
    \includegraphics[width=\linewidth]{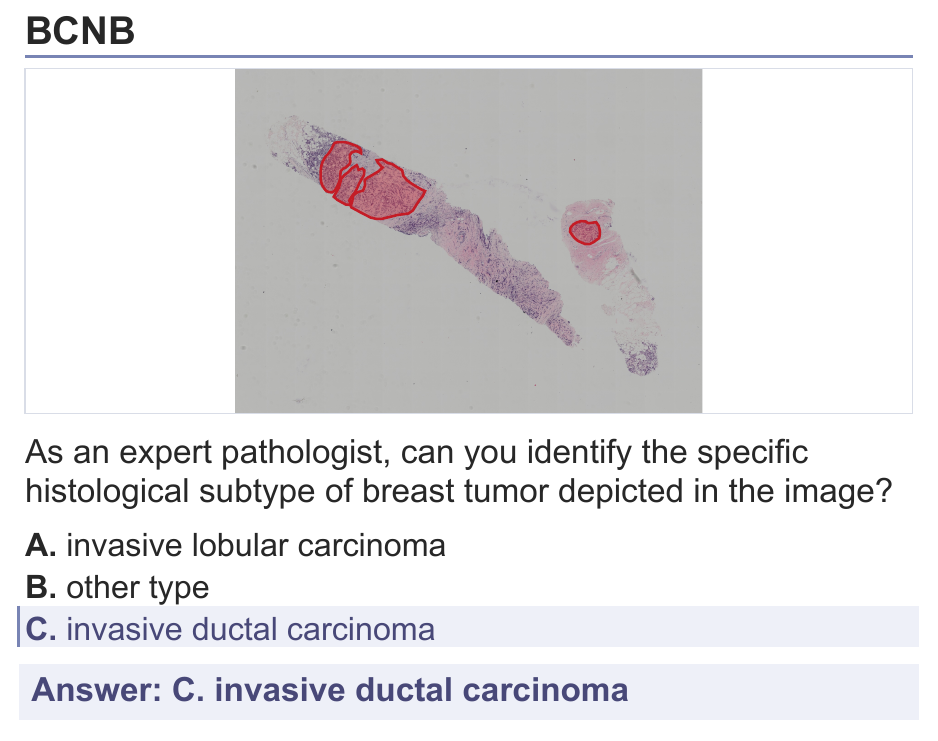}
  \end{minipage}

  \vspace{5pt}
  \begin{minipage}[t]{0.318\textwidth}\vspace{0pt}
    \includegraphics[width=\linewidth]{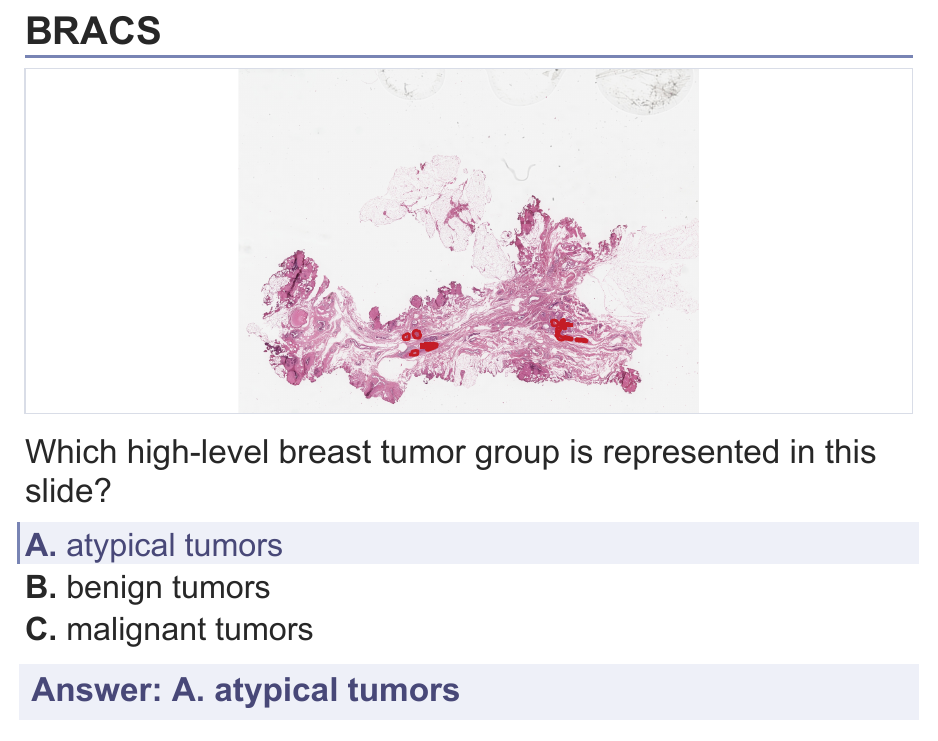}
  \end{minipage}\hfill
  \begin{minipage}[t]{0.318\textwidth}\vspace{0pt}
    \includegraphics[width=\linewidth]{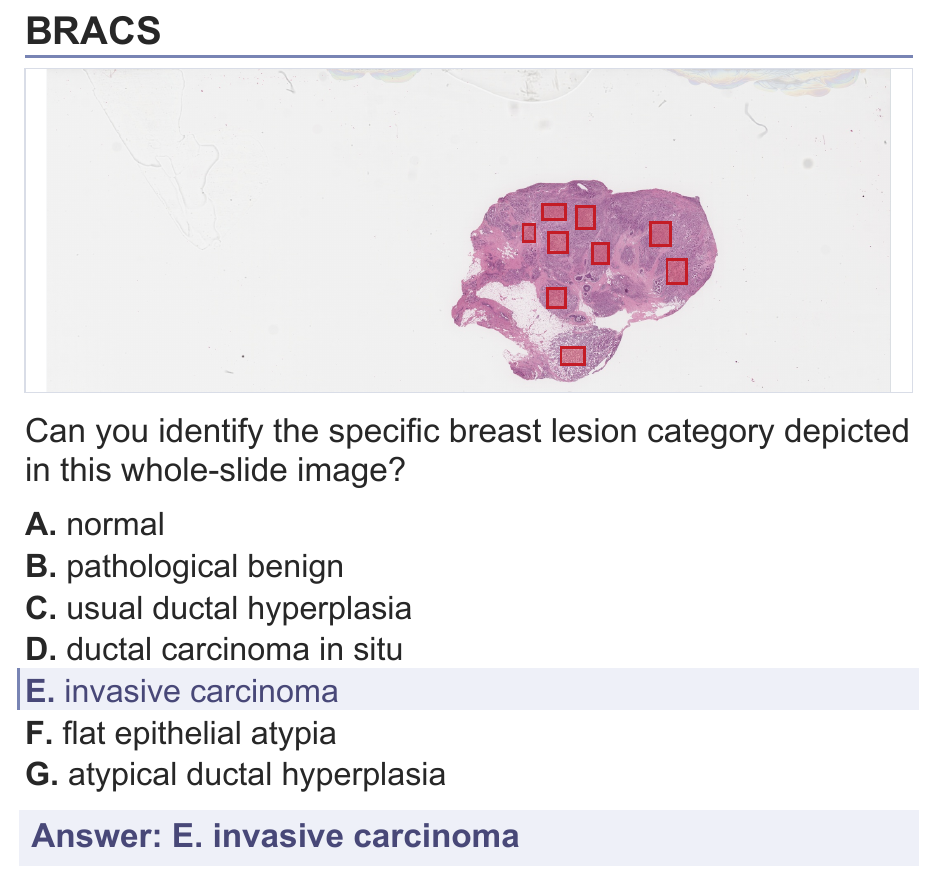}
  \end{minipage}\hfill
  \begin{minipage}[t]{0.318\textwidth}\vspace{0pt}
    \includegraphics[width=\linewidth]{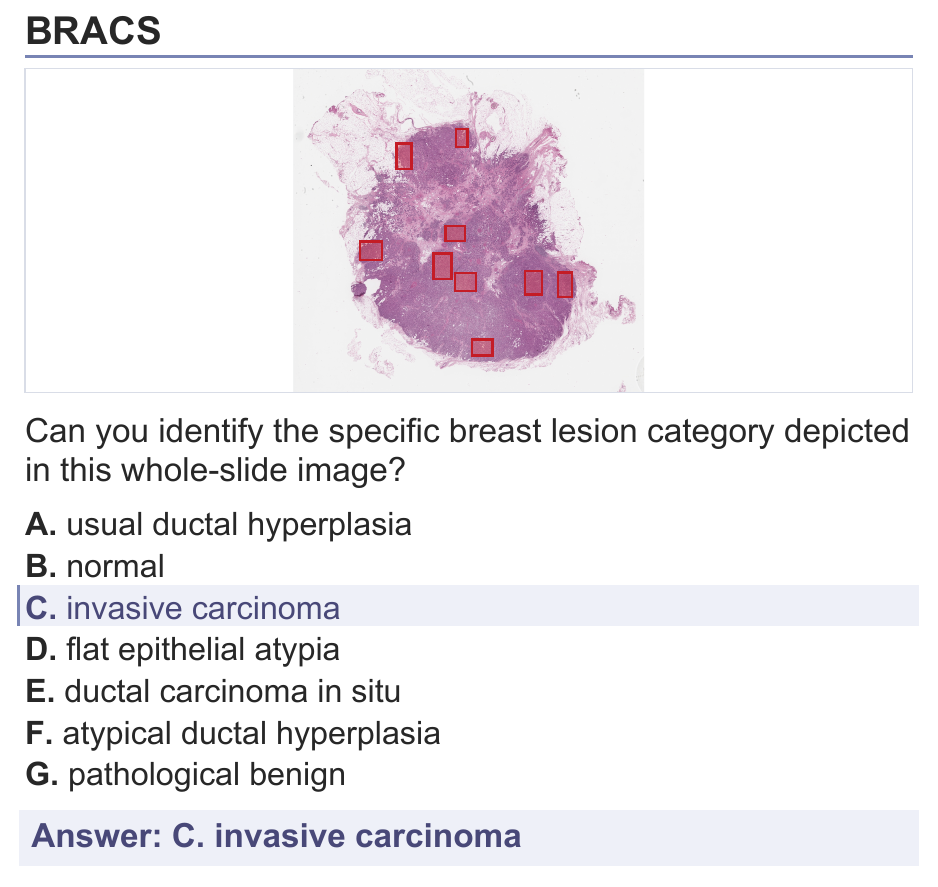}
  \end{minipage}

  \vspace{5pt}
  \begin{minipage}[t]{0.318\textwidth}\vspace{0pt}
    \includegraphics[width=\linewidth]{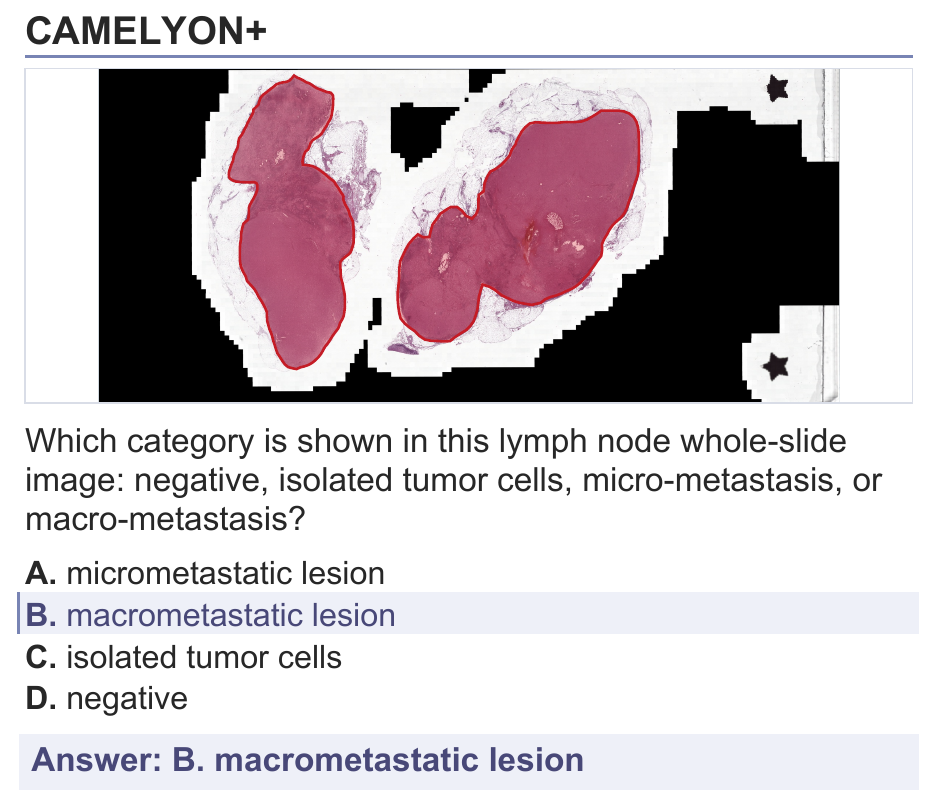}
  \end{minipage}\hfill
  \begin{minipage}[t]{0.318\textwidth}\vspace{0pt}
    \includegraphics[width=\linewidth]{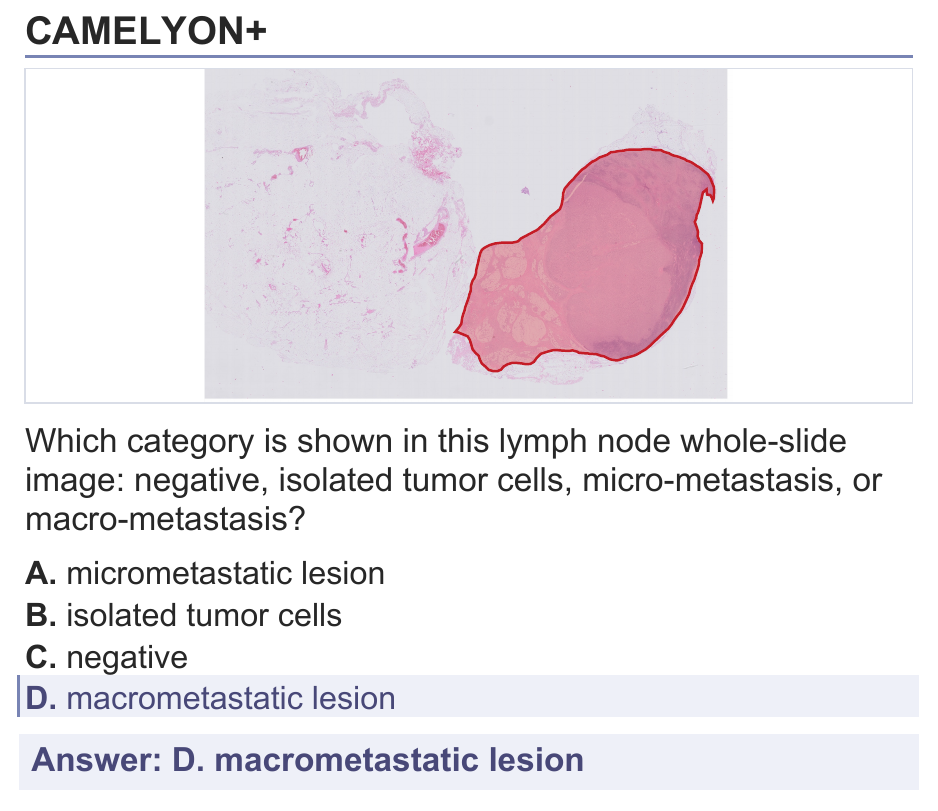}
  \end{minipage}\hfill
  \begin{minipage}[t]{0.318\textwidth}\vspace{0pt}
    \includegraphics[width=\linewidth]{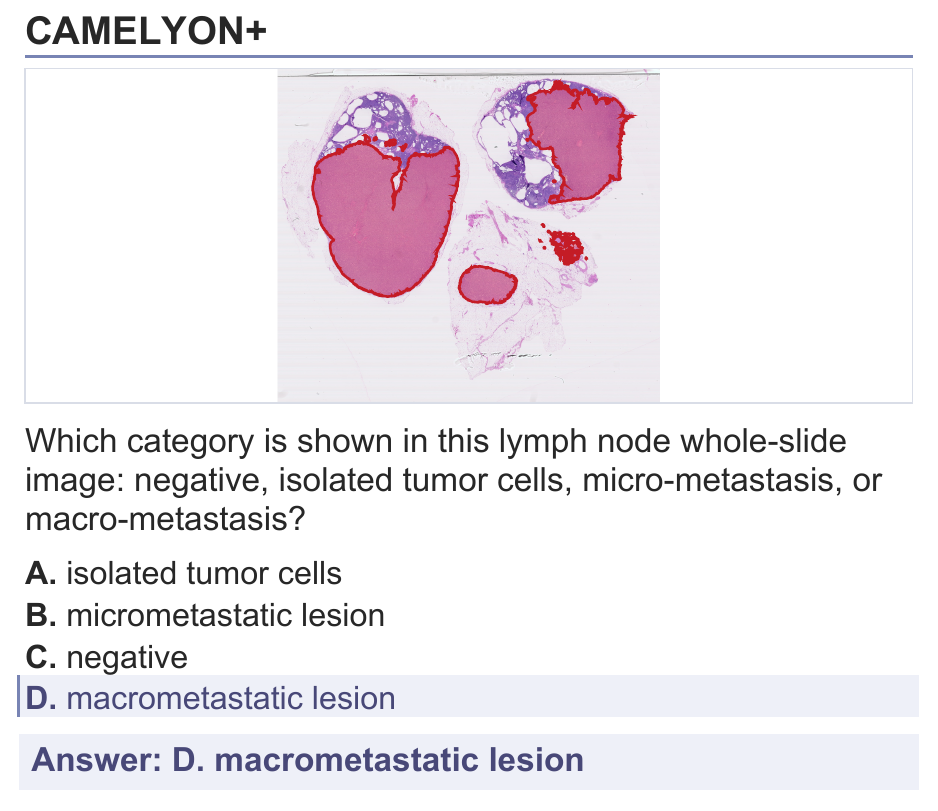}
  \end{minipage}
  \caption{\textbf{Representative VAPath samples: BCNB, BRACS, and CAMELYON+.} Rows correspond to one source each and show three examples with their WSI thumbnails, spatial annotations, questions, candidate options, and correct answers.}
  \label{fig:vapath-examples}
\end{figure*}

\begin{figure*}[t]
  \centering
  \begin{minipage}[t]{0.318\textwidth}\vspace{0pt}
    \includegraphics[width=\linewidth]{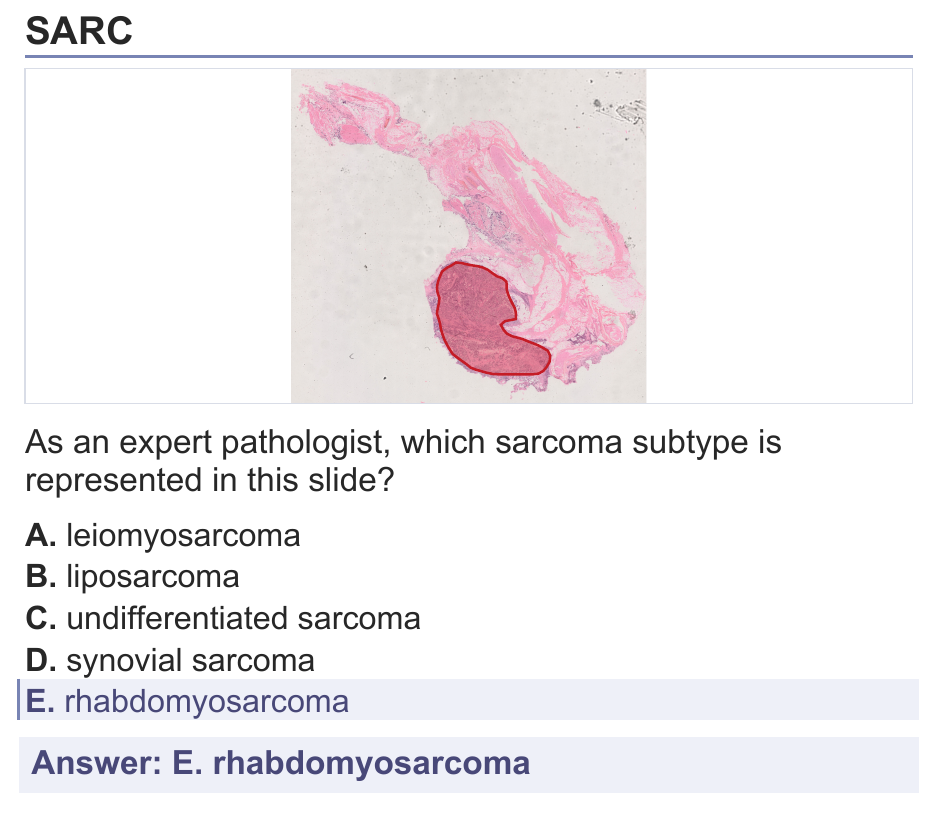}
  \end{minipage}\hfill
  \begin{minipage}[t]{0.318\textwidth}\vspace{0pt}
    \includegraphics[width=\linewidth]{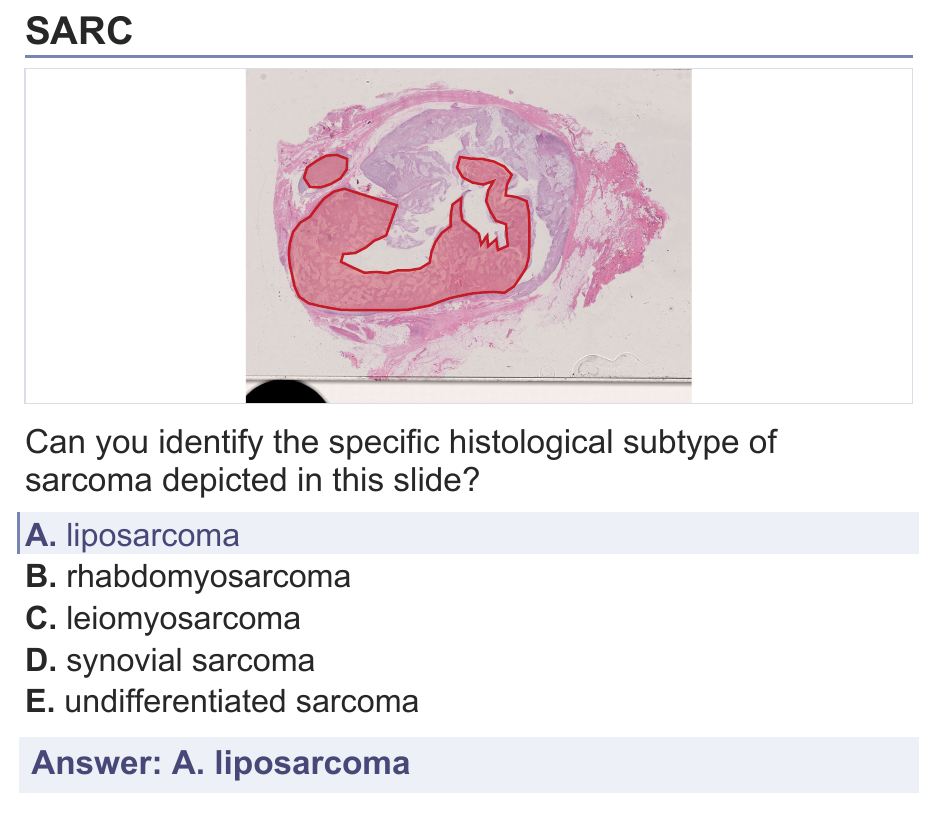}
  \end{minipage}\hfill
  \begin{minipage}[t]{0.318\textwidth}\vspace{0pt}
    \includegraphics[width=\linewidth]{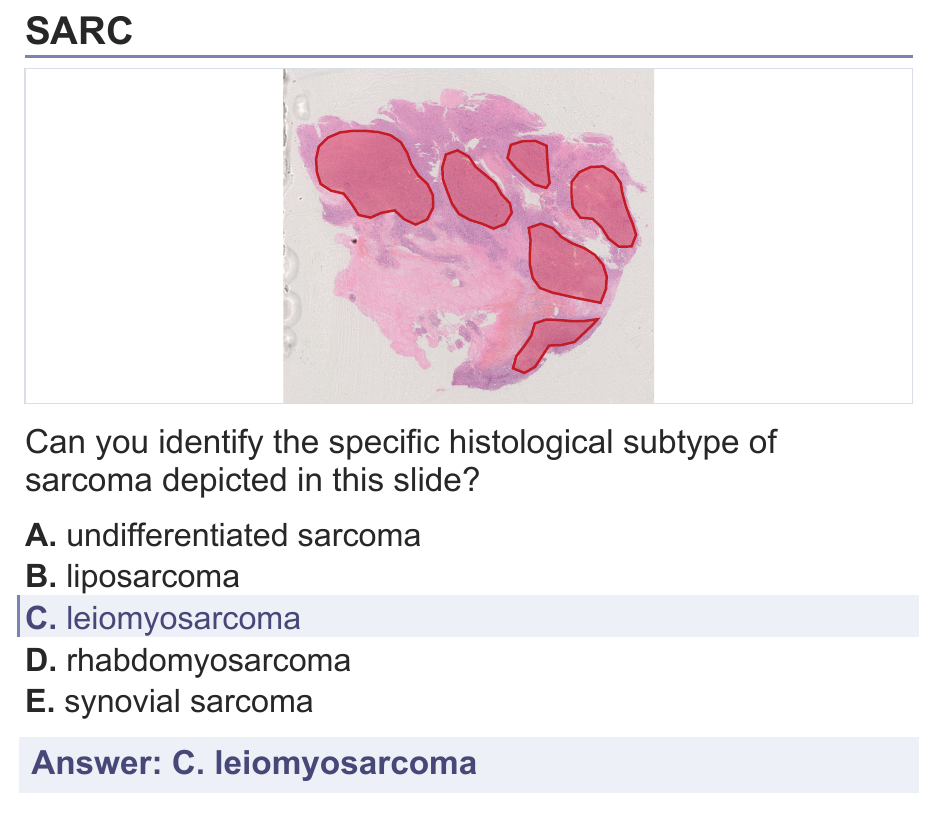}
  \end{minipage}

  \vspace{5pt}
  \begin{minipage}[t]{0.318\textwidth}\vspace{0pt}
    \includegraphics[width=\linewidth]{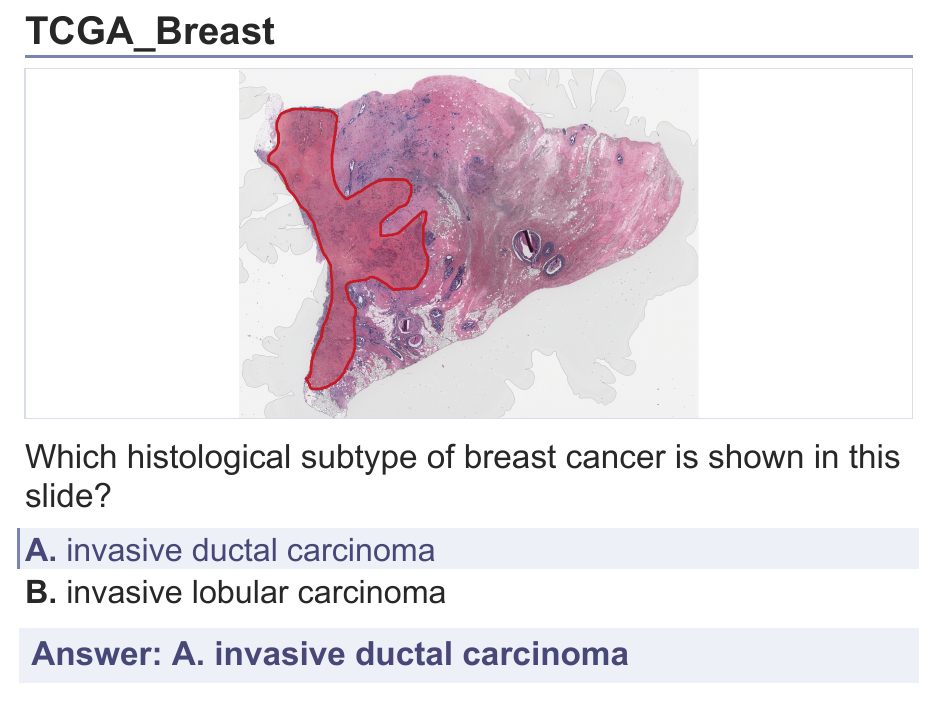}
  \end{minipage}\hfill
  \begin{minipage}[t]{0.318\textwidth}\vspace{0pt}
    \includegraphics[width=\linewidth]{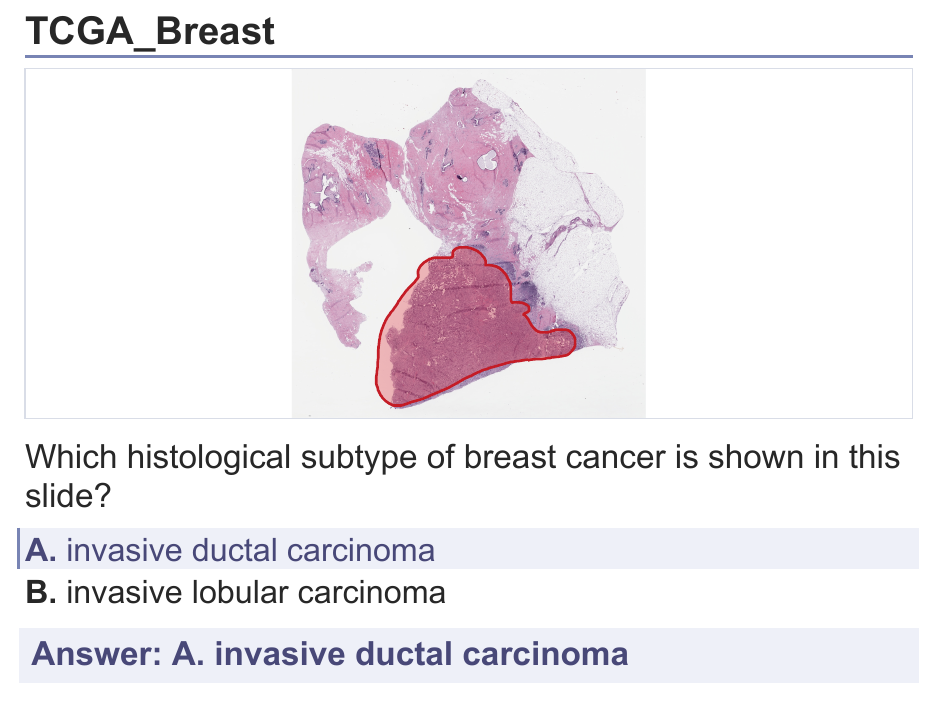}
  \end{minipage}\hfill
  \begin{minipage}[t]{0.318\textwidth}\vspace{0pt}
    \includegraphics[width=\linewidth]{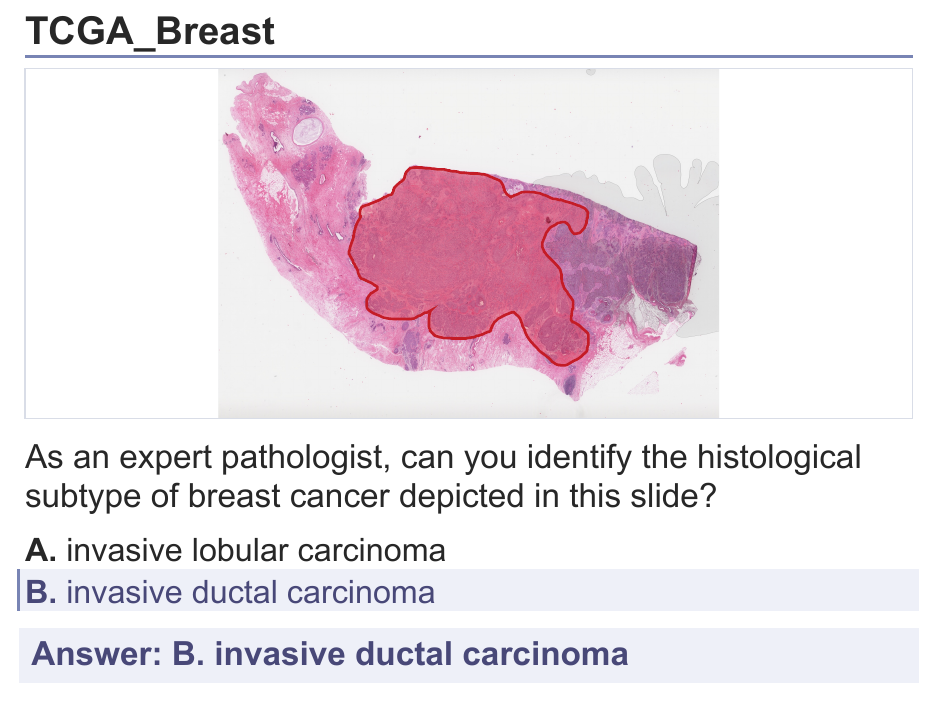}
  \end{minipage}
  \caption{\textbf{Representative VAPath samples: SARC and TCGA-Breast.} The top row contains sarcoma-subtype examples; the bottom row contains breast cancer histological-subtype examples.}
  \label{fig:vapath-examples-sarc-brca}
\end{figure*}

\begin{figure*}[t]
  \centering
  \begin{minipage}[t]{0.318\textwidth}\vspace{0pt}
    \includegraphics[width=\linewidth]{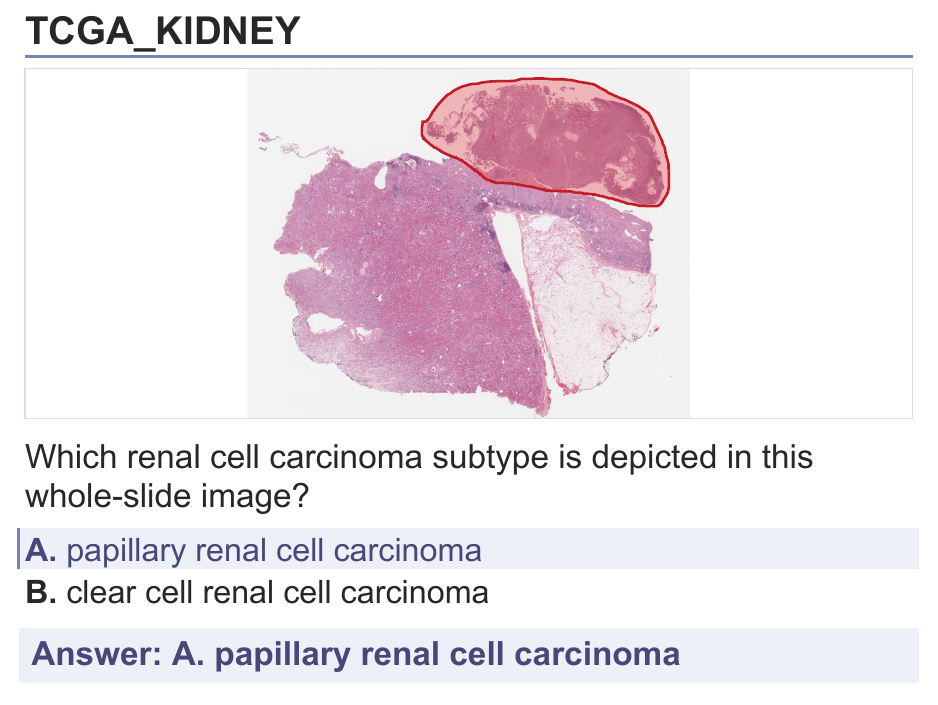}
  \end{minipage}\hfill
  \begin{minipage}[t]{0.318\textwidth}\vspace{0pt}
    \includegraphics[width=\linewidth]{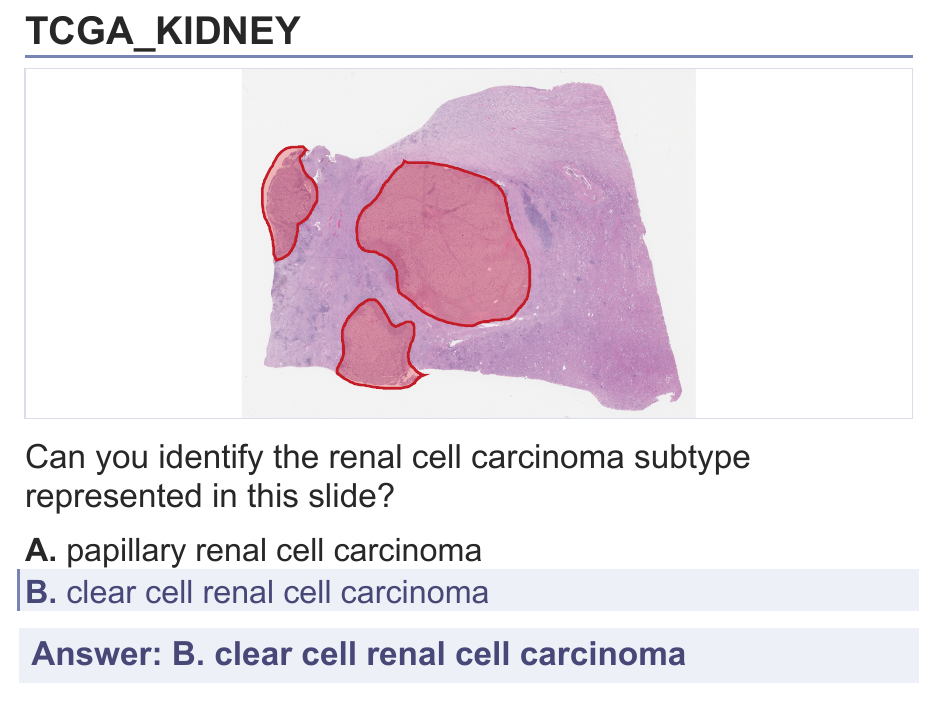}
  \end{minipage}\hfill
  \begin{minipage}[t]{0.318\textwidth}\vspace{0pt}
    \includegraphics[width=\linewidth]{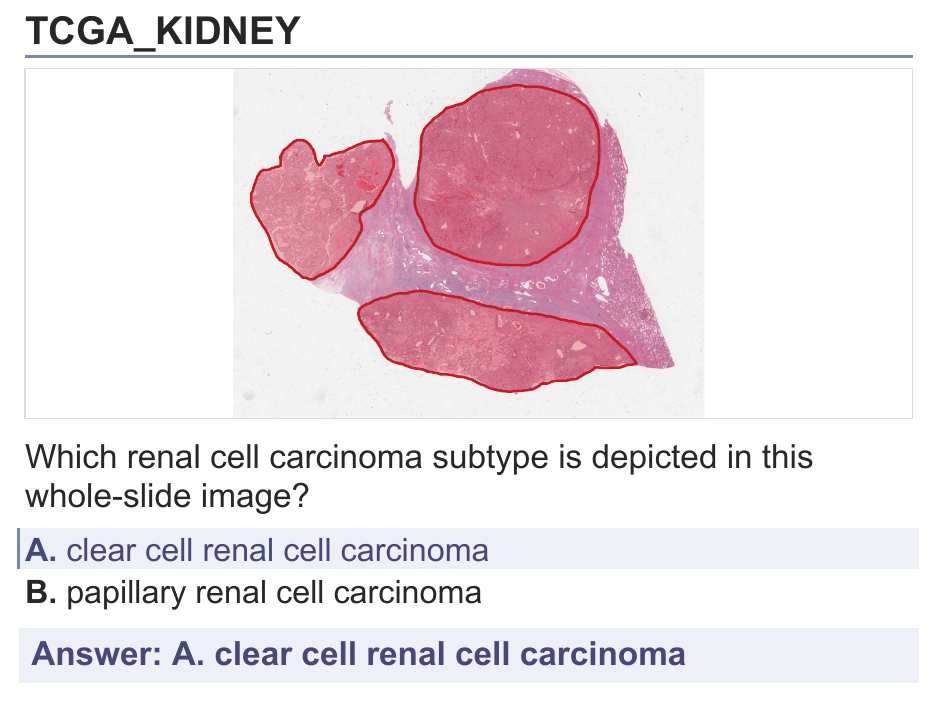}
  \end{minipage}

  \vspace{5pt}
  \begin{minipage}[t]{0.318\textwidth}\vspace{0pt}
    \includegraphics[width=\linewidth]{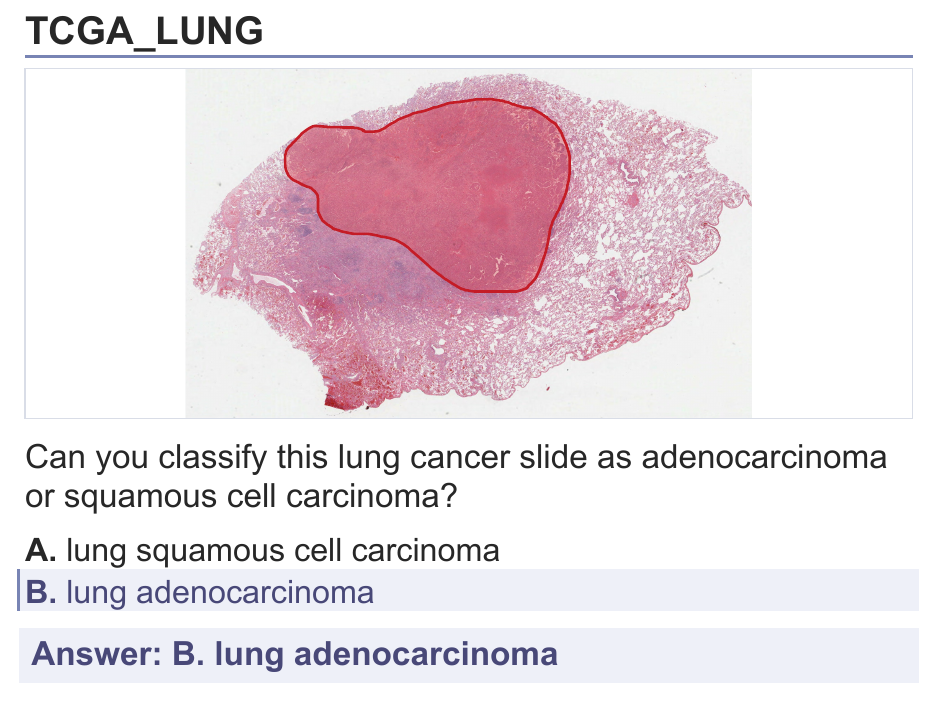}
  \end{minipage}\hfill
  \begin{minipage}[t]{0.318\textwidth}\vspace{0pt}
    \includegraphics[width=\linewidth]{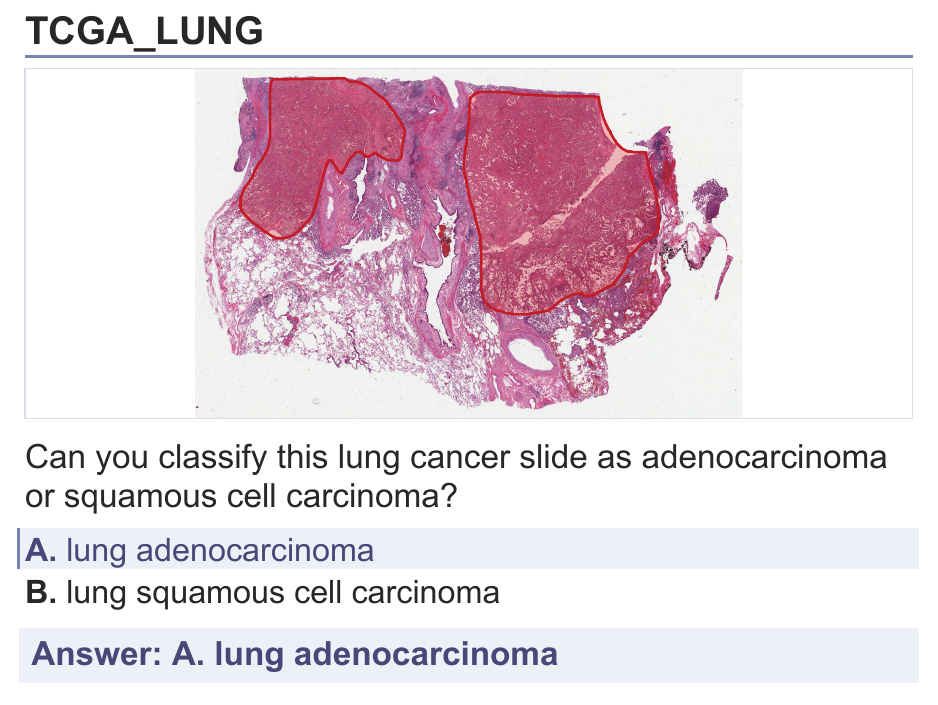}
  \end{minipage}\hfill
  \begin{minipage}[t]{0.318\textwidth}\vspace{0pt}
    \includegraphics[width=\linewidth]{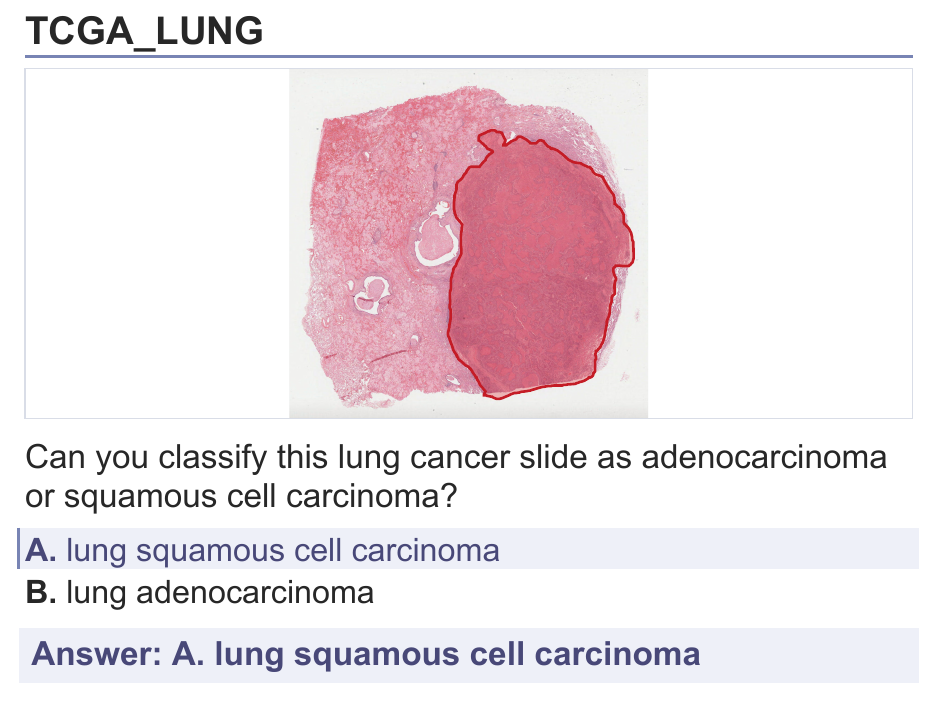}
  \end{minipage}
  \caption{\textbf{Representative VAPath samples: TCGA-Kidney and TCGA-Lung.} The top row contains renal cell carcinoma examples; the bottom row contains lung cancer histological-subtype examples.}
  \label{fig:vapath-examples-tcga}
\end{figure*}

\paragraph{Representative samples.}
Figures~\ref{fig:vapath-examples}--\ref{fig:vapath-examples-tcga} show representative samples for VAPath. Each sample card preserves the WSI thumbnail, the spatial annotation, the visually grounded question, the candidate options, and the correct answer.

\begin{table*}[h]
  \centering
  \scriptsize
  \renewcommand{\arraystretch}{1.15}
  \setlength{\tabcolsep}{4pt}
  
  \caption{\textbf{Question templates used in VAPath.}
  Templates are instantiated according to the corresponding pathology task while preserving the same visual evidence requirement.}
  
  \label{tab:vapath-question-templates}
  
  \begin{tabularx}{\textwidth}{@{}>{\raggedright\arraybackslash}p{0.20\textwidth}>{\raggedright\arraybackslash}X@{}}
  \toprule
  Task category & Question template \\
  \midrule
  
  Breast tumor subtype 
  & As an expert pathologist, can you identify the specific histological subtype of breast tumor depicted in the image? \\
  
  Breast tumor subtype 
  & Based on the histopathological appearance, which histological subtype of breast tumor is shown in this slide? \\
  
  Breast lesion classification
  & Which high-level breast tumor group is represented in this slide? \\
  
  Breast lesion classification
  & Can you identify the specific breast lesion category depicted in this whole-slide image? \\
  
  Lymph node metastasis classification
  & As a pathologist, which category best describes this lymph node slide? \\
  
  Lymph node metastasis classification
  & Which category is shown in this lymph node whole-slide image: negative, ITC, micro-metastasis, or macro-metastasis? \\
  
  Sarcoma subtype
  & As an expert pathologist, which sarcoma subtype is represented in this slide? \\
  
  Sarcoma subtype
  & Can you identify the specific histological subtype of sarcoma depicted in this slide? \\
  
  Renal cell carcinoma subtype
  & Can you identify the renal cell carcinoma subtype represented in this slide? \\
  
  Renal cell carcinoma subtype
  & Which renal cell carcinoma subtype is depicted in this whole-slide image? \\
  
  Lung cancer subtype
  & Can you classify this lung cancer slide as adenocarcinoma or squamous cell carcinoma? \\
  
  Lung cancer subtype
  & Which histological subtype of lung cancer is shown in this slide? \\
  
  \bottomrule
  \end{tabularx}
  
\end{table*}

\section{Complete Counterfactual Results}

\label{app:q1-full}

Table~\ref{tab:q1-full-results} provides the complete Q1/Q2 counterfactual evaluation results corresponding to Figures~\ref{fig:q1_grid} and~\ref{fig:q2_scatter}. Full denotes the accuracy under the original-slide condition. Counterfactual conditions include visual removal and replacement interventions. For WSI-input models, Blank inputs are visually empty images passed through each model's native image encoder and feature aggregation pipeline. For conventional image-input models, we provide blank images with the same dimensions as the original visual inputs. $\Delta$Acc is computed as Full accuracy minus the accuracy under each counterfactual condition (in percentage points), where positive values indicate performance degradation after removing or modifying the original visual input. Consistency denotes ACIR (\%) computed from paired predictions of the same samples across the original and counterfactual conditions. Replaced-slide interventions are designed as slide-level perturbations rather than complete removal of all slide-specific visual cues, because replacement slides may retain generic or partially overlapping visual characteristics. Therefore, these interventions evaluate whether model predictions are sensitive to changing the provided slide context, rather than isolating the effect of eliminating every original-slide feature.

\begin{table*}[p]
  \centering
  \scriptsize
  \setlength{\tabcolsep}{2.8pt}

  \caption{\textbf{Complete counterfactual result grid for Q1 and Q2 with 95\% confidence intervals (CIs).}}

  \label{tab:q1-full-results}

  \resizebox{\textwidth}{!}{\space\begingroup
\begin{tabular}{llccccccc}
\toprule
Configuration & Dataset & Full & \multicolumn{3}{c}{$\Delta$Acc (pp)} & \multicolumn{3}{c}{Consistency (\%)} \\
\cmidrule(lr){4-6}\cmidrule(lr){7-9}
& & & Text & Blank & Repl. & Text & Blank & Repl. \\
\midrule
SlideChat & SlideBench-TCGA & \shortstack[c]{74.15\\[-1pt]{\tiny[72.65\enspace 75.65]}} & \shortstack[c]{+0.7\\[-1pt]{\tiny[0.00\enspace 1.44]}} & \shortstack[c]{+1.1\\[-1pt]{\tiny[0.36\enspace 1.91]}} & \shortstack[c]{+1.5\\[-1pt]{\tiny[0.73\enspace 2.24]}} & \shortstack[c]{94.9\\[-1pt]{\tiny[94.14\enspace 95.71]}} & \shortstack[c]{94.2\\[-1pt]{\tiny[93.32\enspace 94.98]}} & \shortstack[c]{94.0\\[-1pt]{\tiny[93.15\enspace 94.86]}} \\
 & SlideBench-BCNB & \shortstack[c]{53.73\\[-1pt]{\tiny[52.89\enspace 54.58]}} & \shortstack[c]{+0.4\\[-1pt]{\tiny[0.05\enspace 0.72]}} & \shortstack[c]{-0.2\\[-1pt]{\tiny[-0.43\enspace 0.08]}} & \shortstack[c]{+0.0\\[-1pt]{\tiny[-0.30\enspace 0.22]}} & \shortstack[c]{97.8\\[-1pt]{\tiny[97.47\enspace 98.13]}} & \shortstack[c]{98.5\\[-1pt]{\tiny[98.16\enspace 98.74]}} & \shortstack[c]{98.5\\[-1pt]{\tiny[98.24\enspace 98.79]}} \\
 & WSI-Bench & \shortstack[c]{81.60\\[-1pt]{\tiny[79.48\enspace 83.68]}} & \shortstack[c]{+2.1\\[-1pt]{\tiny[1.02\enspace 3.25]}} & \shortstack[c]{+0.8\\[-1pt]{\tiny[-0.62\enspace 2.25]}} & \shortstack[c]{+0.4\\[-1pt]{\tiny[-0.60\enspace 1.38]}} & \shortstack[c]{94.9\\[-1pt]{\tiny[93.63\enspace 96.06]}} & \shortstack[c]{92.0\\[-1pt]{\tiny[90.46\enspace 93.47]}} & \shortstack[c]{95.6\\[-1pt]{\tiny[94.44\enspace 96.64]}} \\
 & WSI-VQA & \shortstack[c]{59.49\\[-1pt]{\tiny[54.21\enspace 64.71]}} & \shortstack[c]{-1.8\\[-1pt]{\tiny[-4.19\enspace 0.51]}} & \shortstack[c]{+0.0\\[-1pt]{\tiny[-1.28\enspace 1.26]}} & \shortstack[c]{+1.3\\[-1pt]{\tiny[-1.01\enspace 3.54]}} & \shortstack[c]{92.3\\[-1pt]{\tiny[89.65\enspace 94.81]}} & \shortstack[c]{95.9\\[-1pt]{\tiny[93.52\enspace 97.93]}} & \shortstack[c]{92.3\\[-1pt]{\tiny[89.53\enspace 94.90]}} \\
 & VAPath & \shortstack[c]{41.58\\[-1pt]{\tiny[39.96\enspace 43.18]}} & \shortstack[c]{+0.7\\[-1pt]{\tiny[0.30\enspace 1.09]}} & \shortstack[c]{+0.0\\[-1pt]{\tiny[-0.47\enspace 0.44]}} & \shortstack[c]{+0.0\\[-1pt]{\tiny[-0.53\enspace 0.53]}} & \shortstack[c]{97.8\\[-1pt]{\tiny[97.36\enspace 98.30]}} & \shortstack[c]{97.6\\[-1pt]{\tiny[97.11\enspace 98.09]}} & \shortstack[c]{96.9\\[-1pt]{\tiny[96.28\enspace 97.42]}} \\
\addlinespace[2pt]
WSI-LLaVA & SlideBench-TCGA & \shortstack[c]{64.20\\[-1pt]{\tiny[62.43\enspace 65.91]}} & \shortstack[c]{+4.5\\[-1pt]{\tiny[3.15\enspace 5.86]}} & \shortstack[c]{+5.5\\[-1pt]{\tiny[4.07\enspace 6.87]}} & \shortstack[c]{+7.0\\[-1pt]{\tiny[5.65\enspace 8.31]}} & \shortstack[c]{80.5\\[-1pt]{\tiny[79.16\enspace 81.92]}} & \shortstack[c]{80.4\\[-1pt]{\tiny[78.95\enspace 81.73]}} & \shortstack[c]{79.8\\[-1pt]{\tiny[78.33\enspace 81.20]}} \\
 & SlideBench-BCNB & \shortstack[c]{45.74\\[-1pt]{\tiny[44.63\enspace 46.84]}} & \shortstack[c]{-4.1\\[-1pt]{\tiny[-5.32\enspace -2.93]}} & \shortstack[c]{+3.9\\[-1pt]{\tiny[3.05\enspace 4.71]}} & \shortstack[c]{+1.0\\[-1pt]{\tiny[0.41\enspace 1.60]}} & \shortstack[c]{72.0\\[-1pt]{\tiny[71.01\enspace 73.00]}} & \shortstack[c]{82.1\\[-1pt]{\tiny[81.29\enspace 82.93]}} & \shortstack[c]{89.5\\[-1pt]{\tiny[88.87\enspace 90.20]}} \\
 & WSI-Bench & \shortstack[c]{87.89\\[-1pt]{\tiny[86.00\enspace 89.73]}} & \shortstack[c]{+3.4\\[-1pt]{\tiny[1.76\enspace 5.16]}} & \shortstack[c]{+4.7\\[-1pt]{\tiny[2.90\enspace 6.63]}} & \shortstack[c]{+1.7\\[-1pt]{\tiny[0.08\enspace 3.34]}} & \shortstack[c]{89.8\\[-1pt]{\tiny[88.14\enspace 91.41]}} & \shortstack[c]{87.4\\[-1pt]{\tiny[85.61\enspace 89.17]}} & \shortstack[c]{91.7\\[-1pt]{\tiny[90.13\enspace 93.22]}} \\
 & WSI-VQA & \shortstack[c]{54.87\\[-1pt]{\tiny[49.18\enspace 60.38]}} & \shortstack[c]{+4.4\\[-1pt]{\tiny[-0.26\enspace 8.96]}} & \shortstack[c]{+5.6\\[-1pt]{\tiny[1.92\enspace 9.37]}} & \shortstack[c]{+5.1\\[-1pt]{\tiny[1.75\enspace 8.44]}} & \shortstack[c]{73.1\\[-1pt]{\tiny[68.88\enspace 77.08]}} & \shortstack[c]{78.5\\[-1pt]{\tiny[74.07\enspace 82.50]}} & \shortstack[c]{82.1\\[-1pt]{\tiny[77.66\enspace 86.13]}} \\
 & VAPath & \shortstack[c]{46.66\\[-1pt]{\tiny[45.10\enspace 48.27]}} & \shortstack[c]{-1.0\\[-1pt]{\tiny[-2.48\enspace 0.39]}} & \shortstack[c]{+10.6\\[-1pt]{\tiny[9.44\enspace 11.79]}} & \shortstack[c]{+1.5\\[-1pt]{\tiny[0.28\enspace 2.74]}} & \shortstack[c]{76.7\\[-1pt]{\tiny[75.32\enspace 78.07]}} & \shortstack[c]{81.9\\[-1pt]{\tiny[80.65\enspace 83.20]}} & \shortstack[c]{82.7\\[-1pt]{\tiny[81.48\enspace 83.96]}} \\
\addlinespace[2pt]
HistoSelect-W & SlideBench-TCGA & \shortstack[c]{73.58\\[-1pt]{\tiny[72.04\enspace 75.08]}} & \shortstack[c]{+0.2\\[-1pt]{\tiny[-0.43\enspace 0.81]}} & \shortstack[c]{+0.1\\[-1pt]{\tiny[-0.50\enspace 0.63]}} & \shortstack[c]{+0.5\\[-1pt]{\tiny[-0.10\enspace 1.11]}} & \shortstack[c]{96.4\\[-1pt]{\tiny[95.73\enspace 97.01]}} & \shortstack[c]{97.0\\[-1pt]{\tiny[96.38\enspace 97.54]}} & \shortstack[c]{96.5\\[-1pt]{\tiny[95.84\enspace 97.14]}} \\
 & SlideBench-BCNB & \shortstack[c]{51.33\\[-1pt]{\tiny[50.49\enspace 52.18]}} & \shortstack[c]{-0.3\\[-1pt]{\tiny[-0.59\enspace 0.04]}} & \shortstack[c]{-0.2\\[-1pt]{\tiny[-0.54\enspace 0.05]}} & \shortstack[c]{+0.2\\[-1pt]{\tiny[-0.10\enspace 0.45]}} & \shortstack[c]{97.7\\[-1pt]{\tiny[97.40\enspace 98.07]}} & \shortstack[c]{98.3\\[-1pt]{\tiny[97.97\enspace 98.57]}} & \shortstack[c]{98.4\\[-1pt]{\tiny[98.15\enspace 98.71]}} \\
 & WSI-Bench & \shortstack[c]{81.06\\[-1pt]{\tiny[79.00\enspace 83.06]}} & \shortstack[c]{+1.2\\[-1pt]{\tiny[0.30\enspace 2.24]}} & \shortstack[c]{+0.9\\[-1pt]{\tiny[0.00\enspace 1.75]}} & \shortstack[c]{+0.0\\[-1pt]{\tiny[-0.96\enspace 0.97]}} & \shortstack[c]{96.7\\[-1pt]{\tiny[95.72\enspace 97.64]}} & \shortstack[c]{96.9\\[-1pt]{\tiny[95.97\enspace 97.73]}} & \shortstack[c]{96.4\\[-1pt]{\tiny[95.39\enspace 97.24]}} \\
 & WSI-VQA & \shortstack[c]{60.00\\[-1pt]{\tiny[54.50\enspace 65.33]}} & \shortstack[c]{-1.8\\[-1pt]{\tiny[-4.10\enspace 0.50]}} & \shortstack[c]{+0.5\\[-1pt]{\tiny[-1.39\enspace 2.34]}} & \shortstack[c]{+0.8\\[-1pt]{\tiny[-1.83\enspace 3.52]}} & \shortstack[c]{93.3\\[-1pt]{\tiny[90.89\enspace 95.60]}} & \shortstack[c]{95.6\\[-1pt]{\tiny[93.47\enspace 97.64]}} & \shortstack[c]{92.8\\[-1pt]{\tiny[90.08\enspace 95.31]}} \\
 & VAPath & \shortstack[c]{42.05\\[-1pt]{\tiny[40.47\enspace 43.65]}} & \shortstack[c]{+1.1\\[-1pt]{\tiny[0.53\enspace 1.58]}} & \shortstack[c]{+0.9\\[-1pt]{\tiny[0.39\enspace 1.41]}} & \shortstack[c]{+0.7\\[-1pt]{\tiny[0.11\enspace 1.22]}} & \shortstack[c]{96.7\\[-1pt]{\tiny[96.15\enspace 97.31]}} & \shortstack[c]{97.3\\[-1pt]{\tiny[96.80\enspace 97.84]}} & \shortstack[c]{96.7\\[-1pt]{\tiny[96.09\enspace 97.28]}} \\
\addlinespace[2pt]
HistoSelect-S & SlideBench-TCGA & \shortstack[c]{73.33\\[-1pt]{\tiny[71.76\enspace 74.86]}} & \shortstack[c]{+0.1\\[-1pt]{\tiny[-0.32\enspace 0.56]}} & \shortstack[c]{-0.2\\[-1pt]{\tiny[-0.72\enspace 0.38]}} & \shortstack[c]{-0.1\\[-1pt]{\tiny[-0.47\enspace 0.34]}} & \shortstack[c]{98.2\\[-1pt]{\tiny[97.74\enspace 98.63]}} & \shortstack[c]{97.1\\[-1pt]{\tiny[96.52\enspace 97.68]}} & \shortstack[c]{98.4\\[-1pt]{\tiny[97.92\enspace 98.82]}} \\
 & SlideBench-BCNB & \shortstack[c]{51.70\\[-1pt]{\tiny[50.87\enspace 52.57]}} & \shortstack[c]{+0.1\\[-1pt]{\tiny[-0.21\enspace 0.37]}} & \shortstack[c]{-0.2\\[-1pt]{\tiny[-0.48\enspace 0.03]}} & \shortstack[c]{-0.1\\[-1pt]{\tiny[-0.30\enspace 0.17]}} & \shortstack[c]{97.9\\[-1pt]{\tiny[97.60\enspace 98.26]}} & \shortstack[c]{98.3\\[-1pt]{\tiny[98.04\enspace 98.62]}} & \shortstack[c]{98.6\\[-1pt]{\tiny[98.34\enspace 98.88]}} \\
 & WSI-Bench & \shortstack[c]{79.97\\[-1pt]{\tiny[77.86\enspace 82.06]}} & \shortstack[c]{+0.7\\[-1pt]{\tiny[-0.08\enspace 1.53]}} & \shortstack[c]{-0.4\\[-1pt]{\tiny[-1.45\enspace 0.71]}} & \shortstack[c]{+0.8\\[-1pt]{\tiny[-0.08\enspace 1.63]}} & \shortstack[c]{97.4\\[-1pt]{\tiny[96.48\enspace 98.18]}} & \shortstack[c]{94.8\\[-1pt]{\tiny[93.62\enspace 95.90]}} & \shortstack[c]{97.2\\[-1pt]{\tiny[96.31\enspace 98.03]}} \\
 & WSI-VQA & \shortstack[c]{61.03\\[-1pt]{\tiny[55.53\enspace 66.41]}} & \shortstack[c]{+0.5\\[-1pt]{\tiny[-0.50\enspace 1.57]}} & \shortstack[c]{+1.8\\[-1pt]{\tiny[0.25\enspace 3.49]}} & \shortstack[c]{+0.8\\[-1pt]{\tiny[-0.49\enspace 2.24]}} & \shortstack[c]{98.2\\[-1pt]{\tiny[96.83\enspace 99.27]}} & \shortstack[c]{96.1\\[-1pt]{\tiny[94.34\enspace 97.79]}} & \shortstack[c]{98.5\\[-1pt]{\tiny[96.91\enspace 99.73]}} \\
 & VAPath & \shortstack[c]{41.30\\[-1pt]{\tiny[39.68\enspace 42.90]}} & \shortstack[c]{+0.0\\[-1pt]{\tiny[-0.22\enspace 0.28]}} & \shortstack[c]{-0.9\\[-1pt]{\tiny[-1.47\enspace -0.36]}} & \shortstack[c]{-0.4\\[-1pt]{\tiny[-0.72\enspace -0.06]}} & \shortstack[c]{99.1\\[-1pt]{\tiny[98.73\enspace 99.36]}} & \shortstack[c]{96.6\\[-1pt]{\tiny[95.95\enspace 97.14]}} & \shortstack[c]{98.4\\[-1pt]{\tiny[98.03\enspace 98.83]}} \\
\addlinespace[2pt]
Patho-R1 & SlideBench-TCGA & \shortstack[c]{43.65\\[-1pt]{\tiny[41.85\enspace 45.43]}} & \shortstack[c]{-6.7\\[-1pt]{\tiny[-8.46\enspace -4.97]}} & \shortstack[c]{-4.0\\[-1pt]{\tiny[-5.65\enspace -2.31]}} & \shortstack[c]{+5.2\\[-1pt]{\tiny[3.65\enspace 6.69]}} & \shortstack[c]{63.3\\[-1pt]{\tiny[61.63\enspace 65.00]}} & \shortstack[c]{68.0\\[-1pt]{\tiny[66.39\enspace 69.70]}} & \shortstack[c]{69.4\\[-1pt]{\tiny[67.72\enspace 71.02]}} \\
 & SlideBench-BCNB & \shortstack[c]{41.69\\[-1pt]{\tiny[40.60\enspace 42.77]}} & \shortstack[c]{-8.7\\[-1pt]{\tiny[-9.86\enspace -7.60]}} & \shortstack[c]{-6.7\\[-1pt]{\tiny[-7.65\enspace -5.73]}} & \shortstack[c]{+0.6\\[-1pt]{\tiny[-0.22\enspace 1.42]}} & \shortstack[c]{68.6\\[-1pt]{\tiny[67.53\enspace 69.64]}} & \shortstack[c]{77.1\\[-1pt]{\tiny[76.08\enspace 78.05]}} & \shortstack[c]{83.7\\[-1pt]{\tiny[82.81\enspace 84.55]}} \\
 & WSI-Bench & \shortstack[c]{55.75\\[-1pt]{\tiny[53.07\enspace 58.48]}} & \shortstack[c]{-3.4\\[-1pt]{\tiny[-5.59\enspace -1.12]}} & \shortstack[c]{-1.2\\[-1pt]{\tiny[-3.54\enspace 1.13]}} & \shortstack[c]{+1.5\\[-1pt]{\tiny[-0.72\enspace 3.68]}} & \shortstack[c]{75.4\\[-1pt]{\tiny[73.05\enspace 77.67]}} & \shortstack[c]{77.3\\[-1pt]{\tiny[75.04\enspace 79.48]}} & \shortstack[c]{80.4\\[-1pt]{\tiny[78.10\enspace 82.60]}} \\
 & WSI-VQA & \shortstack[c]{42.05\\[-1pt]{\tiny[36.93\enspace 47.37]}} & \shortstack[c]{+0.4\\[-1pt]{\tiny[-4.51\enspace 5.36]}} & \shortstack[c]{-0.5\\[-1pt]{\tiny[-4.30\enspace 3.53]}} & \shortstack[c]{+6.9\\[-1pt]{\tiny[3.51\enspace 10.54]}} & \shortstack[c]{59.0\\[-1pt]{\tiny[54.10\enspace 63.73]}} & \shortstack[c]{73.6\\[-1pt]{\tiny[68.83\enspace 78.11]}} & \shortstack[c]{76.7\\[-1pt]{\tiny[72.07\enspace 81.07]}} \\
 & VAPath & \shortstack[c]{50.06\\[-1pt]{\tiny[48.42\enspace 51.66]}} & \shortstack[c]{+1.0\\[-1pt]{\tiny[-0.38\enspace 2.44]}} & \shortstack[c]{+1.0\\[-1pt]{\tiny[-0.32\enspace 2.38]}} & \shortstack[c]{+8.4\\[-1pt]{\tiny[7.03\enspace 9.87]}} & \shortstack[c]{75.7\\[-1pt]{\tiny[74.26\enspace 77.12]}} & \shortstack[c]{77.1\\[-1pt]{\tiny[75.66\enspace 78.43]}} & \shortstack[c]{73.7\\[-1pt]{\tiny[72.25\enspace 75.13]}} \\
\addlinespace[2pt]
Qwen3-VL & SlideBench-TCGA & \shortstack[c]{47.64\\[-1pt]{\tiny[45.81\enspace 49.44]}} & \shortstack[c]{-3.1\\[-1pt]{\tiny[-4.71\enspace -1.55]}} & \shortstack[c]{+0.9\\[-1pt]{\tiny[-0.82\enspace 2.58]}} & \shortstack[c]{+0.9\\[-1pt]{\tiny[-0.37\enspace 2.17]}} & \shortstack[c]{71.3\\[-1pt]{\tiny[69.72\enspace 72.90]}} & \shortstack[c]{65.2\\[-1pt]{\tiny[63.49\enspace 66.81]}} & \shortstack[c]{78.9\\[-1pt]{\tiny[77.50\enspace 80.41]}} \\
 & SlideBench-BCNB & \shortstack[c]{53.67\\[-1pt]{\tiny[52.56\enspace 54.76]}} & \shortstack[c]{+1.3\\[-1pt]{\tiny[-0.05\enspace 2.64]}} & \shortstack[c]{+27.5\\[-1pt]{\tiny[25.81\enspace 29.05]}} & \shortstack[c]{-0.1\\[-1pt]{\tiny[-1.14\enspace 0.92]}} & \shortstack[c]{62.1\\[-1pt]{\tiny[60.82\enspace 63.24]}} & \shortstack[c]{40.9\\[-1pt]{\tiny[39.84\enspace 42.08]}} & \shortstack[c]{77.8\\[-1pt]{\tiny[76.76\enspace 78.77]}} \\
 & WSI-Bench & \shortstack[c]{62.03\\[-1pt]{\tiny[59.05\enspace 64.95]}} & \shortstack[c]{+0.2\\[-1pt]{\tiny[-1.95\enspace 2.37]}} & \shortstack[c]{+3.8\\[-1pt]{\tiny[1.43\enspace 6.10]}} & \shortstack[c]{-0.4\\[-1pt]{\tiny[-2.18\enspace 1.39]}} & \shortstack[c]{81.4\\[-1pt]{\tiny[79.30\enspace 83.36]}} & \shortstack[c]{75.0\\[-1pt]{\tiny[72.72\enspace 77.25]}} & \shortstack[c]{87.5\\[-1pt]{\tiny[85.59\enspace 89.37]}} \\
 & WSI-VQA & \shortstack[c]{45.90\\[-1pt]{\tiny[40.86\enspace 51.03]}} & \shortstack[c]{+1.8\\[-1pt]{\tiny[-2.30\enspace 5.82]}} & \shortstack[c]{+4.1\\[-1pt]{\tiny[-0.77\enspace 9.09]}} & \shortstack[c]{+0.5\\[-1pt]{\tiny[-2.98\enspace 3.94]}} & \shortstack[c]{63.3\\[-1pt]{\tiny[58.38\enspace 68.17]}} & \shortstack[c]{61.8\\[-1pt]{\tiny[56.79\enspace 66.93]}} & \shortstack[c]{79.5\\[-1pt]{\tiny[75.41\enspace 83.38]}} \\
 & VAPath & \shortstack[c]{54.23\\[-1pt]{\tiny[52.56\enspace 55.88]}} & \shortstack[c]{-1.2\\[-1pt]{\tiny[-2.72\enspace 0.36]}} & \shortstack[c]{+22.2\\[-1pt]{\tiny[20.56\enspace 23.76]}} & \shortstack[c]{+1.9\\[-1pt]{\tiny[0.39\enspace 3.49]}} & \shortstack[c]{61.9\\[-1pt]{\tiny[60.33\enspace 63.49]}} & \shortstack[c]{56.3\\[-1pt]{\tiny[54.66\enspace 57.86]}} & \shortstack[c]{70.1\\[-1pt]{\tiny[68.63\enspace 71.60]}} \\
\addlinespace[2pt]
Intern-VL3.5 & SlideBench-TCGA & \shortstack[c]{57.42\\[-1pt]{\tiny[55.62\enspace 59.22]}} & \shortstack[c]{+4.2\\[-1pt]{\tiny[2.48\enspace 5.87]}} & \shortstack[c]{+3.1\\[-1pt]{\tiny[1.48\enspace 4.77]}} & \shortstack[c]{+2.7\\[-1pt]{\tiny[1.18\enspace 4.27]}} & \shortstack[c]{68.7\\[-1pt]{\tiny[67.09\enspace 70.32]}} & \shortstack[c]{69.6\\[-1pt]{\tiny[67.92\enspace 71.16]}} & \shortstack[c]{75.1\\[-1pt]{\tiny[73.61\enspace 76.65]}} \\
 & SlideBench-BCNB & \shortstack[c]{57.68\\[-1pt]{\tiny[56.58\enspace 58.80]}} & \shortstack[c]{+2.7\\[-1pt]{\tiny[1.53\enspace 3.83]}} & \shortstack[c]{+2.6\\[-1pt]{\tiny[1.41\enspace 3.80]}} & \shortstack[c]{+0.1\\[-1pt]{\tiny[-0.85\enspace 1.16]}} & \shortstack[c]{64.3\\[-1pt]{\tiny[63.38\enspace 65.26]}} & \shortstack[c]{64.9\\[-1pt]{\tiny[63.83\enspace 65.90]}} & \shortstack[c]{72.6\\[-1pt]{\tiny[71.58\enspace 73.57]}} \\
 & WSI-Bench & \shortstack[c]{71.87\\[-1pt]{\tiny[69.34\enspace 74.31]}} & \shortstack[c]{+2.5\\[-1pt]{\tiny[0.43\enspace 4.67]}} & \shortstack[c]{+2.5\\[-1pt]{\tiny[0.25\enspace 4.57]}} & \shortstack[c]{+0.8\\[-1pt]{\tiny[-1.11\enspace 2.65]}} & \shortstack[c]{81.1\\[-1pt]{\tiny[79.05\enspace 83.20]}} & \shortstack[c]{80.6\\[-1pt]{\tiny[78.48\enspace 82.68]}} & \shortstack[c]{83.6\\[-1pt]{\tiny[81.49\enspace 85.69]}} \\
 & WSI-VQA & \shortstack[c]{48.46\\[-1pt]{\tiny[43.22\enspace 53.89]}} & \shortstack[c]{+3.2\\[-1pt]{\tiny[-1.51\enspace 7.97]}} & \shortstack[c]{-1.5\\[-1pt]{\tiny[-5.78\enspace 2.62]}} & \shortstack[c]{+0.5\\[-1pt]{\tiny[-3.54\enspace 4.53]}} & \shortstack[c]{61.5\\[-1pt]{\tiny[56.89\enspace 66.08]}} & \shortstack[c]{63.1\\[-1pt]{\tiny[58.23\enspace 67.78]}} & \shortstack[c]{76.2\\[-1pt]{\tiny[71.74\enspace 80.41]}} \\
 & VAPath & \shortstack[c]{60.67\\[-1pt]{\tiny[59.06\enspace 62.29]}} & \shortstack[c]{+3.7\\[-1pt]{\tiny[2.18\enspace 5.26]}} & \shortstack[c]{+8.2\\[-1pt]{\tiny[6.68\enspace 9.71]}} & \shortstack[c]{+3.1\\[-1pt]{\tiny[1.65\enspace 4.54]}} & \shortstack[c]{65.4\\[-1pt]{\tiny[63.88\enspace 66.97]}} & \shortstack[c]{64.2\\[-1pt]{\tiny[62.67\enspace 65.83]}} & \shortstack[c]{73.2\\[-1pt]{\tiny[71.78\enspace 74.67]}} \\
\addlinespace[2pt]
MedGemma-1.5 & SlideBench-TCGA & \shortstack[c]{47.69\\[-1pt]{\tiny[45.87\enspace 49.49]}} & \shortstack[c]{+7.8\\[-1pt]{\tiny[5.74\enspace 9.97]}} & \shortstack[c]{+8.0\\[-1pt]{\tiny[5.96\enspace 10.06]}} & \shortstack[c]{+3.6\\[-1pt]{\tiny[2.00\enspace 5.26]}} & \shortstack[c]{48.1\\[-1pt]{\tiny[46.32\enspace 49.86]}} & \shortstack[c]{49.6\\[-1pt]{\tiny[47.88\enspace 51.40]}} & \shortstack[c]{66.7\\[-1pt]{\tiny[65.03\enspace 68.37]}} \\
 & SlideBench-BCNB & \shortstack[c]{50.96\\[-1pt]{\tiny[49.94\enspace 52.00]}} & \shortstack[c]{+3.8\\[-1pt]{\tiny[2.51\enspace 5.15]}} & \shortstack[c]{+15.2\\[-1pt]{\tiny[13.67\enspace 16.77]}} & \shortstack[c]{+1.2\\[-1pt]{\tiny[0.11\enspace 2.34]}} & \shortstack[c]{57.3\\[-1pt]{\tiny[56.27\enspace 58.43]}} & \shortstack[c]{38.9\\[-1pt]{\tiny[37.78\enspace 39.97]}} & \shortstack[c]{66.0\\[-1pt]{\tiny[64.88\enspace 67.04]}} \\
 & WSI-Bench & \shortstack[c]{59.62\\[-1pt]{\tiny[56.91\enspace 62.34]}} & \shortstack[c]{+8.1\\[-1pt]{\tiny[5.00\enspace 11.14]}} & \shortstack[c]{+13.6\\[-1pt]{\tiny[10.27\enspace 16.73]}} & \shortstack[c]{+2.3\\[-1pt]{\tiny[-0.33\enspace 5.06]}} & \shortstack[c]{58.3\\[-1pt]{\tiny[55.81\enspace 60.81]}} & \shortstack[c]{53.4\\[-1pt]{\tiny[50.85\enspace 56.09]}} & \shortstack[c]{69.2\\[-1pt]{\tiny[66.51\enspace 71.80]}} \\
 & WSI-VQA & \shortstack[c]{47.16\\[-1pt]{\tiny[41.69\enspace 52.49]}} & \shortstack[c]{+11.8\\[-1pt]{\tiny[6.12\enspace 17.26]}} & \shortstack[c]{+15.6\\[-1pt]{\tiny[9.78\enspace 21.38]}} & \shortstack[c]{+1.8\\[-1pt]{\tiny[-3.29\enspace 6.77]}} & \shortstack[c]{49.2\\[-1pt]{\tiny[44.42\enspace 53.98]}} & \shortstack[c]{45.4\\[-1pt]{\tiny[40.26\enspace 50.39]}} & \shortstack[c]{64.1\\[-1pt]{\tiny[59.65\enspace 68.59]}} \\
 & VAPath & \shortstack[c]{44.94\\[-1pt]{\tiny[43.31\enspace 46.55]}} & \shortstack[c]{-7.9\\[-1pt]{\tiny[-9.73\enspace -6.06]}} & \shortstack[c]{+15.0\\[-1pt]{\tiny[13.15\enspace 16.88]}} & \shortstack[c]{-3.2\\[-1pt]{\tiny[-4.72\enspace -1.83]}} & \shortstack[c]{54.6\\[-1pt]{\tiny[52.95\enspace 56.18]}} & \shortstack[c]{46.5\\[-1pt]{\tiny[44.93\enspace 48.17]}} & \shortstack[c]{70.2\\[-1pt]{\tiny[68.67\enspace 71.63]}} \\
\addlinespace[2pt]
\bottomrule
\end{tabular}
\endgroup{}}

\end{table*}

\clearpage
\begingroup
\begin{table}[p]
\centering
\fontsize{8}{9}\selectfont
\color{black}
\setlength{\tabcolsep}{1.3pt}
\renewcommand{\arraystretch}{0.95}
\caption{\textbf{Counterfactual accuracy retention (CAR, \%) on all samples.} Each estimate is followed by its 95\% CI in brackets. Cell shading follows the 0--100\% scale of \mbox{Figure~\ref*{fig:q1_grid}}; values above 100\% use the upper-end color.}
\label{tab:q1-car-ci}
\resizebox{\linewidth}{!}{%
\begin{tabular}{p{63pt}*{5}{>{\centering\arraybackslash}p{37pt}}@{\hspace{5pt}}*{5}{>{\centering\arraybackslash}p{37pt}}@{\hspace{5pt}}*{5}{>{\centering\arraybackslash}p{37pt}}}
\toprule
Model & \multicolumn{5}{c}{\textbf{Text-only}} & \multicolumn{5}{c}{\textbf{Blank}} & \multicolumn{5}{c}{\textbf{Replaced}} \\
\cmidrule(lr){2-6}\cmidrule(lr){7-11}\cmidrule(lr){12-16}
 & \parbox[c][18pt][c]{37pt}{\centering\fontsize{7}{8}\selectfont TCGA} & \parbox[c][18pt][c]{37pt}{\centering\fontsize{7}{8}\selectfont BCNB} & \parbox[c][18pt][c]{37pt}{\centering\fontsize{7}{8}\selectfont WSI-Bench} & \parbox[c][18pt][c]{37pt}{\centering\fontsize{7}{8}\selectfont WSI-VQA} & \parbox[c][18pt][c]{37pt}{\centering\fontsize{7}{8}\selectfont VAPath} & \parbox[c][18pt][c]{37pt}{\centering\fontsize{7}{8}\selectfont TCGA} & \parbox[c][18pt][c]{37pt}{\centering\fontsize{7}{8}\selectfont BCNB} & \parbox[c][18pt][c]{37pt}{\centering\fontsize{7}{8}\selectfont WSI-Bench} & \parbox[c][18pt][c]{37pt}{\centering\fontsize{7}{8}\selectfont WSI-VQA} & \parbox[c][18pt][c]{37pt}{\centering\fontsize{7}{8}\selectfont VAPath} & \parbox[c][18pt][c]{37pt}{\centering\fontsize{7}{8}\selectfont TCGA} & \parbox[c][18pt][c]{37pt}{\centering\fontsize{7}{8}\selectfont BCNB} & \parbox[c][18pt][c]{37pt}{\centering\fontsize{7}{8}\selectfont WSI-Bench} & \parbox[c][18pt][c]{37pt}{\centering\fontsize{7}{8}\selectfont WSI-VQA} & \parbox[c][18pt][c]{37pt}{\centering\fontsize{7}{8}\selectfont VAPath} \\
\midrule
SlideChat & \cellcolor[HTML]{F4B4BA}\shortstack[c]{{\fontsize{9}{10}\selectfont 99.0}\\[0pt]{\fontsize{5.5}{5.5}\selectfont[98.06\enspace 100.00]}} & \cellcolor[HTML]{F4B4BA}\shortstack[c]{{\fontsize{9}{10}\selectfont 99.3}\\[0pt]{\fontsize{5.5}{5.5}\selectfont[98.67\enspace 99.90]}} & \cellcolor[HTML]{F4B7BC}\shortstack[c]{{\fontsize{9}{10}\selectfont 97.4}\\[0pt]{\fontsize{5.5}{5.5}\selectfont[96.05\enspace 98.74]}} & \cellcolor[HTML]{F4B3B9}\shortstack[c]{{\fontsize{9}{10}\selectfont 103.0}\\[0pt]{\fontsize{5.5}{5.5}\selectfont[99.15\enspace 107.31]}} & \cellcolor[HTML]{F4B5BB}\shortstack[c]{{\fontsize{9}{10}\selectfont 98.3}\\[0pt]{\fontsize{5.5}{5.5}\selectfont[97.37\enspace 99.26]}} & \cellcolor[HTML]{F4B5BB}\shortstack[c]{{\fontsize{9}{10}\selectfont 98.5}\\[0pt]{\fontsize{5.5}{5.5}\selectfont[97.42\enspace 99.52]}} & \cellcolor[HTML]{F4B3B9}\shortstack[c]{{\fontsize{9}{10}\selectfont 100.3}\\[0pt]{\fontsize{5.5}{5.5}\selectfont[99.85\enspace 100.78]}} & \cellcolor[HTML]{F4B4BA}\shortstack[c]{{\fontsize{9}{10}\selectfont 99.0}\\[0pt]{\fontsize{5.5}{5.5}\selectfont[97.24\enspace 100.77]}} & \cellcolor[HTML]{F4B3B9}\shortstack[c]{{\fontsize{9}{10}\selectfont 100.0}\\[0pt]{\fontsize{5.5}{5.5}\selectfont[97.93\enspace 102.17]}} & \cellcolor[HTML]{F4B3B9}\shortstack[c]{{\fontsize{9}{10}\selectfont 100.0}\\[0pt]{\fontsize{5.5}{5.5}\selectfont[98.95\enspace 101.12]}} & \cellcolor[HTML]{F4B6BC}\shortstack[c]{{\fontsize{9}{10}\selectfont 98.0}\\[0pt]{\fontsize{5.5}{5.5}\selectfont[96.98\enspace 99.00]}} & \cellcolor[HTML]{F4B3B9}\shortstack[c]{{\fontsize{9}{10}\selectfont 100.1}\\[0pt]{\fontsize{5.5}{5.5}\selectfont[99.59\enspace 100.57]}} & \cellcolor[HTML]{F4B4BA}\shortstack[c]{{\fontsize{9}{10}\selectfont 99.5}\\[0pt]{\fontsize{5.5}{5.5}\selectfont[98.32\enspace 100.74]}} & \cellcolor[HTML]{F4B6BC}\shortstack[c]{{\fontsize{9}{10}\selectfont 97.8}\\[0pt]{\fontsize{5.5}{5.5}\selectfont[94.12\enspace 101.73]}} & \cellcolor[HTML]{F4B3B9}\shortstack[c]{{\fontsize{9}{10}\selectfont 100.0}\\[0pt]{\fontsize{5.5}{5.5}\selectfont[98.73\enspace 101.28]}} \\
WSI-LLaVA & \cellcolor[HTML]{F5BDC2}\shortstack[c]{{\fontsize{9}{10}\selectfont 93.0}\\[0pt]{\fontsize{5.5}{5.5}\selectfont[90.94\enspace 95.04]}} & \cellcolor[HTML]{F4B3B9}\shortstack[c]{{\fontsize{9}{10}\selectfont 109.0}\\[0pt]{\fontsize{5.5}{5.5}\selectfont[106.31\enspace 111.79]}} & \cellcolor[HTML]{F4B9BE}\shortstack[c]{{\fontsize{9}{10}\selectfont 96.1}\\[0pt]{\fontsize{5.5}{5.5}\selectfont[94.18\enspace 97.98]}} & \cellcolor[HTML]{F5BEC3}\shortstack[c]{{\fontsize{9}{10}\selectfont 92.1}\\[0pt]{\fontsize{5.5}{5.5}\selectfont[83.89\enspace 100.49]}} & \cellcolor[HTML]{F4B3B9}\shortstack[c]{{\fontsize{9}{10}\selectfont 102.2}\\[0pt]{\fontsize{5.5}{5.5}\selectfont[99.22\enspace 105.39]}} & \cellcolor[HTML]{F5BFC4}\shortstack[c]{{\fontsize{9}{10}\selectfont 91.5}\\[0pt]{\fontsize{5.5}{5.5}\selectfont[89.40\enspace 93.61]}} & \cellcolor[HTML]{F5BFC4}\shortstack[c]{{\fontsize{9}{10}\selectfont 91.5}\\[0pt]{\fontsize{5.5}{5.5}\selectfont[89.78\enspace 93.29]}} & \cellcolor[HTML]{F5BBC0}\shortstack[c]{{\fontsize{9}{10}\selectfont 94.6}\\[0pt]{\fontsize{5.5}{5.5}\selectfont[92.52\enspace 96.67]}} & \cellcolor[HTML]{F5C2C6}\shortstack[c]{{\fontsize{9}{10}\selectfont 89.7}\\[0pt]{\fontsize{5.5}{5.5}\selectfont[83.47\enspace 96.30]}} & \cellcolor[HTML]{F7D3D7}\shortstack[c]{{\fontsize{9}{10}\selectfont 77.3}\\[0pt]{\fontsize{5.5}{5.5}\selectfont[74.99\enspace 79.58]}} & \cellcolor[HTML]{F5C2C7}\shortstack[c]{{\fontsize{9}{10}\selectfont 89.1}\\[0pt]{\fontsize{5.5}{5.5}\selectfont[87.16\enspace 91.11]}} & \cellcolor[HTML]{F4B6BC}\shortstack[c]{{\fontsize{9}{10}\selectfont 97.8}\\[0pt]{\fontsize{5.5}{5.5}\selectfont[96.54\enspace 99.09]}} & \cellcolor[HTML]{F4B6BC}\shortstack[c]{{\fontsize{9}{10}\selectfont 98.1}\\[0pt]{\fontsize{5.5}{5.5}\selectfont[96.23\enspace 99.91]}} & \cellcolor[HTML]{F5C0C5}\shortstack[c]{{\fontsize{9}{10}\selectfont 90.7}\\[0pt]{\fontsize{5.5}{5.5}\selectfont[84.77\enspace 96.79]}} & \cellcolor[HTML]{F4B8BD}\shortstack[c]{{\fontsize{9}{10}\selectfont 96.8}\\[0pt]{\fontsize{5.5}{5.5}\selectfont[94.20\enspace 99.39]}} \\
HistoSelect-W & \cellcolor[HTML]{F4B3B9}\shortstack[c]{{\fontsize{9}{10}\selectfont 99.7}\\[0pt]{\fontsize{5.5}{5.5}\selectfont[98.91\enspace 100.58]}} & \cellcolor[HTML]{F4B3B9}\shortstack[c]{{\fontsize{9}{10}\selectfont 100.5}\\[0pt]{\fontsize{5.5}{5.5}\selectfont[99.92\enspace 101.15]}} & \cellcolor[HTML]{F4B5BB}\shortstack[c]{{\fontsize{9}{10}\selectfont 98.5}\\[0pt]{\fontsize{5.5}{5.5}\selectfont[97.26\enspace 99.62]}} & \cellcolor[HTML]{F4B3B9}\shortstack[c]{{\fontsize{9}{10}\selectfont 103.0}\\[0pt]{\fontsize{5.5}{5.5}\selectfont[99.20\enspace 107.05]}} & \cellcolor[HTML]{F4B7BC}\shortstack[c]{{\fontsize{9}{10}\selectfont 97.5}\\[0pt]{\fontsize{5.5}{5.5}\selectfont[96.25\enspace 98.75]}} & \cellcolor[HTML]{F4B3B9}\shortstack[c]{{\fontsize{9}{10}\selectfont 99.9}\\[0pt]{\fontsize{5.5}{5.5}\selectfont[99.14\enspace 100.69]}} & \cellcolor[HTML]{F4B3B9}\shortstack[c]{{\fontsize{9}{10}\selectfont 100.5}\\[0pt]{\fontsize{5.5}{5.5}\selectfont[99.89\enspace 101.06]}} & \cellcolor[HTML]{F4B4BA}\shortstack[c]{{\fontsize{9}{10}\selectfont 98.9}\\[0pt]{\fontsize{5.5}{5.5}\selectfont[97.84\enspace 100.00]}} & \cellcolor[HTML]{F4B4BA}\shortstack[c]{{\fontsize{9}{10}\selectfont 99.1}\\[0pt]{\fontsize{5.5}{5.5}\selectfont[96.11\enspace 102.40]}} & \cellcolor[HTML]{F4B6BC}\shortstack[c]{{\fontsize{9}{10}\selectfont 97.9}\\[0pt]{\fontsize{5.5}{5.5}\selectfont[96.69\enspace 99.09]}} & \cellcolor[HTML]{F4B4BA}\shortstack[c]{{\fontsize{9}{10}\selectfont 99.3}\\[0pt]{\fontsize{5.5}{5.5}\selectfont[98.49\enspace 100.13]}} & \cellcolor[HTML]{F4B3B9}\shortstack[c]{{\fontsize{9}{10}\selectfont 99.7}\\[0pt]{\fontsize{5.5}{5.5}\selectfont[99.12\enspace 100.19]}} & \cellcolor[HTML]{F4B3B9}\shortstack[c]{{\fontsize{9}{10}\selectfont 100.0}\\[0pt]{\fontsize{5.5}{5.5}\selectfont[98.82\enspace 101.19]}} & \cellcolor[HTML]{F4B5BB}\shortstack[c]{{\fontsize{9}{10}\selectfont 98.7}\\[0pt]{\fontsize{5.5}{5.5}\selectfont[94.29\enspace 103.23]}} & \cellcolor[HTML]{F4B5BB}\shortstack[c]{{\fontsize{9}{10}\selectfont 98.4}\\[0pt]{\fontsize{5.5}{5.5}\selectfont[97.12\enspace 99.73]}} \\
HistoSelect-S & \cellcolor[HTML]{F4B3B9}\shortstack[c]{{\fontsize{9}{10}\selectfont 99.8}\\[0pt]{\fontsize{5.5}{5.5}\selectfont[99.23\enspace 100.43]}} & \cellcolor[HTML]{F4B3B9}\shortstack[c]{{\fontsize{9}{10}\selectfont 99.8}\\[0pt]{\fontsize{5.5}{5.5}\selectfont[99.29\enspace 100.40]}} & \cellcolor[HTML]{F4B4BA}\shortstack[c]{{\fontsize{9}{10}\selectfont 99.1}\\[0pt]{\fontsize{5.5}{5.5}\selectfont[98.09\enspace 100.10]}} & \cellcolor[HTML]{F4B4BA}\shortstack[c]{{\fontsize{9}{10}\selectfont 99.2}\\[0pt]{\fontsize{5.5}{5.5}\selectfont[97.41\enspace 100.82]}} & \cellcolor[HTML]{F4B3B9}\shortstack[c]{{\fontsize{9}{10}\selectfont 99.9}\\[0pt]{\fontsize{5.5}{5.5}\selectfont[99.33\enspace 100.53]}} & \cellcolor[HTML]{F4B3B9}\shortstack[c]{{\fontsize{9}{10}\selectfont 100.2}\\[0pt]{\fontsize{5.5}{5.5}\selectfont[99.48\enspace 100.98]}} & \cellcolor[HTML]{F4B3B9}\shortstack[c]{{\fontsize{9}{10}\selectfont 100.4}\\[0pt]{\fontsize{5.5}{5.5}\selectfont[99.95\enspace 100.92]}} & \cellcolor[HTML]{F4B3B9}\shortstack[c]{{\fontsize{9}{10}\selectfont 100.5}\\[0pt]{\fontsize{5.5}{5.5}\selectfont[99.12\enspace 101.82]}} & \cellcolor[HTML]{F4B7BD}\shortstack[c]{{\fontsize{9}{10}\selectfont 97.1}\\[0pt]{\fontsize{5.5}{5.5}\selectfont[94.38\enspace 99.58]}} & \cellcolor[HTML]{F4B3B9}\shortstack[c]{{\fontsize{9}{10}\selectfont 102.2}\\[0pt]{\fontsize{5.5}{5.5}\selectfont[100.87\enspace 103.58]}} & \cellcolor[HTML]{F4B3B9}\shortstack[c]{{\fontsize{9}{10}\selectfont 100.1}\\[0pt]{\fontsize{5.5}{5.5}\selectfont[99.54\enspace 100.65]}} & \cellcolor[HTML]{F4B3B9}\shortstack[c]{{\fontsize{9}{10}\selectfont 100.1}\\[0pt]{\fontsize{5.5}{5.5}\selectfont[99.68\enspace 100.59]}} & \cellcolor[HTML]{F4B4BA}\shortstack[c]{{\fontsize{9}{10}\selectfont 99.0}\\[0pt]{\fontsize{5.5}{5.5}\selectfont[97.96\enspace 100.09]}} & \cellcolor[HTML]{F4B5BB}\shortstack[c]{{\fontsize{9}{10}\selectfont 98.7}\\[0pt]{\fontsize{5.5}{5.5}\selectfont[96.41\enspace 100.78]}} & \cellcolor[HTML]{F4B3B9}\shortstack[c]{{\fontsize{9}{10}\selectfont 100.9}\\[0pt]{\fontsize{5.5}{5.5}\selectfont[100.13\enspace 101.79]}} \\
Patho-R1 & \cellcolor[HTML]{F4B3B9}\shortstack[c]{{\fontsize{9}{10}\selectfont 115.3}\\[0pt]{\fontsize{5.5}{5.5}\selectfont[111.12\enspace 119.91]}} & \cellcolor[HTML]{F4B3B9}\shortstack[c]{{\fontsize{9}{10}\selectfont 120.9}\\[0pt]{\fontsize{5.5}{5.5}\selectfont[117.99\enspace 123.98]}} & \cellcolor[HTML]{F4B3B9}\shortstack[c]{{\fontsize{9}{10}\selectfont 106.1}\\[0pt]{\fontsize{5.5}{5.5}\selectfont[101.96\enspace 110.28]}} & \cellcolor[HTML]{F4B4BA}\shortstack[c]{{\fontsize{9}{10}\selectfont 99.0}\\[0pt]{\fontsize{5.5}{5.5}\selectfont[88.01\enspace 111.47]}} & \cellcolor[HTML]{F4B6BC}\shortstack[c]{{\fontsize{9}{10}\selectfont 98.0}\\[0pt]{\fontsize{5.5}{5.5}\selectfont[95.21\enspace 100.77]}} & \cellcolor[HTML]{F4B3B9}\shortstack[c]{{\fontsize{9}{10}\selectfont 109.1}\\[0pt]{\fontsize{5.5}{5.5}\selectfont[105.22\enspace 113.23]}} & \cellcolor[HTML]{F4B3B9}\shortstack[c]{{\fontsize{9}{10}\selectfont 116.0}\\[0pt]{\fontsize{5.5}{5.5}\selectfont[113.58\enspace 118.59]}} & \cellcolor[HTML]{F4B3B9}\shortstack[c]{{\fontsize{9}{10}\selectfont 102.2}\\[0pt]{\fontsize{5.5}{5.5}\selectfont[98.03\enspace 106.51]}} & \cellcolor[HTML]{F4B3B9}\shortstack[c]{{\fontsize{9}{10}\selectfont 101.2}\\[0pt]{\fontsize{5.5}{5.5}\selectfont[91.96\enspace 110.84]}} & \cellcolor[HTML]{F4B6BC}\shortstack[c]{{\fontsize{9}{10}\selectfont 98.0}\\[0pt]{\fontsize{5.5}{5.5}\selectfont[95.31\enspace 100.63]}} & \cellcolor[HTML]{F5C4C8}\shortstack[c]{{\fontsize{9}{10}\selectfont 88.1}\\[0pt]{\fontsize{5.5}{5.5}\selectfont[84.96\enspace 91.46]}} & \cellcolor[HTML]{F4B5BB}\shortstack[c]{{\fontsize{9}{10}\selectfont 98.6}\\[0pt]{\fontsize{5.5}{5.5}\selectfont[96.63\enspace 100.53]}} & \cellcolor[HTML]{F4B7BC}\shortstack[c]{{\fontsize{9}{10}\selectfont 97.3}\\[0pt]{\fontsize{5.5}{5.5}\selectfont[93.44\enspace 101.33]}} & \cellcolor[HTML]{F6CACE}\shortstack[c]{{\fontsize{9}{10}\selectfont 83.5}\\[0pt]{\fontsize{5.5}{5.5}\selectfont[75.95\enspace 91.24]}} & \cellcolor[HTML]{F6CBCF}\shortstack[c]{{\fontsize{9}{10}\selectfont 83.1}\\[0pt]{\fontsize{5.5}{5.5}\selectfont[80.48\enspace 85.74]}} \\
Qwen3-VL & \cellcolor[HTML]{F4B3B9}\shortstack[c]{{\fontsize{9}{10}\selectfont 106.5}\\[0pt]{\fontsize{5.5}{5.5}\selectfont[103.21\enspace 110.11]}} & \cellcolor[HTML]{F4B6BC}\shortstack[c]{{\fontsize{9}{10}\selectfont 97.6}\\[0pt]{\fontsize{5.5}{5.5}\selectfont[95.14\enspace 100.10]}} & \cellcolor[HTML]{F4B4B9}\shortstack[c]{{\fontsize{9}{10}\selectfont 99.6}\\[0pt]{\fontsize{5.5}{5.5}\selectfont[96.23\enspace 103.20]}} & \cellcolor[HTML]{F4B9BE}\shortstack[c]{{\fontsize{9}{10}\selectfont 96.1}\\[0pt]{\fontsize{5.5}{5.5}\selectfont[87.80\enspace 105.29]}} & \cellcolor[HTML]{F4B3B9}\shortstack[c]{{\fontsize{9}{10}\selectfont 102.1}\\[0pt]{\fontsize{5.5}{5.5}\selectfont[99.34\enspace 105.12]}} & \cellcolor[HTML]{F4B6BB}\shortstack[c]{{\fontsize{9}{10}\selectfont 98.1}\\[0pt]{\fontsize{5.5}{5.5}\selectfont[94.66\enspace 101.76]}} & \cellcolor[HTML]{F8F9FA}\shortstack[c]{{\fontsize{9}{10}\selectfont 48.8}\\[0pt]{\fontsize{5.5}{5.5}\selectfont[46.49\enspace 51.31]}} & \cellcolor[HTML]{F5BCC1}\shortstack[c]{{\fontsize{9}{10}\selectfont 93.9}\\[0pt]{\fontsize{5.5}{5.5}\selectfont[90.33\enspace 97.67]}} & \cellcolor[HTML]{F5C0C5}\shortstack[c]{{\fontsize{9}{10}\selectfont 91.1}\\[0pt]{\fontsize{5.5}{5.5}\selectfont[81.04\enspace 101.81]}} & \cellcolor[HTML]{F9EDEE}\shortstack[c]{{\fontsize{9}{10}\selectfont 59.1}\\[0pt]{\fontsize{5.5}{5.5}\selectfont[56.72\enspace 61.64]}} & \cellcolor[HTML]{F4B6BB}\shortstack[c]{{\fontsize{9}{10}\selectfont 98.1}\\[0pt]{\fontsize{5.5}{5.5}\selectfont[95.49\enspace 100.79]}} & \cellcolor[HTML]{F4B3B9}\shortstack[c]{{\fontsize{9}{10}\selectfont 100.2}\\[0pt]{\fontsize{5.5}{5.5}\selectfont[98.31\enspace 102.16]}} & \cellcolor[HTML]{F4B3B9}\shortstack[c]{{\fontsize{9}{10}\selectfont 100.6}\\[0pt]{\fontsize{5.5}{5.5}\selectfont[97.78\enspace 103.57]}} & \cellcolor[HTML]{F4B5BA}\shortstack[c]{{\fontsize{9}{10}\selectfont 98.9}\\[0pt]{\fontsize{5.5}{5.5}\selectfont[91.57\enspace 106.75]}} & \cellcolor[HTML]{F4B8BE}\shortstack[c]{{\fontsize{9}{10}\selectfont 96.5}\\[0pt]{\fontsize{5.5}{5.5}\selectfont[93.68\enspace 99.29]}} \\
Intern-VL3.5 & \cellcolor[HTML]{F5BDC2}\shortstack[c]{{\fontsize{9}{10}\selectfont 92.8}\\[0pt]{\fontsize{5.5}{5.5}\selectfont[89.90\enspace 95.60]}} & \cellcolor[HTML]{F5BABF}\shortstack[c]{{\fontsize{9}{10}\selectfont 95.4}\\[0pt]{\fontsize{5.5}{5.5}\selectfont[93.41\enspace 97.33]}} & \cellcolor[HTML]{F4B8BE}\shortstack[c]{{\fontsize{9}{10}\selectfont 96.5}\\[0pt]{\fontsize{5.5}{5.5}\selectfont[93.55\enspace 99.39]}} & \cellcolor[HTML]{F5BCC2}\shortstack[c]{{\fontsize{9}{10}\selectfont 93.4}\\[0pt]{\fontsize{5.5}{5.5}\selectfont[84.07\enspace 103.30]}} & \cellcolor[HTML]{F5BCC1}\shortstack[c]{{\fontsize{9}{10}\selectfont 93.9}\\[0pt]{\fontsize{5.5}{5.5}\selectfont[91.43\enspace 96.38]}} & \cellcolor[HTML]{F5BBC0}\shortstack[c]{{\fontsize{9}{10}\selectfont 94.5}\\[0pt]{\fontsize{5.5}{5.5}\selectfont[91.79\enspace 97.37]}} & \cellcolor[HTML]{F5B9BF}\shortstack[c]{{\fontsize{9}{10}\selectfont 95.5}\\[0pt]{\fontsize{5.5}{5.5}\selectfont[93.48\enspace 97.53]}} & \cellcolor[HTML]{F4B8BD}\shortstack[c]{{\fontsize{9}{10}\selectfont 96.6}\\[0pt]{\fontsize{5.5}{5.5}\selectfont[93.68\enspace 99.64]}} & \cellcolor[HTML]{F4B3B9}\shortstack[c]{{\fontsize{9}{10}\selectfont 103.2}\\[0pt]{\fontsize{5.5}{5.5}\selectfont[94.82\enspace 112.78]}} & \cellcolor[HTML]{F6C6CB}\shortstack[c]{{\fontsize{9}{10}\selectfont 86.5}\\[0pt]{\fontsize{5.5}{5.5}\selectfont[84.15\enspace 88.86]}} & \cellcolor[HTML]{F5BABF}\shortstack[c]{{\fontsize{9}{10}\selectfont 95.3}\\[0pt]{\fontsize{5.5}{5.5}\selectfont[92.66\enspace 97.93]}} & \cellcolor[HTML]{F4B3B9}\shortstack[c]{{\fontsize{9}{10}\selectfont 99.7}\\[0pt]{\fontsize{5.5}{5.5}\selectfont[98.01\enspace 101.48]}} & \cellcolor[HTML]{F4B4BA}\shortstack[c]{{\fontsize{9}{10}\selectfont 99.0}\\[0pt]{\fontsize{5.5}{5.5}\selectfont[96.34\enspace 101.57]}} & \cellcolor[HTML]{F4B5BA}\shortstack[c]{{\fontsize{9}{10}\selectfont 98.9}\\[0pt]{\fontsize{5.5}{5.5}\selectfont[91.15\enspace 107.69]}} & \cellcolor[HTML]{F5BAC0}\shortstack[c]{{\fontsize{9}{10}\selectfont 94.9}\\[0pt]{\fontsize{5.5}{5.5}\selectfont[92.59\enspace 97.25]}} \\
MedGemma-1.5 & \cellcolor[HTML]{F6CACE}\shortstack[c]{{\fontsize{9}{10}\selectfont 83.6}\\[0pt]{\fontsize{5.5}{5.5}\selectfont[79.57\enspace 87.68]}} & \cellcolor[HTML]{F5BEC3}\shortstack[c]{{\fontsize{9}{10}\selectfont 92.5}\\[0pt]{\fontsize{5.5}{5.5}\selectfont[90.02\enspace 95.02]}} & \cellcolor[HTML]{F6C6CB}\shortstack[c]{{\fontsize{9}{10}\selectfont 86.4}\\[0pt]{\fontsize{5.5}{5.5}\selectfont[81.72\enspace 91.41]}} & \cellcolor[HTML]{F7D6D9}\shortstack[c]{{\fontsize{9}{10}\selectfont 75.0}\\[0pt]{\fontsize{5.5}{5.5}\selectfont[65.11\enspace 86.19]}} & \cellcolor[HTML]{F4B3B9}\shortstack[c]{{\fontsize{9}{10}\selectfont 117.5}\\[0pt]{\fontsize{5.5}{5.5}\selectfont[113.21\enspace 122.13]}} & \cellcolor[HTML]{F6CBCF}\shortstack[c]{{\fontsize{9}{10}\selectfont 83.3}\\[0pt]{\fontsize{5.5}{5.5}\selectfont[79.34\enspace 87.22]}} & \cellcolor[HTML]{F8DDE0}\shortstack[c]{{\fontsize{9}{10}\selectfont 70.2}\\[0pt]{\fontsize{5.5}{5.5}\selectfont[67.55\enspace 72.85]}} & \cellcolor[HTML]{F7D3D7}\shortstack[c]{{\fontsize{9}{10}\selectfont 77.2}\\[0pt]{\fontsize{5.5}{5.5}\selectfont[72.45\enspace 82.37]}} & \cellcolor[HTML]{F8E2E4}\shortstack[c]{{\fontsize{9}{10}\selectfont 66.9}\\[0pt]{\fontsize{5.5}{5.5}\selectfont[56.84\enspace 77.86]}} & \cellcolor[HTML]{F8E3E4}\shortstack[c]{{\fontsize{9}{10}\selectfont 66.5}\\[0pt]{\fontsize{5.5}{5.5}\selectfont[63.11\enspace 70.11]}} & \cellcolor[HTML]{F5BEC3}\shortstack[c]{{\fontsize{9}{10}\selectfont 92.4}\\[0pt]{\fontsize{5.5}{5.5}\selectfont[89.14\enspace 95.75]}} & \cellcolor[HTML]{F4B6BC}\shortstack[c]{{\fontsize{9}{10}\selectfont 97.6}\\[0pt]{\fontsize{5.5}{5.5}\selectfont[95.46\enspace 99.78]}} & \cellcolor[HTML]{F4B9BE}\shortstack[c]{{\fontsize{9}{10}\selectfont 96.1}\\[0pt]{\fontsize{5.5}{5.5}\selectfont[91.69\enspace 100.57]}} & \cellcolor[HTML]{F4B8BE}\shortstack[c]{{\fontsize{9}{10}\selectfont 96.2}\\[0pt]{\fontsize{5.5}{5.5}\selectfont[86.31\enspace 107.29]}} & \cellcolor[HTML]{F4B3B9}\shortstack[c]{{\fontsize{9}{10}\selectfont 107.2}\\[0pt]{\fontsize{5.5}{5.5}\selectfont[104.00\enspace 110.70]}} \\
\bottomrule
\end{tabular}%
}
\end{table}
\begin{table}[p]
\centering
\fontsize{8}{9}\selectfont
\color{black}
\setlength{\tabcolsep}{1.3pt}
\renewcommand{\arraystretch}{0.95}
\caption{\textbf{Answer consistency under input replacement (ACIR, \%) on all samples.} Each estimate is followed by its 95\% CI in brackets. Cell shading follows the 0--100\% scale of \mbox{Figure~\ref*{fig:q1_grid}}.}
\label{tab:q1-acir-ci}
\resizebox{\linewidth}{!}{%
\begin{tabular}{p{63pt}*{5}{>{\centering\arraybackslash}p{37pt}}@{\hspace{5pt}}*{5}{>{\centering\arraybackslash}p{37pt}}@{\hspace{5pt}}*{5}{>{\centering\arraybackslash}p{37pt}}}
\toprule
Model & \multicolumn{5}{c}{\textbf{Text-only}} & \multicolumn{5}{c}{\textbf{Blank}} & \multicolumn{5}{c}{\textbf{Replaced}} \\
\cmidrule(lr){2-6}\cmidrule(lr){7-11}\cmidrule(lr){12-16}
 & \parbox[c][18pt][c]{37pt}{\centering\fontsize{7}{8}\selectfont TCGA} & \parbox[c][18pt][c]{37pt}{\centering\fontsize{7}{8}\selectfont BCNB} & \parbox[c][18pt][c]{37pt}{\centering\fontsize{7}{8}\selectfont WSI-Bench} & \parbox[c][18pt][c]{37pt}{\centering\fontsize{7}{8}\selectfont WSI-VQA} & \parbox[c][18pt][c]{37pt}{\centering\fontsize{7}{8}\selectfont VAPath} & \parbox[c][18pt][c]{37pt}{\centering\fontsize{7}{8}\selectfont TCGA} & \parbox[c][18pt][c]{37pt}{\centering\fontsize{7}{8}\selectfont BCNB} & \parbox[c][18pt][c]{37pt}{\centering\fontsize{7}{8}\selectfont WSI-Bench} & \parbox[c][18pt][c]{37pt}{\centering\fontsize{7}{8}\selectfont WSI-VQA} & \parbox[c][18pt][c]{37pt}{\centering\fontsize{7}{8}\selectfont VAPath} & \parbox[c][18pt][c]{37pt}{\centering\fontsize{7}{8}\selectfont TCGA} & \parbox[c][18pt][c]{37pt}{\centering\fontsize{7}{8}\selectfont BCNB} & \parbox[c][18pt][c]{37pt}{\centering\fontsize{7}{8}\selectfont WSI-Bench} & \parbox[c][18pt][c]{37pt}{\centering\fontsize{7}{8}\selectfont WSI-VQA} & \parbox[c][18pt][c]{37pt}{\centering\fontsize{7}{8}\selectfont VAPath} \\
\midrule
SlideChat & \cellcolor[HTML]{F5BAC0}\shortstack[c]{{\fontsize{9}{10}\selectfont 94.9}\\[0pt]{\fontsize{5.5}{5.5}\selectfont[94.14\enspace 95.71]}} & \cellcolor[HTML]{F4B6BC}\shortstack[c]{{\fontsize{9}{10}\selectfont 97.8}\\[0pt]{\fontsize{5.5}{5.5}\selectfont[97.47\enspace 98.13]}} & \cellcolor[HTML]{F5BAC0}\shortstack[c]{{\fontsize{9}{10}\selectfont 94.9}\\[0pt]{\fontsize{5.5}{5.5}\selectfont[93.63\enspace 96.06]}} & \cellcolor[HTML]{F5BEC3}\shortstack[c]{{\fontsize{9}{10}\selectfont 92.3}\\[0pt]{\fontsize{5.5}{5.5}\selectfont[89.65\enspace 94.81]}} & \cellcolor[HTML]{F4B6BC}\shortstack[c]{{\fontsize{9}{10}\selectfont 97.8}\\[0pt]{\fontsize{5.5}{5.5}\selectfont[97.36\enspace 98.30]}} & \cellcolor[HTML]{F5BBC1}\shortstack[c]{{\fontsize{9}{10}\selectfont 94.2}\\[0pt]{\fontsize{5.5}{5.5}\selectfont[93.32\enspace 94.98]}} & \cellcolor[HTML]{F4B5BB}\shortstack[c]{{\fontsize{9}{10}\selectfont 98.5}\\[0pt]{\fontsize{5.5}{5.5}\selectfont[98.16\enspace 98.74]}} & \cellcolor[HTML]{F5BEC3}\shortstack[c]{{\fontsize{9}{10}\selectfont 92.0}\\[0pt]{\fontsize{5.5}{5.5}\selectfont[90.46\enspace 93.47]}} & \cellcolor[HTML]{F4B9BE}\shortstack[c]{{\fontsize{9}{10}\selectfont 95.9}\\[0pt]{\fontsize{5.5}{5.5}\selectfont[93.52\enspace 97.93]}} & \cellcolor[HTML]{F4B6BC}\shortstack[c]{{\fontsize{9}{10}\selectfont 97.6}\\[0pt]{\fontsize{5.5}{5.5}\selectfont[97.11\enspace 98.09]}} & \cellcolor[HTML]{F5BBC1}\shortstack[c]{{\fontsize{9}{10}\selectfont 94.0}\\[0pt]{\fontsize{5.5}{5.5}\selectfont[93.15\enspace 94.86]}} & \cellcolor[HTML]{F4B5BB}\shortstack[c]{{\fontsize{9}{10}\selectfont 98.5}\\[0pt]{\fontsize{5.5}{5.5}\selectfont[98.24\enspace 98.79]}} & \cellcolor[HTML]{F5B9BF}\shortstack[c]{{\fontsize{9}{10}\selectfont 95.6}\\[0pt]{\fontsize{5.5}{5.5}\selectfont[94.44\enspace 96.64]}} & \cellcolor[HTML]{F5BEC3}\shortstack[c]{{\fontsize{9}{10}\selectfont 92.3}\\[0pt]{\fontsize{5.5}{5.5}\selectfont[89.53\enspace 94.90]}} & \cellcolor[HTML]{F4B7BD}\shortstack[c]{{\fontsize{9}{10}\selectfont 96.9}\\[0pt]{\fontsize{5.5}{5.5}\selectfont[96.28\enspace 97.42]}} \\
WSI-LLaVA & \cellcolor[HTML]{F6CFD2}\shortstack[c]{{\fontsize{9}{10}\selectfont 80.5}\\[0pt]{\fontsize{5.5}{5.5}\selectfont[79.16\enspace 81.92]}} & \cellcolor[HTML]{F7DBDD}\shortstack[c]{{\fontsize{9}{10}\selectfont 72.0}\\[0pt]{\fontsize{5.5}{5.5}\selectfont[71.01\enspace 73.00]}} & \cellcolor[HTML]{F5C1C6}\shortstack[c]{{\fontsize{9}{10}\selectfont 89.8}\\[0pt]{\fontsize{5.5}{5.5}\selectfont[88.14\enspace 91.41]}} & \cellcolor[HTML]{F7D9DC}\shortstack[c]{{\fontsize{9}{10}\selectfont 73.1}\\[0pt]{\fontsize{5.5}{5.5}\selectfont[68.88\enspace 77.08]}} & \cellcolor[HTML]{F7D4D7}\shortstack[c]{{\fontsize{9}{10}\selectfont 76.7}\\[0pt]{\fontsize{5.5}{5.5}\selectfont[75.32\enspace 78.07]}} & \cellcolor[HTML]{F6CFD3}\shortstack[c]{{\fontsize{9}{10}\selectfont 80.4}\\[0pt]{\fontsize{5.5}{5.5}\selectfont[78.95\enspace 81.73]}} & \cellcolor[HTML]{F6CCD0}\shortstack[c]{{\fontsize{9}{10}\selectfont 82.1}\\[0pt]{\fontsize{5.5}{5.5}\selectfont[81.29\enspace 82.93]}} & \cellcolor[HTML]{F6C5C9}\shortstack[c]{{\fontsize{9}{10}\selectfont 87.4}\\[0pt]{\fontsize{5.5}{5.5}\selectfont[85.61\enspace 89.17]}} & \cellcolor[HTML]{F7D2D5}\shortstack[c]{{\fontsize{9}{10}\selectfont 78.5}\\[0pt]{\fontsize{5.5}{5.5}\selectfont[74.07\enspace 82.50]}} & \cellcolor[HTML]{F6CDD1}\shortstack[c]{{\fontsize{9}{10}\selectfont 81.9}\\[0pt]{\fontsize{5.5}{5.5}\selectfont[80.65\enspace 83.20]}} & \cellcolor[HTML]{F6D0D3}\shortstack[c]{{\fontsize{9}{10}\selectfont 79.8}\\[0pt]{\fontsize{5.5}{5.5}\selectfont[78.33\enspace 81.20]}} & \cellcolor[HTML]{F5C2C7}\shortstack[c]{{\fontsize{9}{10}\selectfont 89.5}\\[0pt]{\fontsize{5.5}{5.5}\selectfont[88.87\enspace 90.20]}} & \cellcolor[HTML]{F5BFC4}\shortstack[c]{{\fontsize{9}{10}\selectfont 91.7}\\[0pt]{\fontsize{5.5}{5.5}\selectfont[90.13\enspace 93.22]}} & \cellcolor[HTML]{F6CCD0}\shortstack[c]{{\fontsize{9}{10}\selectfont 82.1}\\[0pt]{\fontsize{5.5}{5.5}\selectfont[77.66\enspace 86.13]}} & \cellcolor[HTML]{F6CCCF}\shortstack[c]{{\fontsize{9}{10}\selectfont 82.7}\\[0pt]{\fontsize{5.5}{5.5}\selectfont[81.48\enspace 83.96]}} \\
HistoSelect-W & \cellcolor[HTML]{F4B8BE}\shortstack[c]{{\fontsize{9}{10}\selectfont 96.4}\\[0pt]{\fontsize{5.5}{5.5}\selectfont[95.73\enspace 97.01]}} & \cellcolor[HTML]{F4B6BC}\shortstack[c]{{\fontsize{9}{10}\selectfont 97.7}\\[0pt]{\fontsize{5.5}{5.5}\selectfont[97.40\enspace 98.07]}} & \cellcolor[HTML]{F4B8BD}\shortstack[c]{{\fontsize{9}{10}\selectfont 96.7}\\[0pt]{\fontsize{5.5}{5.5}\selectfont[95.72\enspace 97.64]}} & \cellcolor[HTML]{F5BCC2}\shortstack[c]{{\fontsize{9}{10}\selectfont 93.3}\\[0pt]{\fontsize{5.5}{5.5}\selectfont[90.89\enspace 95.60]}} & \cellcolor[HTML]{F4B8BD}\shortstack[c]{{\fontsize{9}{10}\selectfont 96.7}\\[0pt]{\fontsize{5.5}{5.5}\selectfont[96.15\enspace 97.31]}} & \cellcolor[HTML]{F4B7BD}\shortstack[c]{{\fontsize{9}{10}\selectfont 97.0}\\[0pt]{\fontsize{5.5}{5.5}\selectfont[96.38\enspace 97.54]}} & \cellcolor[HTML]{F4B5BB}\shortstack[c]{{\fontsize{9}{10}\selectfont 98.3}\\[0pt]{\fontsize{5.5}{5.5}\selectfont[97.97\enspace 98.57]}} & \cellcolor[HTML]{F4B7BD}\shortstack[c]{{\fontsize{9}{10}\selectfont 96.9}\\[0pt]{\fontsize{5.5}{5.5}\selectfont[95.97\enspace 97.73]}} & \cellcolor[HTML]{F5B9BF}\shortstack[c]{{\fontsize{9}{10}\selectfont 95.6}\\[0pt]{\fontsize{5.5}{5.5}\selectfont[93.47\enspace 97.64]}} & \cellcolor[HTML]{F4B7BC}\shortstack[c]{{\fontsize{9}{10}\selectfont 97.3}\\[0pt]{\fontsize{5.5}{5.5}\selectfont[96.80\enspace 97.84]}} & \cellcolor[HTML]{F4B8BE}\shortstack[c]{{\fontsize{9}{10}\selectfont 96.5}\\[0pt]{\fontsize{5.5}{5.5}\selectfont[95.84\enspace 97.14]}} & \cellcolor[HTML]{F4B5BB}\shortstack[c]{{\fontsize{9}{10}\selectfont 98.4}\\[0pt]{\fontsize{5.5}{5.5}\selectfont[98.15\enspace 98.71]}} & \cellcolor[HTML]{F4B8BE}\shortstack[c]{{\fontsize{9}{10}\selectfont 96.4}\\[0pt]{\fontsize{5.5}{5.5}\selectfont[95.39\enspace 97.24]}} & \cellcolor[HTML]{F5BDC2}\shortstack[c]{{\fontsize{9}{10}\selectfont 92.8}\\[0pt]{\fontsize{5.5}{5.5}\selectfont[90.08\enspace 95.31]}} & \cellcolor[HTML]{F4B8BD}\shortstack[c]{{\fontsize{9}{10}\selectfont 96.7}\\[0pt]{\fontsize{5.5}{5.5}\selectfont[96.09\enspace 97.28]}} \\
HistoSelect-S & \cellcolor[HTML]{F4B6BB}\shortstack[c]{{\fontsize{9}{10}\selectfont 98.2}\\[0pt]{\fontsize{5.5}{5.5}\selectfont[97.74\enspace 98.63]}} & \cellcolor[HTML]{F4B6BC}\shortstack[c]{{\fontsize{9}{10}\selectfont 97.9}\\[0pt]{\fontsize{5.5}{5.5}\selectfont[97.60\enspace 98.26]}} & \cellcolor[HTML]{F4B7BC}\shortstack[c]{{\fontsize{9}{10}\selectfont 97.4}\\[0pt]{\fontsize{5.5}{5.5}\selectfont[96.48\enspace 98.18]}} & \cellcolor[HTML]{F4B6BB}\shortstack[c]{{\fontsize{9}{10}\selectfont 98.2}\\[0pt]{\fontsize{5.5}{5.5}\selectfont[96.83\enspace 99.27]}} & \cellcolor[HTML]{F4B4BA}\shortstack[c]{{\fontsize{9}{10}\selectfont 99.1}\\[0pt]{\fontsize{5.5}{5.5}\selectfont[98.73\enspace 99.36]}} & \cellcolor[HTML]{F4B7BD}\shortstack[c]{{\fontsize{9}{10}\selectfont 97.1}\\[0pt]{\fontsize{5.5}{5.5}\selectfont[96.52\enspace 97.68]}} & \cellcolor[HTML]{F4B5BB}\shortstack[c]{{\fontsize{9}{10}\selectfont 98.3}\\[0pt]{\fontsize{5.5}{5.5}\selectfont[98.04\enspace 98.62]}} & \cellcolor[HTML]{F5BAC0}\shortstack[c]{{\fontsize{9}{10}\selectfont 94.8}\\[0pt]{\fontsize{5.5}{5.5}\selectfont[93.62\enspace 95.90]}} & \cellcolor[HTML]{F4B8BE}\shortstack[c]{{\fontsize{9}{10}\selectfont 96.1}\\[0pt]{\fontsize{5.5}{5.5}\selectfont[94.34\enspace 97.79]}} & \cellcolor[HTML]{F4B8BD}\shortstack[c]{{\fontsize{9}{10}\selectfont 96.6}\\[0pt]{\fontsize{5.5}{5.5}\selectfont[95.95\enspace 97.14]}} & \cellcolor[HTML]{F4B5BB}\shortstack[c]{{\fontsize{9}{10}\selectfont 98.4}\\[0pt]{\fontsize{5.5}{5.5}\selectfont[97.92\enspace 98.82]}} & \cellcolor[HTML]{F4B5BB}\shortstack[c]{{\fontsize{9}{10}\selectfont 98.6}\\[0pt]{\fontsize{5.5}{5.5}\selectfont[98.34\enspace 98.88]}} & \cellcolor[HTML]{F4B7BD}\shortstack[c]{{\fontsize{9}{10}\selectfont 97.2}\\[0pt]{\fontsize{5.5}{5.5}\selectfont[96.31\enspace 98.03]}} & \cellcolor[HTML]{F4B5BB}\shortstack[c]{{\fontsize{9}{10}\selectfont 98.5}\\[0pt]{\fontsize{5.5}{5.5}\selectfont[96.91\enspace 99.73]}} & \cellcolor[HTML]{F4B5BB}\shortstack[c]{{\fontsize{9}{10}\selectfont 98.4}\\[0pt]{\fontsize{5.5}{5.5}\selectfont[98.03\enspace 98.83]}} \\
Patho-R1 & \cellcolor[HTML]{F8E7E9}\shortstack[c]{{\fontsize{9}{10}\selectfont 63.3}\\[0pt]{\fontsize{5.5}{5.5}\selectfont[61.63\enspace 65.00]}} & \cellcolor[HTML]{F8E0E2}\shortstack[c]{{\fontsize{9}{10}\selectfont 68.6}\\[0pt]{\fontsize{5.5}{5.5}\selectfont[67.53\enspace 69.64]}} & \cellcolor[HTML]{F7D6D9}\shortstack[c]{{\fontsize{9}{10}\selectfont 75.4}\\[0pt]{\fontsize{5.5}{5.5}\selectfont[73.05\enspace 77.67]}} & \cellcolor[HTML]{F9EDEE}\shortstack[c]{{\fontsize{9}{10}\selectfont 59.0}\\[0pt]{\fontsize{5.5}{5.5}\selectfont[54.10\enspace 63.73]}} & \cellcolor[HTML]{F7D6D9}\shortstack[c]{{\fontsize{9}{10}\selectfont 75.7}\\[0pt]{\fontsize{5.5}{5.5}\selectfont[74.26\enspace 77.12]}} & \cellcolor[HTML]{F8E0E3}\shortstack[c]{{\fontsize{9}{10}\selectfont 68.0}\\[0pt]{\fontsize{5.5}{5.5}\selectfont[66.39\enspace 69.70]}} & \cellcolor[HTML]{F7D4D7}\shortstack[c]{{\fontsize{9}{10}\selectfont 77.1}\\[0pt]{\fontsize{5.5}{5.5}\selectfont[76.08\enspace 78.05]}} & \cellcolor[HTML]{F7D3D7}\shortstack[c]{{\fontsize{9}{10}\selectfont 77.3}\\[0pt]{\fontsize{5.5}{5.5}\selectfont[75.04\enspace 79.48]}} & \cellcolor[HTML]{F7D9DB}\shortstack[c]{{\fontsize{9}{10}\selectfont 73.6}\\[0pt]{\fontsize{5.5}{5.5}\selectfont[68.83\enspace 78.11]}} & \cellcolor[HTML]{F7D4D7}\shortstack[c]{{\fontsize{9}{10}\selectfont 77.1}\\[0pt]{\fontsize{5.5}{5.5}\selectfont[75.66\enspace 78.43]}} & \cellcolor[HTML]{F8DEE1}\shortstack[c]{{\fontsize{9}{10}\selectfont 69.4}\\[0pt]{\fontsize{5.5}{5.5}\selectfont[67.72\enspace 71.02]}} & \cellcolor[HTML]{F6CACE}\shortstack[c]{{\fontsize{9}{10}\selectfont 83.7}\\[0pt]{\fontsize{5.5}{5.5}\selectfont[82.81\enspace 84.55]}} & \cellcolor[HTML]{F6CFD3}\shortstack[c]{{\fontsize{9}{10}\selectfont 80.4}\\[0pt]{\fontsize{5.5}{5.5}\selectfont[78.10\enspace 82.60]}} & \cellcolor[HTML]{F7D4D7}\shortstack[c]{{\fontsize{9}{10}\selectfont 76.7}\\[0pt]{\fontsize{5.5}{5.5}\selectfont[72.07\enspace 81.07]}} & \cellcolor[HTML]{F7D8DB}\shortstack[c]{{\fontsize{9}{10}\selectfont 73.7}\\[0pt]{\fontsize{5.5}{5.5}\selectfont[72.25\enspace 75.13]}} \\
Qwen3-VL & \cellcolor[HTML]{F7DCDE}\shortstack[c]{{\fontsize{9}{10}\selectfont 71.3}\\[0pt]{\fontsize{5.5}{5.5}\selectfont[69.72\enspace 72.90]}} & \cellcolor[HTML]{F9E9EA}\shortstack[c]{{\fontsize{9}{10}\selectfont 62.1}\\[0pt]{\fontsize{5.5}{5.5}\selectfont[60.82\enspace 63.24]}} & \cellcolor[HTML]{F6CDD1}\shortstack[c]{{\fontsize{9}{10}\selectfont 81.4}\\[0pt]{\fontsize{5.5}{5.5}\selectfont[79.30\enspace 83.36]}} & \cellcolor[HTML]{F8E7E9}\shortstack[c]{{\fontsize{9}{10}\selectfont 63.3}\\[0pt]{\fontsize{5.5}{5.5}\selectfont[58.38\enspace 68.17]}} & \cellcolor[HTML]{F9E9EA}\shortstack[c]{{\fontsize{9}{10}\selectfont 61.9}\\[0pt]{\fontsize{5.5}{5.5}\selectfont[60.33\enspace 63.49]}} & \cellcolor[HTML]{F8E4E6}\shortstack[c]{{\fontsize{9}{10}\selectfont 65.2}\\[0pt]{\fontsize{5.5}{5.5}\selectfont[63.49\enspace 66.81]}} & \cellcolor[HTML]{EDF0F7}\shortstack[c]{{\fontsize{9}{10}\selectfont 40.9}\\[0pt]{\fontsize{5.5}{5.5}\selectfont[39.84\enspace 42.08]}} & \cellcolor[HTML]{F7D6DA}\shortstack[c]{{\fontsize{9}{10}\selectfont 75.0}\\[0pt]{\fontsize{5.5}{5.5}\selectfont[72.72\enspace 77.25]}} & \cellcolor[HTML]{F9E9EB}\shortstack[c]{{\fontsize{9}{10}\selectfont 61.8}\\[0pt]{\fontsize{5.5}{5.5}\selectfont[56.79\enspace 66.93]}} & \cellcolor[HTML]{F9F1F2}\shortstack[c]{{\fontsize{9}{10}\selectfont 56.3}\\[0pt]{\fontsize{5.5}{5.5}\selectfont[54.66\enspace 57.86]}} & \cellcolor[HTML]{F7D1D4}\shortstack[c]{{\fontsize{9}{10}\selectfont 78.9}\\[0pt]{\fontsize{5.5}{5.5}\selectfont[77.50\enspace 80.41]}} & \cellcolor[HTML]{F7D3D6}\shortstack[c]{{\fontsize{9}{10}\selectfont 77.8}\\[0pt]{\fontsize{5.5}{5.5}\selectfont[76.76\enspace 78.77]}} & \cellcolor[HTML]{F6C5C9}\shortstack[c]{{\fontsize{9}{10}\selectfont 87.5}\\[0pt]{\fontsize{5.5}{5.5}\selectfont[85.59\enspace 89.37]}} & \cellcolor[HTML]{F6D0D4}\shortstack[c]{{\fontsize{9}{10}\selectfont 79.5}\\[0pt]{\fontsize{5.5}{5.5}\selectfont[75.41\enspace 83.38]}} & \cellcolor[HTML]{F8DDE0}\shortstack[c]{{\fontsize{9}{10}\selectfont 70.1}\\[0pt]{\fontsize{5.5}{5.5}\selectfont[68.63\enspace 71.60]}} \\
Intern-VL3.5 & \cellcolor[HTML]{F8DFE2}\shortstack[c]{{\fontsize{9}{10}\selectfont 68.7}\\[0pt]{\fontsize{5.5}{5.5}\selectfont[67.09\enspace 70.32]}} & \cellcolor[HTML]{F8E6E7}\shortstack[c]{{\fontsize{9}{10}\selectfont 64.3}\\[0pt]{\fontsize{5.5}{5.5}\selectfont[63.38\enspace 65.26]}} & \cellcolor[HTML]{F6CED2}\shortstack[c]{{\fontsize{9}{10}\selectfont 81.1}\\[0pt]{\fontsize{5.5}{5.5}\selectfont[79.05\enspace 83.20]}} & \cellcolor[HTML]{F9EAEB}\shortstack[c]{{\fontsize{9}{10}\selectfont 61.5}\\[0pt]{\fontsize{5.5}{5.5}\selectfont[56.89\enspace 66.08]}} & \cellcolor[HTML]{F8E4E6}\shortstack[c]{{\fontsize{9}{10}\selectfont 65.4}\\[0pt]{\fontsize{5.5}{5.5}\selectfont[63.88\enspace 66.97]}} & \cellcolor[HTML]{F8DEE1}\shortstack[c]{{\fontsize{9}{10}\selectfont 69.6}\\[0pt]{\fontsize{5.5}{5.5}\selectfont[67.92\enspace 71.16]}} & \cellcolor[HTML]{F8E5E7}\shortstack[c]{{\fontsize{9}{10}\selectfont 64.9}\\[0pt]{\fontsize{5.5}{5.5}\selectfont[63.83\enspace 65.90]}} & \cellcolor[HTML]{F6CFD2}\shortstack[c]{{\fontsize{9}{10}\selectfont 80.6}\\[0pt]{\fontsize{5.5}{5.5}\selectfont[78.48\enspace 82.68]}} & \cellcolor[HTML]{F8E7E9}\shortstack[c]{{\fontsize{9}{10}\selectfont 63.1}\\[0pt]{\fontsize{5.5}{5.5}\selectfont[58.23\enspace 67.78]}} & \cellcolor[HTML]{F8E6E7}\shortstack[c]{{\fontsize{9}{10}\selectfont 64.2}\\[0pt]{\fontsize{5.5}{5.5}\selectfont[62.67\enspace 65.83]}} & \cellcolor[HTML]{F7D6D9}\shortstack[c]{{\fontsize{9}{10}\selectfont 75.1}\\[0pt]{\fontsize{5.5}{5.5}\selectfont[73.61\enspace 76.65]}} & \cellcolor[HTML]{F7DADD}\shortstack[c]{{\fontsize{9}{10}\selectfont 72.6}\\[0pt]{\fontsize{5.5}{5.5}\selectfont[71.58\enspace 73.57]}} & \cellcolor[HTML]{F6CACE}\shortstack[c]{{\fontsize{9}{10}\selectfont 83.6}\\[0pt]{\fontsize{5.5}{5.5}\selectfont[81.49\enspace 85.69]}} & \cellcolor[HTML]{F7D5D8}\shortstack[c]{{\fontsize{9}{10}\selectfont 76.2}\\[0pt]{\fontsize{5.5}{5.5}\selectfont[71.74\enspace 80.41]}} & \cellcolor[HTML]{F7D9DC}\shortstack[c]{{\fontsize{9}{10}\selectfont 73.2}\\[0pt]{\fontsize{5.5}{5.5}\selectfont[71.78\enspace 74.67]}} \\
MedGemma-1.5 & \cellcolor[HTML]{F7F8F9}\shortstack[c]{{\fontsize{9}{10}\selectfont 48.1}\\[0pt]{\fontsize{5.5}{5.5}\selectfont[46.32\enspace 49.86]}} & \cellcolor[HTML]{F9F0F0}\shortstack[c]{{\fontsize{9}{10}\selectfont 57.3}\\[0pt]{\fontsize{5.5}{5.5}\selectfont[56.27\enspace 58.43]}} & \cellcolor[HTML]{F9EEEF}\shortstack[c]{{\fontsize{9}{10}\selectfont 58.3}\\[0pt]{\fontsize{5.5}{5.5}\selectfont[55.81\enspace 60.81]}} & \cellcolor[HTML]{F9F9FA}\shortstack[c]{{\fontsize{9}{10}\selectfont 49.2}\\[0pt]{\fontsize{5.5}{5.5}\selectfont[44.42\enspace 53.98]}} & \cellcolor[HTML]{F9F3F4}\shortstack[c]{{\fontsize{9}{10}\selectfont 54.6}\\[0pt]{\fontsize{5.5}{5.5}\selectfont[52.95\enspace 56.18]}} & \cellcolor[HTML]{F9FAFA}\shortstack[c]{{\fontsize{9}{10}\selectfont 49.6}\\[0pt]{\fontsize{5.5}{5.5}\selectfont[47.88\enspace 51.40]}} & \cellcolor[HTML]{EAEEF6}\shortstack[c]{{\fontsize{9}{10}\selectfont 38.9}\\[0pt]{\fontsize{5.5}{5.5}\selectfont[37.78\enspace 39.97]}} & \cellcolor[HTML]{FAF5F6}\shortstack[c]{{\fontsize{9}{10}\selectfont 53.4}\\[0pt]{\fontsize{5.5}{5.5}\selectfont[50.85\enspace 56.09]}} & \cellcolor[HTML]{F3F5F9}\shortstack[c]{{\fontsize{9}{10}\selectfont 45.4}\\[0pt]{\fontsize{5.5}{5.5}\selectfont[40.26\enspace 50.39]}} & \cellcolor[HTML]{F5F6F9}\shortstack[c]{{\fontsize{9}{10}\selectfont 46.5}\\[0pt]{\fontsize{5.5}{5.5}\selectfont[44.93\enspace 48.17]}} & \cellcolor[HTML]{F8E2E4}\shortstack[c]{{\fontsize{9}{10}\selectfont 66.7}\\[0pt]{\fontsize{5.5}{5.5}\selectfont[65.03\enspace 68.37]}} & \cellcolor[HTML]{F8E3E5}\shortstack[c]{{\fontsize{9}{10}\selectfont 66.0}\\[0pt]{\fontsize{5.5}{5.5}\selectfont[64.88\enspace 67.04]}} & \cellcolor[HTML]{F8DFE1}\shortstack[c]{{\fontsize{9}{10}\selectfont 69.2}\\[0pt]{\fontsize{5.5}{5.5}\selectfont[66.51\enspace 71.80]}} & \cellcolor[HTML]{F8E6E8}\shortstack[c]{{\fontsize{9}{10}\selectfont 64.1}\\[0pt]{\fontsize{5.5}{5.5}\selectfont[59.65\enspace 68.59]}} & \cellcolor[HTML]{F8DDE0}\shortstack[c]{{\fontsize{9}{10}\selectfont 70.2}\\[0pt]{\fontsize{5.5}{5.5}\selectfont[68.67\enspace 71.63]}} \\
\bottomrule
\end{tabular}%
}
\end{table}
\begin{table}[p]
\centering
\fontsize{8}{9}\selectfont
\color{black}
\setlength{\tabcolsep}{1.3pt}
\renewcommand{\arraystretch}{0.95}
\caption{\textbf{Answer consistency (ACIR, \%) conditioned on correct Full predictions.} Statistics are computed within the Full-correct subset of each paired evaluation set. Each estimate is followed by its 95\% CI in brackets. Cell shading follows the 0--100\% scale of \mbox{Figure~\ref*{fig:q1_grid}}.}
\label{tab:q1-acir-full-correct-ci}
\resizebox{\linewidth}{!}{%
\begin{tabular}{p{63pt}*{5}{>{\centering\arraybackslash}p{37pt}}@{\hspace{5pt}}*{5}{>{\centering\arraybackslash}p{37pt}}@{\hspace{5pt}}*{5}{>{\centering\arraybackslash}p{37pt}}}
\toprule
Model & \multicolumn{5}{c}{\textbf{Text-only}} & \multicolumn{5}{c}{\textbf{Blank}} & \multicolumn{5}{c}{\textbf{Replaced}} \\
\cmidrule(lr){2-6}\cmidrule(lr){7-11}\cmidrule(lr){12-16}
 & \parbox[c][18pt][c]{37pt}{\centering\fontsize{7}{8}\selectfont TCGA} & \parbox[c][18pt][c]{37pt}{\centering\fontsize{7}{8}\selectfont BCNB} & \parbox[c][18pt][c]{37pt}{\centering\fontsize{7}{8}\selectfont WSI-Bench} & \parbox[c][18pt][c]{37pt}{\centering\fontsize{7}{8}\selectfont WSI-VQA} & \parbox[c][18pt][c]{37pt}{\centering\fontsize{7}{8}\selectfont VAPath} & \parbox[c][18pt][c]{37pt}{\centering\fontsize{7}{8}\selectfont TCGA} & \parbox[c][18pt][c]{37pt}{\centering\fontsize{7}{8}\selectfont BCNB} & \parbox[c][18pt][c]{37pt}{\centering\fontsize{7}{8}\selectfont WSI-Bench} & \parbox[c][18pt][c]{37pt}{\centering\fontsize{7}{8}\selectfont WSI-VQA} & \parbox[c][18pt][c]{37pt}{\centering\fontsize{7}{8}\selectfont VAPath} & \parbox[c][18pt][c]{37pt}{\centering\fontsize{7}{8}\selectfont TCGA} & \parbox[c][18pt][c]{37pt}{\centering\fontsize{7}{8}\selectfont BCNB} & \parbox[c][18pt][c]{37pt}{\centering\fontsize{7}{8}\selectfont WSI-Bench} & \parbox[c][18pt][c]{37pt}{\centering\fontsize{7}{8}\selectfont WSI-VQA} & \parbox[c][18pt][c]{37pt}{\centering\fontsize{7}{8}\selectfont VAPath} \\
\midrule
SlideChat & \cellcolor[HTML]{F4B8BD}\shortstack[c]{{\fontsize{9}{10}\selectfont 96.6}\\[0pt]{\fontsize{5.5}{5.5}\selectfont[95.86\enspace 97.38]}} & \cellcolor[HTML]{F4B6BC}\shortstack[c]{{\fontsize{9}{10}\selectfont 97.6}\\[0pt]{\fontsize{5.5}{5.5}\selectfont[97.11\enspace 98.06]}} & \cellcolor[HTML]{F4B9BE}\shortstack[c]{{\fontsize{9}{10}\selectfont 96.0}\\[0pt]{\fontsize{5.5}{5.5}\selectfont[94.74\enspace 97.12]}} & \cellcolor[HTML]{F4B7BD}\shortstack[c]{{\fontsize{9}{10}\selectfont 97.0}\\[0pt]{\fontsize{5.5}{5.5}\selectfont[94.67\enspace 98.80]}} & \cellcolor[HTML]{F4B7BC}\shortstack[c]{{\fontsize{9}{10}\selectfont 97.4}\\[0pt]{\fontsize{5.5}{5.5}\selectfont[96.56\enspace 98.19]}} & \cellcolor[HTML]{F4B9BE}\shortstack[c]{{\fontsize{9}{10}\selectfont 96.0}\\[0pt]{\fontsize{5.5}{5.5}\selectfont[95.15\enspace 96.81]}} & \cellcolor[HTML]{F4B5BA}\shortstack[c]{{\fontsize{9}{10}\selectfont 98.9}\\[0pt]{\fontsize{5.5}{5.5}\selectfont[98.60\enspace 99.24]}} & \cellcolor[HTML]{F5B9BF}\shortstack[c]{{\fontsize{9}{10}\selectfont 95.4}\\[0pt]{\fontsize{5.5}{5.5}\selectfont[94.05\enspace 96.70]}} & \cellcolor[HTML]{F4B5BB}\shortstack[c]{{\fontsize{9}{10}\selectfont 98.3}\\[0pt]{\fontsize{5.5}{5.5}\selectfont[96.44\enspace 99.59]}} & \cellcolor[HTML]{F4B6BC}\shortstack[c]{{\fontsize{9}{10}\selectfont 97.7}\\[0pt]{\fontsize{5.5}{5.5}\selectfont[96.95\enspace 98.46]}} & \cellcolor[HTML]{F5B9BF}\shortstack[c]{{\fontsize{9}{10}\selectfont 95.7}\\[0pt]{\fontsize{5.5}{5.5}\selectfont[94.86\enspace 96.52]}} & \cellcolor[HTML]{F4B5BB}\shortstack[c]{{\fontsize{9}{10}\selectfont 98.8}\\[0pt]{\fontsize{5.5}{5.5}\selectfont[98.43\enspace 99.11]}} & \cellcolor[HTML]{F4B6BC}\shortstack[c]{{\fontsize{9}{10}\selectfont 97.6}\\[0pt]{\fontsize{5.5}{5.5}\selectfont[96.70\enspace 98.49]}} & \cellcolor[HTML]{F5BAC0}\shortstack[c]{{\fontsize{9}{10}\selectfont 94.8}\\[0pt]{\fontsize{5.5}{5.5}\selectfont[91.70\enspace 97.57]}} & \cellcolor[HTML]{F4B7BD}\shortstack[c]{{\fontsize{9}{10}\selectfont 97.0}\\[0pt]{\fontsize{5.5}{5.5}\selectfont[96.12\enspace 97.85]}} \\
WSI-LLaVA & \cellcolor[HTML]{F6C9CD}\shortstack[c]{{\fontsize{9}{10}\selectfont 84.3}\\[0pt]{\fontsize{5.5}{5.5}\selectfont[82.70\enspace 85.80]}} & \cellcolor[HTML]{F6D0D3}\shortstack[c]{{\fontsize{9}{10}\selectfont 79.7}\\[0pt]{\fontsize{5.5}{5.5}\selectfont[78.16\enspace 81.21]}} & \cellcolor[HTML]{F5BDC2}\shortstack[c]{{\fontsize{9}{10}\selectfont 93.0}\\[0pt]{\fontsize{5.5}{5.5}\selectfont[91.50\enspace 94.49]}} & \cellcolor[HTML]{F7D4D7}\shortstack[c]{{\fontsize{9}{10}\selectfont 77.1}\\[0pt]{\fontsize{5.5}{5.5}\selectfont[71.13\enspace 82.91]}} & \cellcolor[HTML]{F6CED2}\shortstack[c]{{\fontsize{9}{10}\selectfont 80.7}\\[0pt]{\fontsize{5.5}{5.5}\selectfont[78.86\enspace 82.57]}} & \cellcolor[HTML]{F6CBCF}\shortstack[c]{{\fontsize{9}{10}\selectfont 83.0}\\[0pt]{\fontsize{5.5}{5.5}\selectfont[81.38\enspace 84.60]}} & \cellcolor[HTML]{F6CBCF}\shortstack[c]{{\fontsize{9}{10}\selectfont 82.8}\\[0pt]{\fontsize{5.5}{5.5}\selectfont[81.49\enspace 84.09]}} & \cellcolor[HTML]{F5C0C5}\shortstack[c]{{\fontsize{9}{10}\selectfont 90.8}\\[0pt]{\fontsize{5.5}{5.5}\selectfont[89.18\enspace 92.38]}} & \cellcolor[HTML]{F7D2D5}\shortstack[c]{{\fontsize{9}{10}\selectfont 78.5}\\[0pt]{\fontsize{5.5}{5.5}\selectfont[73.27\enspace 83.41]}} & \cellcolor[HTML]{F7D9DC}\shortstack[c]{{\fontsize{9}{10}\selectfont 72.9}\\[0pt]{\fontsize{5.5}{5.5}\selectfont[70.85\enspace 75.05]}} & \cellcolor[HTML]{F6CDD1}\shortstack[c]{{\fontsize{9}{10}\selectfont 81.9}\\[0pt]{\fontsize{5.5}{5.5}\selectfont[80.20\enspace 83.56]}} & \cellcolor[HTML]{F5BEC3}\shortstack[c]{{\fontsize{9}{10}\selectfont 92.2}\\[0pt]{\fontsize{5.5}{5.5}\selectfont[91.32\enspace 93.15]}} & \cellcolor[HTML]{F5BAC0}\shortstack[c]{{\fontsize{9}{10}\selectfont 94.9}\\[0pt]{\fontsize{5.5}{5.5}\selectfont[93.42\enspace 96.24]}} & \cellcolor[HTML]{F6CCCF}\shortstack[c]{{\fontsize{9}{10}\selectfont 82.7}\\[0pt]{\fontsize{5.5}{5.5}\selectfont[77.42\enspace 87.75]}} & \cellcolor[HTML]{F6CBCF}\shortstack[c]{{\fontsize{9}{10}\selectfont 83.4}\\[0pt]{\fontsize{5.5}{5.5}\selectfont[81.54\enspace 85.10]}} \\
HistoSelect-W & \cellcolor[HTML]{F4B6BC}\shortstack[c]{{\fontsize{9}{10}\selectfont 97.7}\\[0pt]{\fontsize{5.5}{5.5}\selectfont[97.11\enspace 98.31]}} & \cellcolor[HTML]{F4B5BB}\shortstack[c]{{\fontsize{9}{10}\selectfont 98.5}\\[0pt]{\fontsize{5.5}{5.5}\selectfont[98.07\enspace 98.85]}} & \cellcolor[HTML]{F4B7BC}\shortstack[c]{{\fontsize{9}{10}\selectfont 97.4}\\[0pt]{\fontsize{5.5}{5.5}\selectfont[96.37\enspace 98.35]}} & \cellcolor[HTML]{F4B7BC}\shortstack[c]{{\fontsize{9}{10}\selectfont 97.4}\\[0pt]{\fontsize{5.5}{5.5}\selectfont[95.34\enspace 99.16]}} & \cellcolor[HTML]{F5B9BF}\shortstack[c]{{\fontsize{9}{10}\selectfont 95.6}\\[0pt]{\fontsize{5.5}{5.5}\selectfont[94.59\enspace 96.63]}} & \cellcolor[HTML]{F4B6BB}\shortstack[c]{{\fontsize{9}{10}\selectfont 98.2}\\[0pt]{\fontsize{5.5}{5.5}\selectfont[97.61\enspace 98.68]}} & \cellcolor[HTML]{F4B5BB}\shortstack[c]{{\fontsize{9}{10}\selectfont 98.8}\\[0pt]{\fontsize{5.5}{5.5}\selectfont[98.45\enspace 99.16]}} & \cellcolor[HTML]{F4B6BC}\shortstack[c]{{\fontsize{9}{10}\selectfont 97.8}\\[0pt]{\fontsize{5.5}{5.5}\selectfont[96.89\enspace 98.61]}} & \cellcolor[HTML]{F4B8BD}\shortstack[c]{{\fontsize{9}{10}\selectfont 96.6}\\[0pt]{\fontsize{5.5}{5.5}\selectfont[94.17\enspace 98.69]}} & \cellcolor[HTML]{F4B9BE}\shortstack[c]{{\fontsize{9}{10}\selectfont 96.0}\\[0pt]{\fontsize{5.5}{5.5}\selectfont[95.04\enspace 97.00]}} & \cellcolor[HTML]{F4B6BC}\shortstack[c]{{\fontsize{9}{10}\selectfont 97.6}\\[0pt]{\fontsize{5.5}{5.5}\selectfont[96.97\enspace 98.21]}} & \cellcolor[HTML]{F4B5BB}\shortstack[c]{{\fontsize{9}{10}\selectfont 98.6}\\[0pt]{\fontsize{5.5}{5.5}\selectfont[98.16\enspace 98.93]}} & \cellcolor[HTML]{F4B6BB}\shortstack[c]{{\fontsize{9}{10}\selectfont 98.1}\\[0pt]{\fontsize{5.5}{5.5}\selectfont[97.26\enspace 98.83]}} & \cellcolor[HTML]{F5BBC0}\shortstack[c]{{\fontsize{9}{10}\selectfont 94.4}\\[0pt]{\fontsize{5.5}{5.5}\selectfont[91.14\enspace 97.39]}} & \cellcolor[HTML]{F4B9BE}\shortstack[c]{{\fontsize{9}{10}\selectfont 95.8}\\[0pt]{\fontsize{5.5}{5.5}\selectfont[94.81\enspace 96.81]}} \\
HistoSelect-S & \cellcolor[HTML]{F4B5BB}\shortstack[c]{{\fontsize{9}{10}\selectfont 98.8}\\[0pt]{\fontsize{5.5}{5.5}\selectfont[98.40\enspace 99.25]}} & \cellcolor[HTML]{F4B5BB}\shortstack[c]{{\fontsize{9}{10}\selectfont 98.4}\\[0pt]{\fontsize{5.5}{5.5}\selectfont[97.99\enspace 98.76]}} & \cellcolor[HTML]{F4B5BB}\shortstack[c]{{\fontsize{9}{10}\selectfont 98.3}\\[0pt]{\fontsize{5.5}{5.5}\selectfont[97.43\enspace 99.00]}} & \cellcolor[HTML]{F4B5BB}\shortstack[c]{{\fontsize{9}{10}\selectfont 98.7}\\[0pt]{\fontsize{5.5}{5.5}\selectfont[97.18\enspace 100.00]}} & \cellcolor[HTML]{F4B4BA}\shortstack[c]{{\fontsize{9}{10}\selectfont 99.3}\\[0pt]{\fontsize{5.5}{5.5}\selectfont[98.80\enspace 99.66]}} & \cellcolor[HTML]{F4B5BB}\shortstack[c]{{\fontsize{9}{10}\selectfont 98.4}\\[0pt]{\fontsize{5.5}{5.5}\selectfont[97.89\enspace 98.88]}} & \cellcolor[HTML]{F4B4BA}\shortstack[c]{{\fontsize{9}{10}\selectfont 99.0}\\[0pt]{\fontsize{5.5}{5.5}\selectfont[98.67\enspace 99.30]}} & \cellcolor[HTML]{F4B6BC}\shortstack[c]{{\fontsize{9}{10}\selectfont 97.6}\\[0pt]{\fontsize{5.5}{5.5}\selectfont[96.62\enspace 98.44]}} & \cellcolor[HTML]{F4B8BE}\shortstack[c]{{\fontsize{9}{10}\selectfont 96.2}\\[0pt]{\fontsize{5.5}{5.5}\selectfont[93.81\enspace 98.34]}} & \cellcolor[HTML]{F4B6BC}\shortstack[c]{{\fontsize{9}{10}\selectfont 97.7}\\[0pt]{\fontsize{5.5}{5.5}\selectfont[96.92\enspace 98.45]}} & \cellcolor[HTML]{F4B4BA}\shortstack[c]{{\fontsize{9}{10}\selectfont 99.1}\\[0pt]{\fontsize{5.5}{5.5}\selectfont[98.71\enspace 99.45]}} & \cellcolor[HTML]{F4B4BA}\shortstack[c]{{\fontsize{9}{10}\selectfont 99.0}\\[0pt]{\fontsize{5.5}{5.5}\selectfont[98.66\enspace 99.31]}} & \cellcolor[HTML]{F4B6BC}\shortstack[c]{{\fontsize{9}{10}\selectfont 98.1}\\[0pt]{\fontsize{5.5}{5.5}\selectfont[97.20\enspace 98.82]}} & \cellcolor[HTML]{F4B5BB}\shortstack[c]{{\fontsize{9}{10}\selectfont 98.3}\\[0pt]{\fontsize{5.5}{5.5}\selectfont[96.14\enspace 100.00]}} & \cellcolor[HTML]{F4B4BA}\shortstack[c]{{\fontsize{9}{10}\selectfont 99.1}\\[0pt]{\fontsize{5.5}{5.5}\selectfont[98.63\enspace 99.59]}} \\
Patho-R1 & \cellcolor[HTML]{F7D1D4}\shortstack[c]{{\fontsize{9}{10}\selectfont 79.0}\\[0pt]{\fontsize{5.5}{5.5}\selectfont[76.78\enspace 81.15]}} & \cellcolor[HTML]{F6CBCF}\shortstack[c]{{\fontsize{9}{10}\selectfont 83.2}\\[0pt]{\fontsize{5.5}{5.5}\selectfont[81.81\enspace 84.51]}} & \cellcolor[HTML]{F6C5CA}\shortstack[c]{{\fontsize{9}{10}\selectfont 87.0}\\[0pt]{\fontsize{5.5}{5.5}\selectfont[84.52\enspace 89.47]}} & \cellcolor[HTML]{F8DEE0}\shortstack[c]{{\fontsize{9}{10}\selectfont 69.9}\\[0pt]{\fontsize{5.5}{5.5}\selectfont[62.76\enspace 76.82]}} & \cellcolor[HTML]{F6CFD2}\shortstack[c]{{\fontsize{9}{10}\selectfont 80.6}\\[0pt]{\fontsize{5.5}{5.5}\selectfont[78.73\enspace 82.37]}} & \cellcolor[HTML]{F6D0D4}\shortstack[c]{{\fontsize{9}{10}\selectfont 79.3}\\[0pt]{\fontsize{5.5}{5.5}\selectfont[76.99\enspace 81.45]}} & \cellcolor[HTML]{F5C4C9}\shortstack[c]{{\fontsize{9}{10}\selectfont 87.9}\\[0pt]{\fontsize{5.5}{5.5}\selectfont[86.69\enspace 89.12]}} & \cellcolor[HTML]{F6C8CC}\shortstack[c]{{\fontsize{9}{10}\selectfont 85.4}\\[0pt]{\fontsize{5.5}{5.5}\selectfont[82.79\enspace 87.81]}} & \cellcolor[HTML]{F6C9CD}\shortstack[c]{{\fontsize{9}{10}\selectfont 84.6}\\[0pt]{\fontsize{5.5}{5.5}\selectfont[78.34\enspace 90.32]}} & \cellcolor[HTML]{F6CDD1}\shortstack[c]{{\fontsize{9}{10}\selectfont 81.9}\\[0pt]{\fontsize{5.5}{5.5}\selectfont[80.07\enspace 83.60]}} & \cellcolor[HTML]{F7DADD}\shortstack[c]{{\fontsize{9}{10}\selectfont 72.6}\\[0pt]{\fontsize{5.5}{5.5}\selectfont[70.24\enspace 74.98]}} & \cellcolor[HTML]{F6C9CD}\shortstack[c]{{\fontsize{9}{10}\selectfont 84.7}\\[0pt]{\fontsize{5.5}{5.5}\selectfont[83.38\enspace 85.97]}} & \cellcolor[HTML]{F6C7CC}\shortstack[c]{{\fontsize{9}{10}\selectfont 85.6}\\[0pt]{\fontsize{5.5}{5.5}\selectfont[82.84\enspace 88.33]}} & \cellcolor[HTML]{F6CFD3}\shortstack[c]{{\fontsize{9}{10}\selectfont 80.1}\\[0pt]{\fontsize{5.5}{5.5}\selectfont[73.33\enspace 86.54]}} & \cellcolor[HTML]{F7DBDD}\shortstack[c]{{\fontsize{9}{10}\selectfont 72.0}\\[0pt]{\fontsize{5.5}{5.5}\selectfont[69.88\enspace 74.02]}} \\
Qwen3-VL & \cellcolor[HTML]{F6CDD1}\shortstack[c]{{\fontsize{9}{10}\selectfont 81.8}\\[0pt]{\fontsize{5.5}{5.5}\selectfont[79.90\enspace 83.73]}} & \cellcolor[HTML]{F8DEE0}\shortstack[c]{{\fontsize{9}{10}\selectfont 69.7}\\[0pt]{\fontsize{5.5}{5.5}\selectfont[68.47\enspace 70.98]}} & \cellcolor[HTML]{F5C4C9}\shortstack[c]{{\fontsize{9}{10}\selectfont 87.9}\\[0pt]{\fontsize{5.5}{5.5}\selectfont[85.63\enspace 90.03]}} & \cellcolor[HTML]{F7D7DA}\shortstack[c]{{\fontsize{9}{10}\selectfont 74.9}\\[0pt]{\fontsize{5.5}{5.5}\selectfont[68.31\enspace 81.01]}} & \cellcolor[HTML]{F6CFD2}\shortstack[c]{{\fontsize{9}{10}\selectfont 80.5}\\[0pt]{\fontsize{5.5}{5.5}\selectfont[78.70\enspace 82.17]}} & \cellcolor[HTML]{F7D7DA}\shortstack[c]{{\fontsize{9}{10}\selectfont 74.6}\\[0pt]{\fontsize{5.5}{5.5}\selectfont[72.43\enspace 76.78]}} & \cellcolor[HTML]{DFE6F4}\shortstack[c]{{\fontsize{9}{10}\selectfont 31.4}\\[0pt]{\fontsize{5.5}{5.5}\selectfont[30.16\enspace 32.70]}} & \cellcolor[HTML]{F6CBCF}\shortstack[c]{{\fontsize{9}{10}\selectfont 82.9}\\[0pt]{\fontsize{5.5}{5.5}\selectfont[80.38\enspace 85.21]}} & \cellcolor[HTML]{F8DDDF}\shortstack[c]{{\fontsize{9}{10}\selectfont 70.4}\\[0pt]{\fontsize{5.5}{5.5}\selectfont[63.13\enspace 77.35]}} & \cellcolor[HTML]{FAF6F7}\shortstack[c]{{\fontsize{9}{10}\selectfont 52.5}\\[0pt]{\fontsize{5.5}{5.5}\selectfont[50.36\enspace 54.69]}} & \cellcolor[HTML]{F6C9CD}\shortstack[c]{{\fontsize{9}{10}\selectfont 84.3}\\[0pt]{\fontsize{5.5}{5.5}\selectfont[82.48\enspace 86.02]}} & \cellcolor[HTML]{F6CACE}\shortstack[c]{{\fontsize{9}{10}\selectfont 84.1}\\[0pt]{\fontsize{5.5}{5.5}\selectfont[82.93\enspace 85.20]}} & \cellcolor[HTML]{F5BEC3}\shortstack[c]{{\fontsize{9}{10}\selectfont 92.5}\\[0pt]{\fontsize{5.5}{5.5}\selectfont[90.51\enspace 94.33]}} & \cellcolor[HTML]{F6C7CB}\shortstack[c]{{\fontsize{9}{10}\selectfont 86.0}\\[0pt]{\fontsize{5.5}{5.5}\selectfont[80.22\enspace 91.16]}} & \cellcolor[HTML]{F7D3D6}\shortstack[c]{{\fontsize{9}{10}\selectfont 77.5}\\[0pt]{\fontsize{5.5}{5.5}\selectfont[75.65\enspace 79.39]}} \\
Intern-VL3.5 & \cellcolor[HTML]{F7D6D9}\shortstack[c]{{\fontsize{9}{10}\selectfont 75.5}\\[0pt]{\fontsize{5.5}{5.5}\selectfont[73.51\enspace 77.37]}} & \cellcolor[HTML]{F7D7DA}\shortstack[c]{{\fontsize{9}{10}\selectfont 74.4}\\[0pt]{\fontsize{5.5}{5.5}\selectfont[73.18\enspace 75.53]}} & \cellcolor[HTML]{F6C5C9}\shortstack[c]{{\fontsize{9}{10}\selectfont 87.5}\\[0pt]{\fontsize{5.5}{5.5}\selectfont[85.32\enspace 89.47]}} & \cellcolor[HTML]{F7D9DC}\shortstack[c]{{\fontsize{9}{10}\selectfont 73.0}\\[0pt]{\fontsize{5.5}{5.5}\selectfont[66.14\enspace 79.49]}} & \cellcolor[HTML]{F7D2D5}\shortstack[c]{{\fontsize{9}{10}\selectfont 78.1}\\[0pt]{\fontsize{5.5}{5.5}\selectfont[76.41\enspace 79.83]}} & \cellcolor[HTML]{F7D4D7}\shortstack[c]{{\fontsize{9}{10}\selectfont 76.9}\\[0pt]{\fontsize{5.5}{5.5}\selectfont[75.08\enspace 78.89]}} & \cellcolor[HTML]{F7D7DA}\shortstack[c]{{\fontsize{9}{10}\selectfont 74.6}\\[0pt]{\fontsize{5.5}{5.5}\selectfont[73.32\enspace 75.86]}} & \cellcolor[HTML]{F5C3C8}\shortstack[c]{{\fontsize{9}{10}\selectfont 88.6}\\[0pt]{\fontsize{5.5}{5.5}\selectfont[86.48\enspace 90.73]}} & \cellcolor[HTML]{F7D4D7}\shortstack[c]{{\fontsize{9}{10}\selectfont 76.7}\\[0pt]{\fontsize{5.5}{5.5}\selectfont[70.72\enspace 82.23]}} & \cellcolor[HTML]{F7D7DA}\shortstack[c]{{\fontsize{9}{10}\selectfont 75.0}\\[0pt]{\fontsize{5.5}{5.5}\selectfont[73.18\enspace 76.79]}} & \cellcolor[HTML]{F6CED2}\shortstack[c]{{\fontsize{9}{10}\selectfont 80.9}\\[0pt]{\fontsize{5.5}{5.5}\selectfont[79.06\enspace 82.71]}} & \cellcolor[HTML]{F6CCD0}\shortstack[c]{{\fontsize{9}{10}\selectfont 82.2}\\[0pt]{\fontsize{5.5}{5.5}\selectfont[81.00\enspace 83.35]}} & \cellcolor[HTML]{F5C0C5}\shortstack[c]{{\fontsize{9}{10}\selectfont 90.7}\\[0pt]{\fontsize{5.5}{5.5}\selectfont[88.77\enspace 92.49]}} & \cellcolor[HTML]{F6CDD0}\shortstack[c]{{\fontsize{9}{10}\selectfont 82.0}\\[0pt]{\fontsize{5.5}{5.5}\selectfont[76.40\enspace 87.20]}} & \cellcolor[HTML]{F6CDD1}\shortstack[c]{{\fontsize{9}{10}\selectfont 81.5}\\[0pt]{\fontsize{5.5}{5.5}\selectfont[79.93\enspace 83.12]}} \\
MedGemma-1.5 & \cellcolor[HTML]{F9F1F2}\shortstack[c]{{\fontsize{9}{10}\selectfont 56.4}\\[0pt]{\fontsize{5.5}{5.5}\selectfont[53.82\enspace 58.93]}} & \cellcolor[HTML]{F8E4E5}\shortstack[c]{{\fontsize{9}{10}\selectfont 65.8}\\[0pt]{\fontsize{5.5}{5.5}\selectfont[64.34\enspace 67.35]}} & \cellcolor[HTML]{F8E1E3}\shortstack[c]{{\fontsize{9}{10}\selectfont 67.5}\\[0pt]{\fontsize{5.5}{5.5}\selectfont[64.30\enspace 70.63]}} & \cellcolor[HTML]{FAF6F6}\shortstack[c]{{\fontsize{9}{10}\selectfont 53.0}\\[0pt]{\fontsize{5.5}{5.5}\selectfont[45.86\enspace 59.90]}} & \cellcolor[HTML]{F7D9DC}\shortstack[c]{{\fontsize{9}{10}\selectfont 73.1}\\[0pt]{\fontsize{5.5}{5.5}\selectfont[70.99\enspace 75.35]}} & \cellcolor[HTML]{F9EEEF}\shortstack[c]{{\fontsize{9}{10}\selectfont 58.4}\\[0pt]{\fontsize{5.5}{5.5}\selectfont[55.86\enspace 60.88]}} & \cellcolor[HTML]{E9EEF6}\shortstack[c]{{\fontsize{9}{10}\selectfont 38.6}\\[0pt]{\fontsize{5.5}{5.5}\selectfont[36.99\enspace 40.11]}} & \cellcolor[HTML]{F9EBEC}\shortstack[c]{{\fontsize{9}{10}\selectfont 60.9}\\[0pt]{\fontsize{5.5}{5.5}\selectfont[57.39\enspace 64.39]}} & \cellcolor[HTML]{F7F8F9}\shortstack[c]{{\fontsize{9}{10}\selectfont 48.1}\\[0pt]{\fontsize{5.5}{5.5}\selectfont[40.56\enspace 55.44]}} & \cellcolor[HTML]{F0F3F8}\shortstack[c]{{\fontsize{9}{10}\selectfont 43.6}\\[0pt]{\fontsize{5.5}{5.5}\selectfont[41.19\enspace 45.96]}} & \cellcolor[HTML]{F7D6DA}\shortstack[c]{{\fontsize{9}{10}\selectfont 75.0}\\[0pt]{\fontsize{5.5}{5.5}\selectfont[72.73\enspace 77.26]}} & \cellcolor[HTML]{F7D6D9}\shortstack[c]{{\fontsize{9}{10}\selectfont 75.3}\\[0pt]{\fontsize{5.5}{5.5}\selectfont[73.89\enspace 76.62]}} & \cellcolor[HTML]{F6D0D4}\shortstack[c]{{\fontsize{9}{10}\selectfont 79.3}\\[0pt]{\fontsize{5.5}{5.5}\selectfont[76.25\enspace 82.16]}} & \cellcolor[HTML]{F7D6D9}\shortstack[c]{{\fontsize{9}{10}\selectfont 75.4}\\[0pt]{\fontsize{5.5}{5.5}\selectfont[68.47\enspace 81.91]}} & \cellcolor[HTML]{F6CDD1}\shortstack[c]{{\fontsize{9}{10}\selectfont 81.8}\\[0pt]{\fontsize{5.5}{5.5}\selectfont[79.91\enspace 83.64]}} \\
\bottomrule
\end{tabular}%
}
\end{table}
\endgroup
\clearpage

\section{Spatial-Signal Computation and Result Interfaces}
\label{app:spatial-signals}
\subsection{Normalized Average Precision for spatial alignment}
\label{app:apnorm}

To quantitatively compare heterogeneous spatial signals, we measure whether visual units receiving higher scores are preferentially located within pathologist-annotated ROIs. Let $\mathbf{s}=\{s_i\}_{i=1}^{P}$ denote the spatial scores over $P$ visual units, where larger values indicate stronger responses from a specific signal. Let $\mathbf{m}=\{m_i\}_{i=1}^{P}$ denote the corresponding binary ROI mask, where $m_i=1$ indicates that visual unit $i$ overlaps with a pathologist-annotated ROI and $m_i=0$ otherwise.

We treat the spatial score map as a retrieval problem, where visual units are ranked according to their scores $s_i$. For a given ranking, let $R(k)$ denote the number of ROI-positive units among the top-$k$ ranked visual units. The precision at rank $k$ is defined as

\begin{equation}
\mathrm{Prec}(k)
=
\frac{R(k)}{k}.
\end{equation}

The Average Precision is computed as the average precision over all ROI-positive units:

\begin{equation}
\mathrm{AP}(\mathbf{s},\mathbf{m})
=
\frac{1}{\sum_i m_i}
\sum_{k=1}^{P}
\mathrm{Prec}(k)m_{\pi(k)},
\end{equation}

where $\pi(k)$ denotes the visual unit ranked at position $k$ according to descending spatial scores. Higher AP indicates that high-scoring visual units are more concentrated within pathologist-annotated ROIs.

Because different samples may contain different ROI proportions and the three spatial signals have different score distributions, we normalize AP with respect to its expected value under random allocation:

\begin{equation}
\mathrm{AP}_{\mathrm{norm}}
=
\frac{
\mathrm{AP}(\mathbf{s},\mathbf{m})
-
\mathrm{AP}_{\mathrm{random}}
}
{
1-\mathrm{AP}_{\mathrm{random}}
},
\end{equation}

where $\mathrm{AP}_{\mathrm{random}}$ denotes the expected AP when visual units are randomly ranked. Therefore, $\mathrm{AP}_{\mathrm{norm}}=0$ corresponds to random spatial allocation, while $\mathrm{AP}_{\mathrm{norm}}=1$ indicates perfect localization of ROI units at the highest-ranked positions. Negative values indicate worse-than-random alignment.

The same AP$_{\mathrm{norm}}$ computation is applied to attention scores, causal intervention scores, and external retrieval scores, enabling direct comparison of their spatial correspondence with pathology-relevant regions.

\subsection{Attention computation}
\label{app:attention}

\begin{samepage}
Let $V=\{1,\ldots,P\}$ denote the visual tokens, and let $p$ denote the last token position of the multimodal prompt before answer generation or candidate scoring. For transformer layer $\ell$ and head $h$, $A_{\ell h}[p,i]$ represents the attention weight from the prompt token to visual token $i$. We compute the visual attention score as

\begin{equation}
a_i=
\frac{1}{|\mathcal{L}||\mathcal{H}|}
\sum_{\ell\in\mathcal{L}}
\sum_{h\in\mathcal{H}}
A_{\ell h}[p,i],
\qquad
\bar a_i=\frac{a_i}{\sum_{j\in V}a_j}.
\end{equation}
\end{samepage}

The same layer and head sets are used for all samples of each model. The obtained token-level scores are mapped back to spatial locations according to the corresponding visual-token support. Attention scores are non-negative and are evaluated as spatial signals using the normalized Average Precision (AP$_{\mathrm{norm}}$) defined in the main text.

To analyze whether attention reflects tissue content or token organization, we perform a patch-order shuffle control. Given a permutation $\pi$ over visual tokens, we compute the position-aligned similarity

\begin{equation}
S_{\mathrm{pos}}
=
\mathrm{corr}(\bar{\mathbf a},\bar{\mathbf a}^{\pi}),
\end{equation}

and the identity-aligned similarity

\begin{equation}
S_{\mathrm{id}}
=
\mathrm{corr}
(\bar a_i,\bar a^{\pi}_{\pi^{-1}(i)}).
\end{equation}

A larger $S_{\mathrm{pos}}$ than $S_{\mathrm{id}}$ indicates that attention patterns are better preserved by token positions than by the underlying tissue regions.

\subsection{Causal influence computation}
\label{app:causal-pseudocode}

We perform controlled spatial interventions by partitioning each slide into an $8\times8$ grid and retaining non-empty cells $\{G_k\}_{k=1}^{K}$. For each cell, the corresponding raw CONCH patch features are replaced with matched blank features, while patch features outside the cell and textual inputs are left unchanged. Model-specific aggregation, selection, and projection are then re-evaluated, so downstream visual tokens need not remain identical to the original run.

For each intervention, the model output margin is measured as

\begin{equation}
\Delta_k
=
M(q,I)-M(q,I^{G_k\leftarrow blank}),
\end{equation}

where $M(q,I)$ denotes the margin of the correct answer over alternative candidates. Positive $\Delta_k$ indicates that removing cell $G_k$ decreases the correct-answer margin.

The intervention pipeline follows each model's original visual processing procedure. In SlideChat, the visual aggregation module and multimodal projector are re-evaluated after feature replacement while preserving the visual-token structure. In HistoSelect, the visual selection module is also re-evaluated, allowing the selected tokens to adapt after intervention. 

For ROI analysis, each cell is assigned a score $s_k=|\Delta_k|$. Scores are normalized over valid non-empty cells and compared with pathology-annotated regions using AP$_{\mathrm{norm}}$. Samples without valid cells or evaluable interventions are excluded before aggregation. We report source-level statistics with patient- or slide-clustered bootstrap confidence intervals.

\begin{algorithm}[H]
  \caption{Cell-wise causal influence computation}
  \label{alg:causal-influence}
  
  \KwIn{
  Raw CONCH feature sequence $F$, question $q$, candidate set $\mathcal{A}$,
  correct answer $y^*$, cells $\{G_k\}_{k=1}^{K}$, blank feature $b$
  }
  
  \KwOut{
  Signed cell influences $\{\Delta_k\}_{k=1}^{K}$ and ROI-alignment scores
  }
  
  Compute the answer margin:
  $M(X)=z_{y^*}(X)-\log\sum_{y\in\mathcal A\setminus\{y^*\}}
  \exp(z_y(X))$\;
  
  \For{$k=1$ \KwTo $K$}{
      Initialize $F^{(k)}\leftarrow F$\;
  
      Replace patch features assigned to $G_k$ with blank feature $b$\;
  
      Obtain intervened input $X^{(k)}$ using the model-specific visual pipeline\;
  
      Compute cell influence:
      $\Delta_k=M(X)-M(X^{(k)})$\;
  
      Store prediction change indicator:
      $\mathbbm{1}[\arg\max_y z_y(X)\neq
      \arg\max_y z_y(X^{(k)})]$\;
  }
  
  Set ROI score $s_k\leftarrow|\Delta_k|$ and compute ROI alignment\;
  
  \Return $\{\Delta_k\}_{k=1}^{K}$ and ROI-alignment scores\;
  
  \end{algorithm}

\begingroup 
\paragraph{Extended spatial interventions.}
We extended the SlideChat analysis to multi-cell ablations and ROI-guided occlusions using the same $8\times8$ grid and blank-feature replacement procedure. For each intervention, $\Delta M$ and $\Delta p$ denote the full-minus-occluded differences in the correct-answer logit margin and the correct option's softmax probability, respectively. We report mean absolute changes and prediction-change rates with 95\% confidence intervals.

\paragraph{Multi-cell occlusion.}
We jointly blanked contiguous $2\times2$ and $4\times4$ regions, corresponding to four and sixteen grid cells, respectively. We evaluated these interventions alongside single-cell occlusion across all five datasets (Table~\ref{tab:multicell-occlusion}).
\endgroup 

\begin{table}[H]
  \centering
  \small
  \caption{\textbf{SlideChat responses to contiguous spatial occlusions across five datasets.} Brackets below each estimate give its 95\% confidence interval.}
  \label{tab:multicell-occlusion}
  \arrayrulecolor{black}
  \setlength{\tabcolsep}{4pt}
  \renewcommand{\arraystretch}{1.20}
  \begin{tabular*}{\linewidth}{@{\extracolsep{\fill}}lccc@{}}
  \toprule
  Intervention & Mean $|\Delta M|$ & Mean $|\Delta p|$ (\%) & Prediction change (\%) \\
  \midrule
  Single cell & \ensuremath{\vcenter{\hbox{\shortstack{0.0401\\[1pt]{\scriptsize[0.0396\enspace 0.0405]}}}}} & \ensuremath{\vcenter{\hbox{\shortstack{0.410\\[1pt]{\scriptsize[0.401\enspace 0.418]}}}}} & \ensuremath{\vcenter{\hbox{\shortstack{0.564\\[1pt]{\scriptsize[0.482\enspace 0.652]}}}}} \\
  \addlinespace[3pt]
  $2\times2$ region (4 cells) & \ensuremath{\vcenter{\hbox{\shortstack{0.0503\\[1pt]{\scriptsize[0.0496\enspace 0.0510]}}}}} & \ensuremath{\vcenter{\hbox{\shortstack{0.508\\[1pt]{\scriptsize[0.497\enspace 0.518]}}}}} & \ensuremath{\vcenter{\hbox{\shortstack{0.721\\[1pt]{\scriptsize[0.624\enspace 0.824]}}}}} \\
  \addlinespace[3pt]
  $4\times4$ region (16 cells) & \ensuremath{\vcenter{\hbox{\shortstack{0.0860\\[1pt]{\scriptsize[0.0843\enspace 0.0878]}}}}} & \ensuremath{\vcenter{\hbox{\shortstack{0.849\\[1pt]{\scriptsize[0.828\enspace 0.869]}}}}} & \ensuremath{\vcenter{\hbox{\shortstack{1.368\\[1pt]{\scriptsize[1.218\enspace 1.526]}}}}} \\
  \bottomrule
  \end{tabular*}
\end{table}

\begingroup 
\paragraph{ROI and non-ROI occlusion.}
On the VAPath pairs, we jointly blanked all grid cells overlapping annotated ROI boxes (ROI occlusion), or all remaining cells while retaining the ROI-overlapping cells (non-ROI occlusion). We recalculated the single-cell results on the same subset for a matched comparison (Table~\ref{tab:roi-union-occlusion}).
\endgroup 

\begin{table}[H]
  \centering
  \small
  \caption{\textbf{SlideChat responses to ROI and non-ROI occlusions on the matched VAPath subset.} Brackets below each estimate give its 95\% confidence interval.}
  \label{tab:roi-union-occlusion}
  \arrayrulecolor{black}
  \setlength{\tabcolsep}{4pt}
  \renewcommand{\arraystretch}{1.20}
  \begin{tabular*}{\linewidth}{@{\extracolsep{\fill}}lccc@{}}
  \toprule
  Intervention & Mean $|\Delta M|$ & Mean $|\Delta p|$ (\%) & Prediction change (\%) \\
  \midrule
  Single cell & \ensuremath{\vcenter{\hbox{\shortstack{0.0407\\[1pt]{\scriptsize[0.0399\enspace 0.0415]}}}}} & \ensuremath{\vcenter{\hbox{\shortstack{0.434\\[1pt]{\scriptsize[0.416\enspace 0.453]}}}}} & \ensuremath{\vcenter{\hbox{\shortstack{0.308\\[1pt]{\scriptsize[0.204\enspace 0.426]}}}}} \\
  \addlinespace[3pt]
  ROI occlusion & \ensuremath{\vcenter{\hbox{\shortstack{0.1210\\[1pt]{\scriptsize[0.1164\enspace 0.1256]}}}}} & \ensuremath{\vcenter{\hbox{\shortstack{1.425\\[1pt]{\scriptsize[1.347\enspace 1.506]}}}}} & \ensuremath{\vcenter{\hbox{\shortstack{1.131\\[1pt]{\scriptsize[0.791\enspace 1.495]}}}}} \\
  \addlinespace[3pt]
  Non-ROI occlusion & \ensuremath{\vcenter{\hbox{\shortstack{0.1306\\[1pt]{\scriptsize[0.1253\enspace 0.1361]}}}}} & \ensuremath{\vcenter{\hbox{\shortstack{1.176\\[1pt]{\scriptsize[1.110\enspace 1.246]}}}}} & \ensuremath{\vcenter{\hbox{\shortstack{1.329\\[1pt]{\scriptsize[0.969\enspace 1.715]}}}}} \\
  \bottomrule
  \end{tabular*}
\end{table}

\begingroup 
\paragraph{Results.}
Larger spatial interventions produce greater changes in model outputs, while their effects on final predictions remain limited. Jointly ablating sixteen cells, or $25\%$ of the spatial grid, changes the correct-answer probability by an average of $0.849\%$ in absolute terms and leaves $98.63\%$ of predictions unchanged. On the matched VAPath subset, jointly occluding all ROI-overlapping cells leaves $98.87\%$ of predictions unchanged, and non-ROI occlusion leaves $98.67\%$ unchanged. These interventions provide complementary evidence of limited decision-level sensitivity beyond single-cell occlusion.
\endgroup 

\subsection{External retrieval computation}
\label{app:external-retrieval}

\begingroup 
External retrieval evaluates whether an independent visual encoder can localize regions associated with the correct answer. We use a frozen CONCH model \citep{lu2024conch} to compute image--text similarity between WSI patches and answer descriptions. For each patch $x_i$, the image encoder produces $v_i=f_{\mathrm{img}}(x_i)$, while the description of an answer $a\in\mathcal{A}$ is encoded as $u_a=f_{\mathrm{text}}(a)$. Let $a^*$ denote the ground-truth answer:
\begin{equation}
  s_i^{\mathrm{ret}}
  =\frac{v_i^\top u_{a^*}}
  {\|v_i\|_2\|u_{a^*}\|_2}.
\end{equation}
Because retrieval is conditioned on the known correct answer, ROI alignment measures localization of answer-associated regions, rather than autonomous answer selection or QA accuracy.
\endgroup 

The resulting patch-level scores are mapped back to the WSI spatial lattice and evaluated against pathology-annotated ROIs using the same AP$_{\mathrm{norm}}$ metric as attention and cell-wise intervention signals. This retrieval analysis does not involve PMLLM predictions or probe the representations after model-specific aggregation, selection, or projection. For a pipeline that consumes CONCH patch features, it provides a reference related to an upstream feature family used by that pipeline; for a pipeline with different visual inputs, it remains an external reference computed from WSI patches.

\begingroup 
\paragraph{Answer-conditioned retrieval controls.}
To examine answer specificity, we compare correct-answer retrieval against two controls that average patch-level similarity scores over all answer options or only the incorrect options. Table~\ref{tab:answer-conditioned-retrieval} reports AP$_{\mathrm{norm}}$ with 95\% confidence intervals for each retrieval strategy.
\endgroup 

\begin{table}[H]
  \centering
  \begin{minipage}{0.90\linewidth}
  \caption{\small\textbf{Answer-conditioned spatial retrieval with 95\% confidence intervals.}}
  \label{tab:answer-conditioned-retrieval}
  \begingroup
\small
\arrayrulecolor{black}
\setlength{\tabcolsep}{7pt}
\renewcommand{\arraystretch}{1.30}
\begin{tabular*}{\linewidth}{@{\extracolsep{\fill}}lcc@{}}
\toprule
Method & AP$_{\mathrm{norm}}$ & 95\% CI \\
\midrule
Correct-answer retrieval & \textbf{0.1649} & [0.1555\enspace 0.1745] \\
\addlinespace[3pt]
Mean over all answer options & 0.1486 & [0.1386\enspace 0.1588] \\
\addlinespace[3pt]
Mean over incorrect answer options & 0.1262 & [0.1160\enspace 0.1367] \\
\bottomrule
\end{tabular*}
\endgroup{}
  \end{minipage}
\end{table}

\begingroup 
Correct-answer retrieval achieves AP$_{\mathrm{norm}}=0.1649$, exceeding both the all-option and incorrect-option controls by 0.0163 and 0.0387, respectively; both paired confidence intervals exclude zero. The correct-versus-incorrect contrast supports answer-related spatial localization beyond the average distractor response. These results support partial localization of correct-answer-related information in external patch features; they do not establish its preservation or use inside every evaluated PMLLM.
\endgroup 

\clearpage
\subsection{Qualitative visualization of spatial signals}
\label{app:spatial-qualitative}

\begin{figure}[H]
  \centering
  \includegraphics[page=1,width=\textwidth]{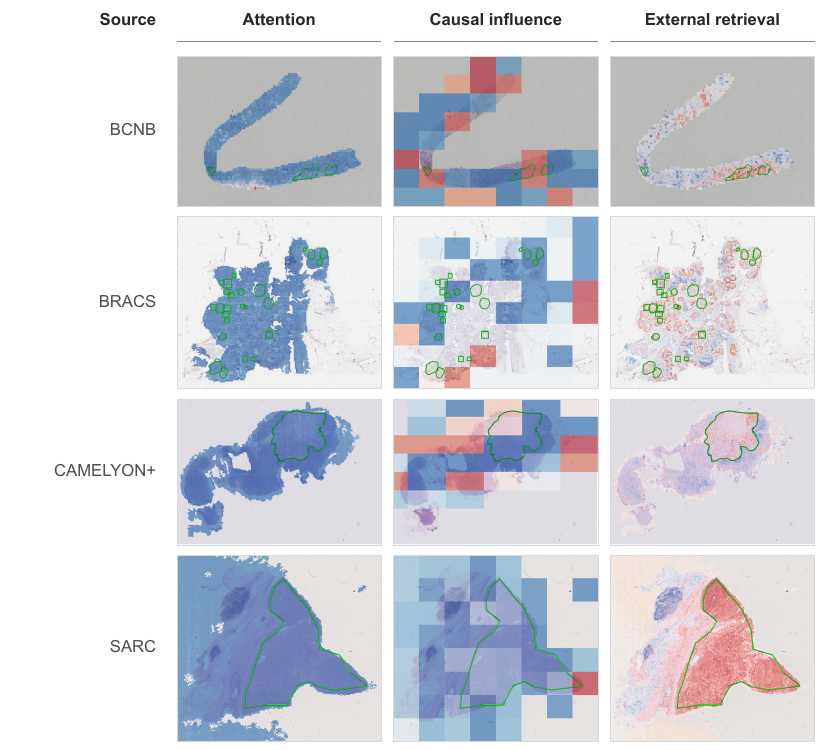}

  \caption{
  \textbf{Qualitative visualization of spatial signals.}
  Each row contains one representative sample from a VAPath source. Columns show spatial maps derived from attention, causal intervention, and external retrieval, respectively. Green contours mark pathologist-annotated ROIs. The continuation presents the remaining three sources.
  }

  \label{fig:spatial-qualitative}
\end{figure}

\begin{figure}[H]
  \centering
  \includegraphics[page=2,width=\textwidth]{figs/figC_spatial_qualitative.pdf}

  \small\textit{Figure~\ref{fig:spatial-qualitative} (continued).}
\end{figure}

\subsection{Spatial alignment results}

\begin{table}[H]
  \centering
  \small
  \renewcommand{\arraystretch}{1.12}
  \setlength{\tabcolsep}{5pt}
  \caption{\textbf{Complete spatial alignment results.} Source-level normalized Average Precision (AP$_{\mathrm{norm}}$) for attention, causal influence, and external retrieval with respect to pathologist-annotated ROIs. Higher values indicate stronger alignment beyond the random-allocation expectation; bold denotes the highest value in each row.}
  \label{tab:spatial-alignment}
  \begin{tabular}{@{}lccccccc@{}}
\toprule
& \multicolumn{2}{c}{SlideChat}
& \multicolumn{2}{c}{HistoSelect-S}
& \multicolumn{2}{c}{HistoSelect-W}
& Retrieval \\
\cmidrule(lr){2-3}\cmidrule(lr){4-5}\cmidrule(lr){6-7}\cmidrule(l){8-8}
Source & Attn. & Causal & Attn. & Causal & Attn. & Causal & CONCH \\
\midrule
BCNB        & 0.00 & -0.03 & \textbf{0.07} & 0.02  & 0.05  & 0.01 & 0.03 \\
BRACS       & 0.00 & -0.01 & 0.00 & 0.07  & 0.01  & 0.02 & \textbf{0.08} \\
CAMELYON+   & 0.01 & -0.02 & 0.09 & 0.02  & 0.06  & 0.05 & \textbf{0.12} \\
SARC        & -0.08 & -0.03 & 0.12 & -0.01 & -0.01 & 0.02 & \textbf{0.28} \\
TCGA        & 0.02 & -0.04 & 0.02 & -0.01 & 0.02  & 0.01 & \textbf{0.23} \\
\bottomrule
\end{tabular}\space{}
\end{table}

\subsection{Diagnostic readability and native decisions}
\label{app:readability-decisions}

\begin{figure}[H]
  \centering
  \includegraphics[width=\linewidth]{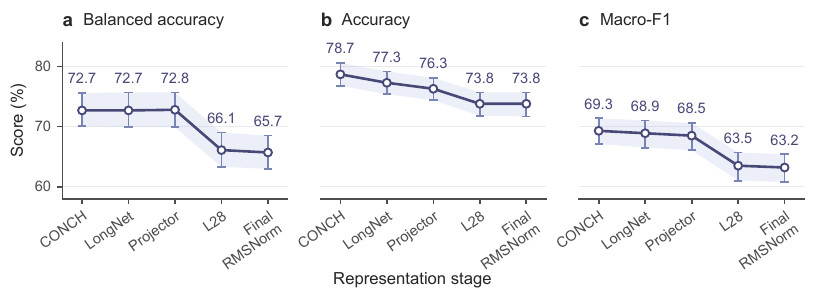}
  \caption{\textbf{Diagnostic recoverability across SlideChat representations.} Linear-probe balanced accuracy, accuracy, and macro-F1, averaged equally across seven diagnostic tasks. Values are percentages; 95\% group-bootstrap confidence intervals.}
  \label{fig:stagewise-probing}
\end{figure}

\begingroup 
\paragraph{Canonical diagnostic data.}
We use the VAPath release manifest, treating each unique WSI--diagnostic-task combination as one instance. The seven tasks are BCNB, three-class BRACS, three-class CAMELYON+, SARC, TCGA-Breast, TCGA-Kidney, and TCGA-Lung. We standardize diagnostic questions and option sets within each task and map answer letters to semantic diagnoses. The matched-slide analysis reuses canonical pairs formed within each source and task: both slides share the same question and ordered option set but come from different patients and have different correct diagnoses.

\paragraph{Stage-wise diagnostic recoverability.}
SlideChat uses CONCH patch features, providing a natural setting to connect answer-conditioned retrieval (Appendix~\ref{app:external-retrieval}) with diagnostic recoverability along the model's visual pathway. Following prior work on decoding structured information from model representations \citep{gurnee2024space}, we train supervised linear probes on mean-pooled visual representations from five stages: CONCH, LongNet, Projector, L28, and Final RMSNorm. Pooling is used only for probe inputs and includes only visual-token positions. SlideChat remains frozen, with the same patches across stages and a shared generic tissue-type prompt across slides.

For each of seven VAPath diagnostic tasks, standardized $L_2$-regularized logistic-regression probes predict semantic diagnoses using shared group-disjoint five-fold outer splits, with regularization selected within the training folds. Balanced accuracy, accuracy, and macro-F1 are averaged equally across tasks. Their 95\% confidence intervals use patient bootstrap. Figure~\ref{fig:stagewise-probing} shows that diagnostic information remains linearly recoverable throughout the pathway: balanced accuracy is 72.7\% at CONCH, 72.8\% at the Projector, and 65.7\% at Final RMSNorm. Uniform random guessing yields 38.6\% balanced accuracy, 38.6\% accuracy, and 34.6\% macro-F1 under the same task-equal aggregation. All five stages substantially exceed these baselines, with every reported 95\% confidence interval lying above its corresponding baseline, supporting diagnostic recoverability even in late-stage representations.
\endgroup 

\begingroup 
\paragraph{Matched-slide decisions.}
We further analyze slide pairs with different ground-truth diagnoses but identical diagnostic prompts and option sets. Both slides belong to the same outer test fold and are evaluated by the same probe trained without either slide's group. We apply the frozen probes to representations extracted under the shared diagnostic prompt, retaining pairs for which the corresponding stage's probe correctly classifies both slides. Native decisions use greedy decoding \citep{wiher2022decoding} and full-option mean-NLL selection \citep{brown2020fewshot}, which selects the complete answer option with the lowest average token NLL. Table~\ref{tab:probe-matched-slides} shows identical greedy answers for every retained pair. NLL same-answer rates are 91.2--91.7\% for the three stage-specific conditions and 90.3\% when all five probes correctly classify both slides.
\endgroup 

\begin{table}[H]
  \centering
  \caption{\textbf{Native decisions on slide pairs with correctly decoded diagnoses.} Each row retains pairs correctly classified at both endpoints by the indicated probe; Brackets give 95\% confidence intervals from bootstrapping patient-linked pair components.}
  \label{tab:probe-matched-slides}
  \begingroup
\small
\arrayrulecolor{black}
\setlength{\tabcolsep}{3pt}
\renewcommand{\arraystretch}{1.18}
\begin{tabular*}{\linewidth}{@{\extracolsep{\fill}}lccc@{}}
\toprule
Probe correctness condition & Pairs & Greedy same-answer rate (\%) & NLL same-answer rate (\%) \\
\midrule
Projector & 456 & \ensuremath{\vcenter{\hbox{\shortstack{100.0\\[1pt]{\scriptsize[100.0\enspace 100.0]}}}}} & \ensuremath{\vcenter{\hbox{\shortstack{91.7\\[1pt]{\scriptsize[83.7\enspace 95.1]}}}}} \\
\addlinespace[3pt]
L28 & 381 & \ensuremath{\vcenter{\hbox{\shortstack{100.0\\[1pt]{\scriptsize[100.0\enspace 100.0]}}}}} & \ensuremath{\vcenter{\hbox{\shortstack{91.6\\[1pt]{\scriptsize[83.3\enspace 95.2]}}}}} \\
\addlinespace[3pt]
Final RMSNorm & 385 & \ensuremath{\vcenter{\hbox{\shortstack{100.0\\[1pt]{\scriptsize[100.0\enspace 100.0]}}}}} & \ensuremath{\vcenter{\hbox{\shortstack{91.2\\[1pt]{\scriptsize[83.5\enspace 94.6]}}}}} \\
\addlinespace[3pt]
All five stages correct & 257 & \ensuremath{\vcenter{\hbox{\shortstack{100.0\\[1pt]{\scriptsize[100.0\enspace 100.0]}}}}} & \ensuremath{\vcenter{\hbox{\shortstack{90.3\\[1pt]{\scriptsize[81.7\enspace 94.6]}}}}} \\
\bottomrule
\end{tabular*}
\endgroup{}
\end{table}

\begingroup 
Together with answer-conditioned retrieval, these analyses support answer-specific spatial localization and show that diagnostic information remains recoverable in SlideChat but is not reliably translated into native diagnostic decisions. This gap complements the behavioral and controlled training evidence in \S\ref{sec:q5}, linking visual information availability, representation-level recoverability, and decision-level utilization.
\endgroup 

\section{Training and Paired-Evaluation Details}
\label{app:training-details}

\subsection{Text-only backbone implementation}
\label{app:text-backbones}

For the text-only answerability audit, we use the official Qwen2.5-7B-Instruct release (\url{https://huggingface.co/Qwen/Qwen2.5-7B-Instruct}) and Meta-Llama-3-8B-Instruct release (\url{https://huggingface.co/meta-llama/Meta-Llama-3-8B-Instruct}), each loaded with its official chat template. Images, slide identifiers, ROI descriptions, and all image-derived metadata are omitted. For a question $q$ and candidate $a$, we score
\begin{equation}
  \mathrm{score}(a\mid q)=\frac{1}{|a|}\sum_{t=1}^{|a|}
  \log p(a_t\mid q,a_{<t}),
  \qquad \hat a=\arg\max_{a\in\mathcal A}\mathrm{score}(a\mid q),
\end{equation}
which avoids confounding candidate length with likelihood. The exact prompt contains the question, the complete ordered candidate set, and a request to return the selected option only. The scoring implementation uses the released tokenizer, disables sampling, and records the model revision and prompt template hash.

\subsection{Paired evaluation-set construction and statistics}
\label{app:paired-eval}

The slide-pair evaluation is designed to isolate slide-specific visual influence under otherwise identical task conditions. Rather than comparing arbitrary QA samples, we construct matched pairs where the question formulation, task identity, and semantic option space are fixed, while only the underlying WSI changes. This design allows us to evaluate whether model preference follows slide-specific pathology evidence.

\paragraph{Canonicalization of QA items.}

For each source, we first normalize questions and answer options following Appendix~\ref{app:benchmark-processing}. Question identity is defined at the task level rather than exact string matching. Specifically, we normalize prompt templates, option meanings, and answer labels into canonical semantic representations. Each item is represented as

\[
(I,q,\mathcal{A},y^*,g),
\]

where $I$ denotes the slide, $q$ the canonical question, $\mathcal{A}$ the semantic option set, $y^*$ the semantic gold answer, and $g$ the patient identifier.

Two samples form a valid slide pair only if they satisfy all of the following criteria:

(1) they share the same canonical task identity and semantic option set;

(2) they originate from different patients;

(3) their semantic gold answers are different.

The original answer letters are not used for pair construction because option ordering varies across datasets. Instead, all answers are mapped to semantic labels before matching. For a valid pair $(I_a,I_b)$, the two slides therefore correspond to matched tasks with different correct answers $(a_a,a_b)$.

\paragraph{Pair construction and dependency control.}

After canonicalization, items are grouped by $(source, task)$ and used to construct bounded pair graphs. We remove repeated slide appearances within a pair, duplicate or uncertain targets, and samples overlapping with instruction-tuning data. To avoid dependency inflation, the graph construction applies the following constraints:

(1) each pair contains different endpoint slides and patients;

(2) each endpoint slide has bounded degree;

(3) connected components contain limited numbers of endpoint slides;

(4) under-represented answer combinations are preferentially retained.

The resulting connected components are used as bootstrap units rather than individual pairs.

For each valid pair, both slide assignments are evaluated under identical prompts, candidate ordering, and decoding settings. The paired visual preference score $G_{\mathrm{pair}}$ is then computed from the two directional evaluations:

\[
G_{\mathrm{pair}}
=
\frac{1}{2}
\left[
\log p(a_a|q,I_a)-\log p(a_b|q,I_a)
+
\log p(a_b|q,I_b)-\log p(a_a|q,I_b)
\right].
\]

\begingroup 

\paragraph{Decisions conditional on positive paired preference.}
For Figure~\ref{fig:why_gamma}(b), we first restrict each source to pairs with $G_{\mathrm{pair}}>0$ and compare the scores of the two matched answers for each slide. We report three outcomes: the same candidate is strictly preferred on both slides, each slide's own matched answer is strictly preferred, or at least one slide's two candidate scores are exactly tied. Ties remain in the conditional denominator, so the three fractions sum to one. The source-equal tie rate is $0.21\%$ for WSI-LLaVA and zero for the other seven configurations. This restricted comparison does not require the matched answer to outrank every other task option and is therefore distinct from full-option accuracy. Conditional fractions are averaged equally across sources after conditioning within source.
\endgroup 

\paragraph{Dataset statistics.}

Table~\ref{tab:paired-statistics} summarizes the resulting paired evaluation sets. We report the number of canonical QA items, endpoint slides participating in the pair graph, and final valid pairs. Pair counts are descriptive statistics; uncertainty estimation is performed at the component level rather than treating individual pairs as independent samples.

\begin{table*}[ht]
  \centering
  \scriptsize
  \renewcommand{\arraystretch}{1.1}
  
  \caption{\textbf{Statistics of the paired evaluation sets.}
  Canonical items denote unique slide-task samples after semantic normalization. Pair-endpoint slides are slides participating in the final bounded pair graph. Pairs are descriptive counts and are not treated as independent statistical units.}
  
  \label{tab:paired-statistics}
  
  \begin{tabular}{lrrrr}
  \toprule
  Source &
  Canonical items &
  Pair-endpoint slides &
  Task groups &
  Pairs
  \\
  \midrule
  
  SlideBench-TCGA
  & 3,176
  & 574
  & 75
  & 1,011
  \\
  
  WSI-Bench
  & 879
  & 107
  & 20
  & 156
  \\
  
  SlideBench-BCNB
  & 6,581
  & 1,058
  & 7
  & 8,703
  \\

  VAPath-BCNB
  & 974
  & 446
  & 1
  & 364
  \\
  
  VAPath-BRACS
  & 132
  & 83
  & 2
  & 176
  \\
  
  VAPath-CAMELYON+
  & 459
  & 459
  & 1
  & 754
  \\
  
  VAPath-SARC
  & 739
  & 739
  & 1
  & 1,432
  \\
  
  \midrule
  
  Total
  & 12,940
  & 3,466
  &
  --
  & 12,596
  \\
  
  \bottomrule
  \end{tabular}
  
  \end{table*}

\subsection{Model and Controlled Training Setup}
\label{app:slidechat-training-setup}

Table~\ref{tab:why_nll} compares SlideChat, WSI-LLaVA, and HistoSelect under two instruction-tuning corpora: SlideInstruction and WSI-BenchTrain. Model architecture and training corpus are reported separately. Tables~\ref{tab:slidechat-training-config}--\ref{tab:histoselect-training-config} summarize the model-specific configurations.

\paragraph{Before--After NLL Evaluation.}
For each model--corpus combination, we score the same reference answers before and after instruction tuning, with and without the corresponding WSI input. Within each input condition, we keep the evaluation examples, prompts, reference-answer tokenization, and scoring masks fixed across checkpoints. We average NLL over answer tokens and then over evaluation examples. Visual gain is $G_{\mathrm{vis}}=\mathrm{NLL}_{\mathrm{w/o}}-\mathrm{NLL}_{\mathrm{w/}}$, with positive values indicating higher reference-answer likelihood with the WSI. Training improvement is $\mathrm{NLL}_{\mathrm{Before}}-\mathrm{NLL}_{\mathrm{After}}$. With a fixed baseline, its sample standard deviation equals that of the corresponding after-training NLL.

\subsubsection{SlideChat}

\paragraph{Model Initialization.}
We fine-tuned the same SlideChat architecture under an identical training protocol, with only the source training corpus changed. The model consists of a LongNet-based slide encoder, a visual projector, and Qwen2.5-7B-Instruct as the language model. Each experiment was initialized from the official stage-1 SlideChat checkpoint. Whole-slide images were represented using pre-extracted CONCH patch features, which were processed by the slide encoder and projector before being integrated into the multimodal chat prompt.

\paragraph{Training Configuration.}
Both training conditions followed the official SlideChat Stage-2 instruction-tuning pipeline with the default optimization configuration. CONCH was kept frozen, while the LongNet slide encoder, visual projector, and language model were unfrozen and updated. This differs from Stage 1, during which the language model is frozen.

\paragraph{Optimization.}
Training was performed for one epoch using the SlideChat default optimization
settings. We used AdamW optimization with gradient clipping and mixed-precision
training. The effective batch size and learning-rate configuration followed the
official SlideChat implementation.

\begin{table}[H]
  \centering
  \scriptsize
  \caption{Controlled SlideChat fine-tuning configuration used for both training-corpus
  conditions.}
  \label{tab:slidechat-training-config}
  \begin{tabular}{@{}ll@{}}
  \toprule
  Setting & Value \\
  \midrule
  Initialization & Official SlideChat stage-1 checkpoint \\
  Trainable components & LongNet, visual projector, and language model \\
  Frozen component & CONCH feature encoder \\
  Training data & SlideInstruction or WSI-BenchTrain \\
  Training epochs & 1 \\
  Optimizer & AdamW \\
  Precision & Mixed precision training \\
  Random seeds & 3 independent runs \\
  \bottomrule
  \end{tabular}
  \end{table}

\subsubsection{WSI-LLaVA}
\begingroup 
\paragraph{Model Initialization.}
Following the official WSI-LLaVA setup~\citep{liang2025wsillava}, we used a Prov-GigaPath visual pipeline, a two-layer MLP projector, and Vicuna-7B-v1.5. We initialized the projector and language model from their corresponding official initial checkpoints.

\paragraph{Training Configuration.}
Following the official instruction-tuning procedure, we froze the WSI encoder and language-model base weights and updated the visual projector and language-model LoRA parameters ($r=128$, $\alpha=256$).

\paragraph{Optimization.}
We used the optimizer settings from the released instruction-tuning script and trained for one epoch. We used AdamW with a LoRA learning rate of $2\times10^{-4}$ and a projector learning rate of $2\times10^{-5}$, an effective batch size of $128$, BF16 mixed precision, cosine decay, and a warmup ratio of $0.03$.

\begin{table}[H]
  \centering
  \scriptsize
  \caption{Controlled WSI-LLaVA fine-tuning configuration used for both training-corpus conditions.}
  \label{tab:wsillava-training-config}
  \arrayrulecolor{black}
  \begin{tabular}{@{}ll@{}}
  \toprule
  Setting & Value \\
  \midrule
  Initialization & Official initial MLP projector and Vicuna-7B-v1.5 checkpoint \\
  Trainable components & Visual projector and language-model LoRA parameters  \\
  Frozen components & Gigapath visual encoder and language-model base weights  \\
  Training data & SlideInstruction or WSI-BenchTrain \\
  Training epochs & 1  \\
  Optimizer & AdamW  \\
  Precision & BF16 mixed precision  \\
  Random seeds & 3 independent runs  \\
  \bottomrule
  \end{tabular}
\end{table}

\endgroup 

\subsubsection{HistoSelect}
\begingroup 
\paragraph{Model Initialization.}
We adopted HistoSelect's question-guided tissue-group and patch selection within the SlideChat architecture~\citep{huang2026histoselect}. Offline CONCH patch features passed through LongNet and the visual projector before selection, and retained tokens entered Qwen2.5-7B-Instruct. CONCH question embeddings and tissue weak labels guided selection. We initialized the shared SlideChat components from the official stage-1 checkpoint to compare changes in $G_{\mathrm{vis}}$ across architectures from baselines before WSI instruction tuning. HistoSelect's official stage-2 warm start already incorporates this training stage and would make the comparison measure additional instruction tuning.

\paragraph{Training Configuration.}
Following the official HistoSelect training procedure, we kept CONCH features fixed and froze the language-model base weights. We trained LongNet, the visual projector, group/patch selectors, the question-prior projector, and language-model LoRA parameters ($r=64$, $\alpha=16$, dropout $0.1$). We used question-conditioned group sampling followed by within-group top-$k$ patch selection with a straight-through estimator. Our answer-generation objective included group- and patch-level selection regularization. We used the same patch inputs, tissue labels, and question embeddings before and after training. 

\paragraph{Optimization.}
We used the released optimization settings with a one-epoch training schedule. We trained with AdamW at a learning rate of $10^{-4}$, zero weight decay, cosine decay, FP16 mixed precision, gradient clipping at norm $1$, and an effective batch size of $8$.

\begin{table}[H]
  \centering
  \scriptsize
  \caption{Controlled HistoSelect fine-tuning configuration used for both training-corpus conditions.}
  \label{tab:histoselect-training-config}
  \arrayrulecolor{black}
  \begin{tabular}{@{}ll@{}}
  \toprule
  Setting & Value \\
  \midrule
  Initialization & Official SlideChat stage-1 checkpoint \\
  Trainable components & \begin{tabular}[t]{@{}l@{}}LongNet, visual projector, group/patch selectors,\\
  question-prior projector, and language-model LoRA parameters\end{tabular} \\
  Frozen components & CONCH feature encoder and language-model base weights \\
  Training data & SlideInstruction or WSI-BenchTrain \\
  Training epochs & 1 \\
  Optimizer & AdamW  \\
  Precision & FP16 mixed precision \\
  Random seeds & 3 independent runs \\
  \bottomrule
  \end{tabular}
\end{table}

\endgroup 

\end{document}